\documentclass{article}
\usepackage[T1]{fontenc}
\usepackage{longtable}
\usepackage{array}
\usepackage{iclr2027_conference,times}
\usepackage{amsmath,amssymb,booktabs,graphicx,xcolor,multirow,colortbl}
\usepackage{algorithm}
\usepackage{algpseudocode}
\definecolor{sel}{RGB}{225,236,246}
\usepackage{morefloats}
\usepackage{placeins}
\usepackage{hyperref}
\usepackage{url}
\makeatletter
\g@addto@macro\UrlBreaks{\do\/\do\-\do\.\do\_\do\?\do\=\do\&}
\makeatother
\usepackage{amsfonts,bm}
\newcommand{\paperfig}[2][width=\linewidth]{\includegraphics[#1]{#2}}

\title{ENCORE: Training-Free Few-Step Diffusion Sampling with Terminal Moment Correction}
\author{Jinwoo Jung$^{1}$, \quad DongHoon Lim$^{2}$, \quad Joon-Hyuk Chang$^{1,2}$\thanks{Corresponding author.}\hphantom{$^{*}$}, \quad Defang Chen$^{3}$ \\
$^{1}$Department of Artificial Intelligence Semiconductor Engineering, Hanyang University \\
$^{2}$Department of Artificial Intelligence Application, Hanyang University \\
$^{3}$University of California, Berkeley \\
\texttt{\{jinwoo0302,hswdh,jchang\}@hanyang.ac.kr}, \ \texttt{defchern@berkeley.edu}}
\iclrfinalcopy

\begin{document}

\maketitle

\begin{abstract}
Diffusion models achieve state-of-the-art quality in visual and audio generation, but sampling
requires many evaluations of an expensive denoising network, and fewer steps
severely degrade sample quality. Existing approaches either design fast ODE solvers or rely on
auxiliary trained networks for post-hoc refinement. We show that even with optimized ODE solvers,
few-step generation deviates systematically from many-step runs in two distributional ways: (i) a
loss of power across frequency bands and (ii) a mean shift in a feature space. Because both are
distribution-level properties, they cannot be precisely measured or corrected along a single
sampling trajectory: the large per-sample variance masks the overall mean shift and distorts
frequency measurements. To address this issue, we propose
\textbf{ENCORE}, a training-free, post-hoc correction that reuses the differences between
denoising outputs at consecutive steps, which the sampler otherwise discards, and thus
requires no additional network evaluation. In a spectral-then-mean (S2M) pipeline, ENCORE first
compensates for the per-band power loss via magnitude scaling and then realigns the sample centroid in a
pre-trained feature space by ridge regression over these differences.
Because it
operates after sampling, ENCORE is plug-and-play and yields further gains on top of
sampler-level optimizations. Evaluations across
pixel-space, image latent, and audio latent diffusion models demonstrate that ENCORE improves sample
quality with negligible overhead.
Code is available at \url{https://github.com/jinwoo0302/ENCORE}.
\end{abstract}

\section{Introduction}\label{sec:intro}

\begin{figure}[t]\centering
\paperfig[width=0.84\linewidth]{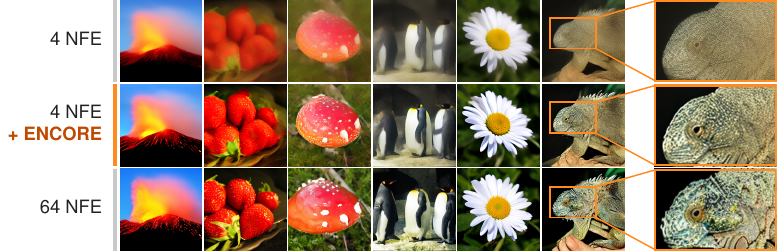}
\caption{\textbf{Qualitative comparison on ImageNet-256 with DiT-XL/2.} Each column shows one class, and all rows share the same seeds. With four network evaluations (NFE), ENCORE (middle) shows finer details than the baseline (top), as highlighted in the zoomed crops at right. The 64-step run (bottom) serves as a reference.}
\label{fig:teaser}
\end{figure}

Diffusion models \citep{ho2020ddpm,song2021sde} have emerged as the prevailing framework for generative modeling, achieving state-of-the-art performance across unconditional and class-conditional image generation \citep{karras2022edm,peebles2023dit}, text-to-image synthesis \citep{rombach2022ldm}, and audio generation \citep{liu2024audioldm2}. However, sampling from a trained model requires numerically solving a differential equation, where each iteration involves an expensive evaluation of a large denoising network. Because high-fidelity generation traditionally demands hundreds to thousands of function evaluations (NFEs) \citep{ho2020ddpm,song2021sde}, slow inference remains the primary bottleneck for real-world applications. To accelerate sampling, most existing efforts focus on designing fast ODE solvers \citep{liu2022pndm,lu2022dpmsolver,lu2022dpmsolverpp,zhang2023deis,zhao2023unipc} that reduce discretization errors per step, on placing the steps along a better schedule \citep{chen2025geometric}, or on reusing intermediate denoising predictions \citep{zhang2023ladpm}. Nevertheless, generating high-quality samples in the few-step regime (e.g., 4--10 steps) remains a major challenge, as such short runs often fail to recover the fine details present in many-step samples (Figure~\ref{fig:teaser}).

\begin{figure}[t]\centering
\paperfig[width=0.84\linewidth]{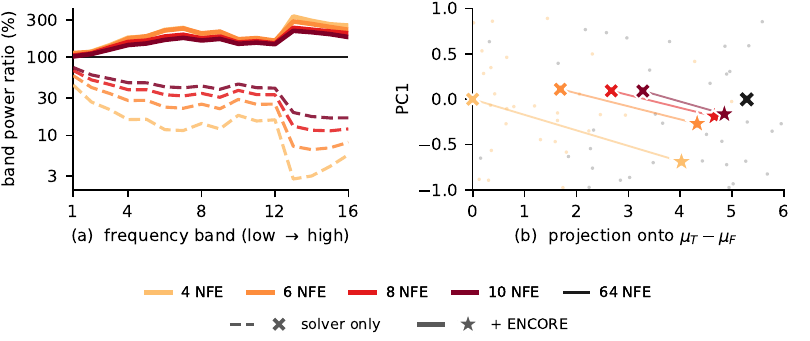}
\caption{\textbf{Distributional properties of few-step sampling and the ENCORE correction.} Results use the Euler sampler on CIFAR-10 at NFE $\in \{4, 6, 8, 10\}$, against a 64-step target. \textbf{(a)} Band power ratio to the target in each frequency band. Dashed lines denote the baseline solver and solid lines denote the same solver with ENCORE. \textbf{(b)} Inception features projected onto $\mu_{T}-\mu_{F}$, the direction from the 4-NFE centroid $\mu_{F}$ to the target centroid $\mu_{T}$, and onto the leading orthogonal principal component (PC1). Dots denote individual samples. Each NFE has its own centroid ($\times$), and ENCORE ($\star$) moves it toward the target. The displacement shrinks as the NFE grows.}
\label{fig:diagnosis}
\end{figure}

In this work, we ask a fundamental question: \emph{Even if an ODE solver minimizes discretization errors along the trajectory, what deficits remain at the end of a few-step run?} We investigate this by comparing a few-step run with a much longer run of the same sampler (the \emph{target}), starting from identical noise seeds. As shown in Figure~\ref{fig:diagnosis}, we identify two systematic, distribution-level discrepancies that a set of few-step samples exhibits relative to its target: (i) a severe power loss across frequency bands, and (ii) a mean shift in a pre-trained feature space. Both are statistics of the sample set (the band power ratio is an average over the set, and the feature mean is its centroid), so neither can be evaluated or corrected from within a single sampling trajectory.

Existing approaches either improve the sampling trajectory or refine samples after generation. Trajectory-level optimizations \citep{lu2022dpmsolverpp,zhao2023unipc,zhang2023ladpm,rxdpm2025} focus on minimizing discretization errors along individual sampling paths. Since only a single trajectory is observable at each iteration, a quantity defined across samples cannot be measured from within such a method. Making each path more accurate can still move the set, and methods that fit their updates against a long run do exactly that. However, the terminal moments of a few-step set, i.e., its band power and feature mean after the last step, have not been optimized: under every solver we tested, both still deviate from the target. On the other hand, existing post-hoc refinement approaches \citep{podell2024sdxl,peng2026bfr} require training an auxiliary refiner network and incur at least one additional NFE on top of the sampler.

To bridge this gap, we propose \textbf{ENCORE}, a training-free, post-hoc correction framework applied after the final sampling step. Our key insight is that the information required to correct this distributional degradation is already computed by the sampler during generation but then discarded. At every step, the denoiser predicts the clean data, and we show that the differences between these discarded denoising outputs reduce the feature-space mean shift. Reusing these differences at no additional NFE, ENCORE reduces both deficits in a spectral-then-mean (S2M) pipeline. The first stage (Stage~\textbf{S}) rescales only the frequency magnitudes to compensate for the spectral power deficit, leaving the sampler's phase untouched; the second stage (Stage~\textbf{M}) adds a closed-form, ridge-regularized combination of these differences that realigns the centroid in a pre-trained feature space (e.g., Inception). Because sampling trajectories of the same model share a similar low-dimensional structure \citep{chen2024gits}, both stages are calibrated once per setting on 1{,}000 synthetic pairs drawn by the model itself, requiring no real data.

Figure~\ref{fig:diagnosis} shows that, on CIFAR-10, ENCORE moves the few-step samples toward the target in both properties. Stage~\textbf{S} matches the band power, and Stage~\textbf{M} then adds the differences on top, so the corrected samples end up above the target level while remaining closer to it than the baseline in every band on a log scale. Their feature centroid also moves toward the target.

Our contributions are as follows:
\begin{itemize}%
\item We identify two distribution-level discrepancies that few-step sampling leaves behind (spectral power decay and a feature-space mean shift) and show that the latter can be reduced using the differences between the denoising predictions that the sampler discards.
\item Building on this observation, we develop ENCORE, a closed-form correction applied once after the last step. It first compensates for the band-power loss and then realigns the feature centroid with no additional network evaluation, no training, and no real data.
\item We demonstrate that, across pixel-space, image latent, and audio latent diffusion models, the correction improves sample quality and composes with existing fast samplers.
\end{itemize}

\section{Related Work}\label{sec:related}

\paragraph{Few-step ODE solvers and distillation.}
Accelerating diffusion sampling generally involves designing faster numerical ODE solvers or retraining the model weights. High-order solvers \citep{liu2022pndm,lu2022dpmsolver,lu2022dpmsolverpp,zhang2023deis,zhao2023unipc} reduce the local truncation error of a step, and STORK \citep{tan2025stork} stabilizes the update at large step sizes. Complementary strategies optimize time-step schedules \citep{chen2024gits,chen2025geometric}, fit update coefficients \citep{zheng2023dpmsolverv3,zhang2024iia,frankel2025s4s}, or train a lightweight predictor for the intermediate time step \citep{zhou2024amed}. In parallel, training-based methods such as progressive distillation \citep{salimans2022progressive} and consistency models \citep{song2023consistency} modify model parameters to enable generation in very few steps. Because these methods operate along individual trajectories or retrain the model, they do not address the distribution-level discrepancies that ENCORE corrects.

\paragraph{Reusing intermediate predictions and momentum.}
To reduce discretization errors without additional NFEs, another line of work reuses the predictions the sampler has already computed. For instance, LA-DPM \citep{zhang2023ladpm} applies lookahead extrapolation to clean-image estimates, RX-DPM \citep{rxdpm2025} leverages Richardson extrapolation across steps, and PFDiff \citep{wang2025pfdiff} reuses past scores to construct a ``springboard'' state before applying Nesterov-inspired foresight updates. Alternatively, methods such as DC-Solver \citep{zhao2024dcsolver}, PAS \citep{wang2025pas}, and LEAP \citep{zheng2026leap} precompute trajectory adjustments offline, such as step compensation ratios, PCA-based coordinate offsets, or least-squares extrapolation coefficients. Nevertheless, because these corrections operate within individual sampling paths, they address per-sample trajectory errors rather than distribution-level discrepancies.

\paragraph{Post-hoc distributional correction.}
Beyond trajectory-level solver design, other methods adjust generated sample statistics directly. Guidance rescaling \citep{lin2024commonschedules} mitigates over-exposure under classifier-free guidance \citep{ho2022cfg}, whereas covariance-aware sampling \citep{schioppa2026covariance} models the reverse-process covariance in the frequency domain at the cost of one extra Jacobian-vector product per step. Similarly, colored noise sampling \citep{davidson2026cns} shapes the noise spectrum but relies on 50--250 steps. For sample refinement, BFR \citep{peng2026bfr} trains an auxiliary flow network that adds at least one extra NFE. Alternatively, optimizing the sampler through a differentiable quality score \citep{watson2022learning} risks overfitting to specific evaluation metrics without genuine perceptual gains \citep{kynkaanniemi2023role}.
While ENCORE also targets a distribution-level shift, it avoids these additional costs: its band gains and coefficients are solved in closed form from model-generated pairs and applied once after the final step, requiring no extra NFEs, no real data, and no auxiliary networks.

\section{Preliminaries}

\paragraph{Diffusion sampling.} Generating data from a diffusion model amounts to integrating the
probability-flow ODE \citep{song2021sde} backward from noise, using a network
$\epsilon_\theta(x_t,t)$ to approximate the intractable scaled score. Because the ODE has no
closed-form solution, solvers discretize the trajectory over noise levels
$\sigma_{t_1} > \dots > \sigma_{t_{N+1}} = \sigma_{\min}$: $N$ network calls cut the
noise range into $N$ intervals. At each step $i = 1,\dots,N$ the solver evaluates the network to form the current denoising output,
\begin{equation}
  D_i \;=\; \frac{x_{t_i} \;-\; \sigma_{t_i}\,\epsilon_\theta(x_{t_i},\,t_i)}{\alpha_{t_i}},
  \label{eq:denoised}
\end{equation}
where $\alpha_t$ and $\sigma_t$ define the noise schedule. Models parameterized by data prediction, such as
the EDM in pixel space, output $D_i$ directly \citep{karras2022edm}. For
multistep integrators, several recent $D_i$ are reused to advance the trajectory, but all of them are
discarded once the terminal state is reached; we write $x_N$ for that terminal state $x_{t_{N+1}}$.

\paragraph{Terminology and setup.} We designate the solver targeted for correction, with network weights
strictly frozen, as the \emph{few-step sampler}. The objective is to recover
the \emph{target distribution}: the empirical output of the \emph{target sampler}, the identical model
and solver (with one exception, Section~\ref{sec:setup}) executed at 64 steps, which approximates the long-run
trajectory rather than ground-truth data (Appendix~\ref{app:notmetric}). \emph{Calibration} is our one-time offline procedure that determines
the correction parameters, the band gains $\gamma_b$ and the coefficients
$a_k$. Both are derived via gradient-free, closed-form solutions on a small generated set, while the history depth $K$ is chosen by scanning every candidate against the feature-mean discrepancy on its held-out half.
Sampling cost is measured in NFEs. The computational cost of our
method is reported separately in wall-clock time: as a one-time offline calibration duration per
setting, and as a per-sample overhead during generation.

\section{Method}\label{sec:method}

\begin{figure}[!t]\centering
\paperfig[width=\linewidth]{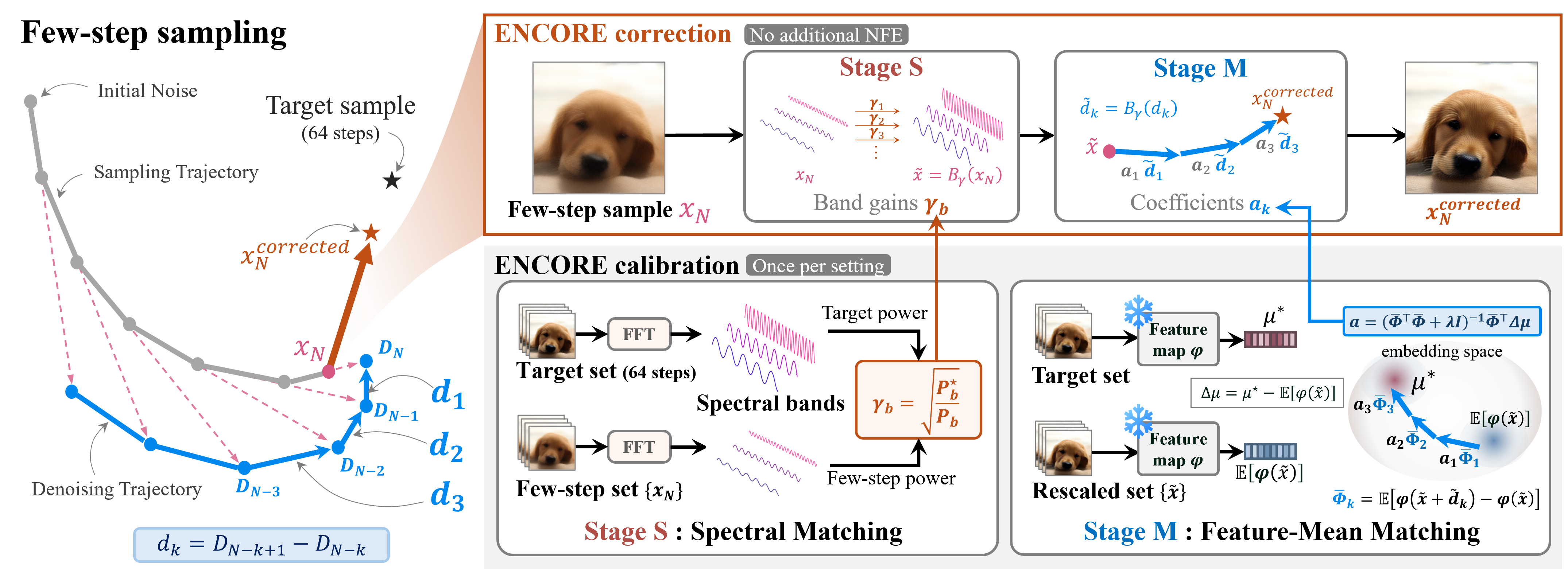}
\caption{\textbf{Overview of ENCORE.} \textbf{Left:} A few-step run produces the sampling trajectory (gray) and the denoising outputs $D_i$ (blue). ENCORE reuses their last differences $d_k$. \textbf{Top right:} At inference, Stage~\textbf{S} rescales the band power of $x_N$ with the band gains $\gamma_b$, and Stage~\textbf{M} adds the rescaled differences $\tilde d_k$ with the coefficients $a_k$. \textbf{Bottom right:} Calibration runs once per setting on self-generated samples: $\gamma_b$ from the ratio of target to few-step band power, and $a_k$ by ridge regression on the feature-mean displacement toward the target mean $\mu^{\star}$. Shown with $K{=}3$.}
\label{fig:method}
\end{figure}

An $N$-step run produces $N$ denoising outputs $D_1,\dots,D_N$. Rather than discarding these
intermediate outputs,
ENCORE reuses the final $K$ consecutive differences as correction directions,
$d_k = D_{N-k+1} - D_{N-k}$ for $k = 1,\dots,K$, where $k=1$ is the last difference
$D_N - D_{N-1}$. Individual denoising outputs do not serve as directions on their own: the last update scales the distance between the sample and $D_N$ by $\sigma_{\min}/\sigma_{t_N}$ for a first-order step, leaving only residual noise of scale $\sigma_{\min}$, so $D_N$ lies along a direction
the sample has already traversed~\citep{chen2024gits}. We correct the final sample as
\begin{equation}
  x_N^{\mathrm{corrected}} \;=\; B_\gamma(x_N) \;+\; \sum_{k=1}^{K} a_k\, B_\gamma(d_k),
  \label{eq:full}
\end{equation}
where $B_\gamma$ is a linear operator scaling the Fourier coefficients of each of the $16$
frequency bands by a band gain $\gamma_b$, $b = 1,\dots,16$, and $a_k \in \mathbb{R}$ are
scalar coefficients. Stage~\textbf{S} applies the band gains to the sample and to the differences, and
Stage~\textbf{M} then adds the rescaled differences with the coefficients $a_k$. For $\gamma = 1$ and
$a = 0$, the baseline sampler is recovered exactly. The
band gains and the coefficients are determined offline by matching the band power of the baseline
output and then the feature mean of the rescaled output to those of the target. Figure~\ref{fig:method} illustrates the correction
pipeline, and Algorithms~\ref{alg:calib} and~\ref{alg:apply} state the procedure. Applying Equation~\ref{eq:full} at inference incurs no additional NFEs, since the few-step
sampler already computes every $D_i$.

\begin{algorithm}[t]
\caption{ENCORE calibration (offline, once per setting)}
\label{alg:calib}
\small
\begin{algorithmic}[1]
\Require few-step sampler at NFE $N$; target sampler at $64$ steps; $1{,}000$
calibration seeds; frequency bands $b = 1,\dots,16$; feature map $\varphi$; ridge rule $\lambda$
\ForAll{calibration seeds $s$}
  \State $(x_N,\,D_{1:N}) \gets \textsc{FewStep}(s;\,N)$, \; $x^{\star} \gets \textsc{Target}(s;\,64)$ \Comment{same seed}
\EndFor
\State Partition the pairs $\{(x_N, D_{1:N}, x^{\star})\}$ into two halves $\mathcal{F}$ and $\mathcal{H}$ \Comment{$\mathcal{F}$ fits $\gamma, a$; $\mathcal{H}$ selects $K$}
\State $\gamma_b \gets \sqrt{P^{\star}_b/P_b}$ for $b = 1,\dots,16$, with $P_b, P^{\star}_b$ the band powers over $\mathcal{F}$
\State $\tilde x \gets B_\gamma(x_N)$, \; $\tilde d_k \gets B_\gamma(D_{N-k+1}-D_{N-k})$ \; on both halves
\State $\mu^{\star}_{\mathcal{F}} \gets \mathbb{E}_{\mathcal{F}}[\varphi(x^{\star})]$, \;
       $\mu^{\star}_{\mathcal{H}} \gets \mathbb{E}_{\mathcal{H}}[\varphi(x^{\star})]$
\State $\bar\Phi_k \gets \mathbb{E}_{\mathcal{F}}[\varphi(\tilde x+\tilde d_k)-\varphi(\tilde x)]$, \;
       $\Delta\mu \gets \mu^{\star}_{\mathcal{F}} - \mathbb{E}_{\mathcal{F}}[\varphi(\tilde x)]$
\For{$K = 1,\dots,N-1$}
  \State $a^{(K)} \gets (\bar\Phi_{1:K}^{\top}\bar\Phi_{1:K}+\lambda I)^{-1}\bar\Phi_{1:K}^{\top}\Delta\mu$ \Comment{$\lambda$ from the trace rule at this $K$}
  \State $J(K) \gets \big\lVert\, \mathbb{E}_{\mathcal{H}}\big[\varphi\big(\tilde x + \textstyle\sum_{k\le K} a^{(K)}_k \tilde d_k\big)\big] - \mu^{\star}_{\mathcal{H}} \,\big\rVert_2$
\EndFor
\State $K^{\star} \gets \arg\min_K J(K)$, \; $a \gets a^{(K^{\star})}$
\State \Return $(\gamma,\; a,\; K^{\star})$ \Comment{frozen for inference}
\end{algorithmic}
\end{algorithm}

\begin{algorithm}[t]
\caption{ENCORE correction (applied once after the last step)}
\label{alg:apply}
\small
\begin{algorithmic}[1]
\Require terminal sample $x_N$ and its denoising outputs $D_{1:N}$ from one few-step run;
calibrated $(\gamma, a, K^{\star})$ from Algorithm~\ref{alg:calib}
\State $d_k \gets D_{N-k+1}-D_{N-k}$, \; $k = 1,\dots,K^{\star}$ \Comment{no network evaluation}
\State \Return $B_\gamma(x_N) + \sum_{k=1}^{K^{\star}} a_k\, B_\gamma(d_k)$
\end{algorithmic}
\end{algorithm}

\subsection{Spectral Matching (Stage S)}\label{sec:spectral}
Stage~\textbf{S} matches the power of the samples in each frequency band to that of the target. We
apply a discrete Fourier transform to the generated terminal sample, group the frequency axis into
$16$ bands (Appendix~\ref{app:impl}), and scale the Fourier coefficients within band $b$ by a band gain $\gamma_b$, which
rescales that band's power from $P_b$ to $\gamma_b^2 P_b$. We therefore set
\begin{equation}
\gamma_b \;=\; \sqrt{P_b^{\star}/P_b}\,,
\label{eq:gain}
\end{equation}
where $P_b$ and $P^{\star}_b$ are the average band powers of the baseline few-step samples $x_N$
and of the target samples $x^{\star}$, evaluated over the calibration set. The rescaling matches the target's pooled band power while preserving the
generated phase. Stage~\textbf{S} is the only stage that matches a second moment, targeting pooled power
rather than full covariance. Stage~\textbf{M} then adds the rescaled differences, so the final band
power can exceed the target (Figure~\ref{fig:diagnosis}(a) and Appendix~\ref{app:bandres}).

\subsection{Feature-Mean Matching (Stage M)}\label{sec:meanalign}
Stage~\textbf{M} aligns the feature mean of the output distribution with that of the target. Let
$\varphi$ be a feature map (Inception for the pixel-space and image latent models, CLAP for audio).
We denote the rescaled sample by $\tilde x = B_\gamma(x_N)$ and the
rescaled directions by $\tilde d_k = B_\gamma(d_k)$, with $d_k = D_{N-k+1} - D_{N-k}$ as above, and the
target feature mean over the calibration set by $\mu^{\star}$. Each direction
$\tilde d_k$ displaces the feature mean by
$\bar\Phi_k = \mathbb{E}[\varphi(\tilde x+\tilde d_k)-\varphi(\tilde x)]$. These vectors form the columns of $\bar\Phi$. We then obtain a ridge-regularized least-squares solution in closed form, 
\begin{equation}
a \;=\; (\bar\Phi^{\top}\bar\Phi + \lambda I)^{-1}\,\bar\Phi^{\top}\Delta\mu,
\qquad \Delta\mu = \mu^{\star} - \mathbb{E}[\varphi(\tilde x)],
\label{eq:closed}
\end{equation}
where
$\lambda = 10^{-3}\,\operatorname{tr}(\bar\Phi^{\top}\bar\Phi)/K$ is a ridge term and $\Delta\mu$ is the residual
mean discrepancy. Neither
constructing $\bar\Phi$ nor solving for $a$ requires a forward pass through the diffusion network.

The solve rests on the \emph{linear-displacement assumption}: the
feature-mean shift is linear in the coefficients up to an approximation error $r(a)$, i.e.,
\begin{equation}
  \mathbb{E}\Big[\varphi\big(\tilde x + \textstyle\sum_k a_k \tilde d_k\big)\Big]
  \;=\; \mathbb{E}\big[\varphi(\tilde x)\big] \;+\; \sum_k a_k\,\bar\Phi_k \;+\; r(a),
  \qquad
  \bar\Phi_k \;=\; \mathbb{E}\big[\varphi(\tilde x + \tilde d_k) - \varphi(\tilde x)\big].
  \label{eq:linearize}
\end{equation}
Each column $\bar\Phi_k$ is a finite difference over the \emph{full} step $\tilde d_k$ rather than a
Jacobian product. It therefore needs no derivative of the feature map and costs a single forward pass of it per direction, and Equation~\ref{eq:linearize} is exact for a single direction at
unit coefficient. The linearity holds
exactly only where $\varphi$ is affine on the span of $\{\tilde d_k\}$. We test Equation~\ref{eq:linearize} and compare the closed form with minimizing the discrepancy directly in Appendix~\ref{app:linear}. Solving $a$ globally over the
calibration set, rather than per sample, preserves the diversity of the generated distribution.

\begin{figure}[t]\centering
\paperfig{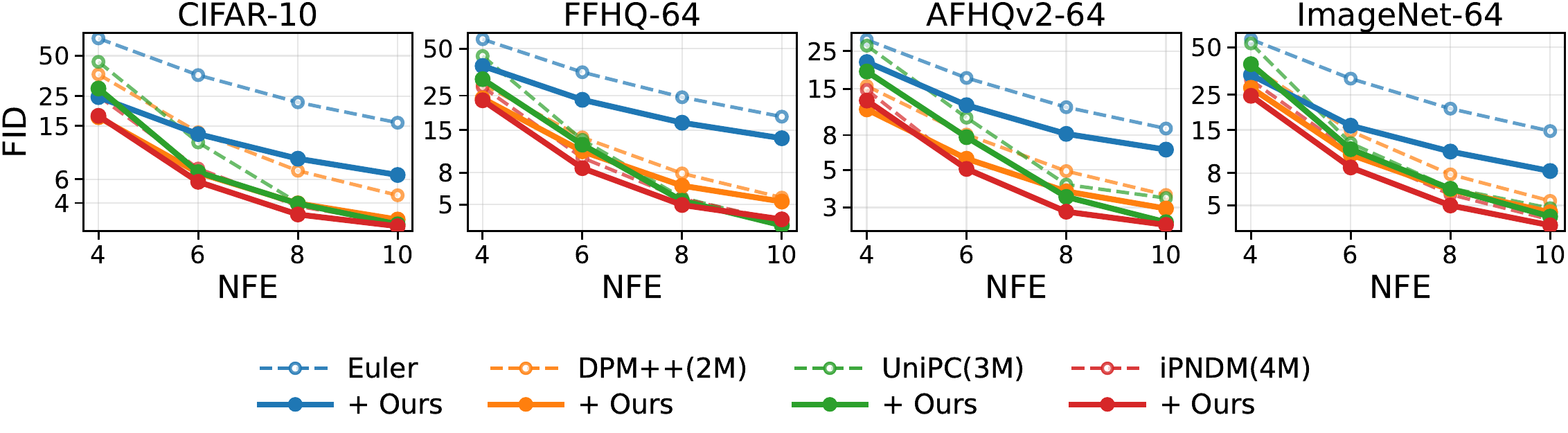}
\caption{\textbf{Sample quality across four pixel-space datasets and four ODE solvers.} FID ($\downarrow$) across NFE $\in \{4,6,8,10\}$ on 50k samples. Dashed lines denote the baseline solver and solid lines denote the same solver with ENCORE.}
\label{fig:nfecurve}
\end{figure}

\subsection{Order of the Two Stages and Calibration}\label{sec:order}
Applying the two stages in different orders gives different results, so the order has to be fixed. We solve $\gamma$ first on the baseline few-step samples, apply
$B_\gamma$ to both the samples and the directions, and then solve $a$ in the rescaled space
(\textbf{S2M}, spectral-then-mean). Because $B_\gamma$ is linear, the deployed sample
$B_\gamma(x_N) + \sum_k a_k B_\gamma(d_k)$ is the state on which Stage~\textbf{M} was solved, so no
operation follows the solve. In the reverse order (M2S, mean-then-spectral), the feature mean is matched first, and the
band gains applied afterward perturb the mean that has just been matched. The two orders differ in the
state on which $\gamma$ and $a$ are solved, not in the formula: in S2M, $a$ is solved on the rescaled
samples and directions; in M2S, $a$ is solved on the baseline samples and $\gamma$ on the samples
after the coefficients are added.

Because both stages have closed-form solutions, the history depth $K \in \{1,\dots,N-1\}$ is the
only hyperparameter selected by validation, on a held-out half of the calibration set
(Algorithm~\ref{alg:calib}). Both stages are solved once per setting and applied unchanged at
inference. On CIFAR-10 with Euler at NFE $\in \{4, 6, 8, 10\}$, the band power after Stage~\textbf{S} equals the
target on the calibration half it was solved on and lies between 97.9\% and 109.2\% of it on 50,000 samples drawn with a different seed. Appendix~\ref{app:ak} lists the coefficients $a_1$ and $a_2$ for Euler and DPM++(2M) with their standard deviations over three calibration seeds. At NFE 4 and 6, the standard deviation is smaller than the magnitude of the coefficient in 27 of the 28 entries, whereas at NFE 8 and 10, it is larger in 10 of the 32 entries, for example $0.52 \pm 0.83$ for $a_1$ on AFHQv2-64 with DPM++(2M) at NFE 8.

\section{Experiments}\label{sec:exp}
We evaluate ENCORE across pixel-space, image latent, and audio latent diffusion models in
Sections~\ref{sec:mainres} and~\ref{sec:latent}, including settings where the correction is stacked
on published methods at no additional NFE. Section~\ref{sec:ablation} ablates the contributions of
Stage~\textbf{S} and Stage~\textbf{M} and their order.

\begin{table}[!t]\centering\small
\caption{Pixel-space generation quality and stacked baselines. FID ($\downarrow$) at 50k samples on CIFAR-10 and ImageNet-64 at NFE $\in \{4,6,8,10\}$. Bold indicates the lower FID per pair. PAS reports ImageNet-64 from NFE 5 but provides training code, which we use on both datasets at every NFE.}
\label{tab:layered}
\setlength{\tabcolsep}{3.9pt}
\begin{tabular*}{\linewidth}{@{\extracolsep{\fill}}lrrrrrrrr}\toprule
 & \multicolumn{4}{c}{\textit{CIFAR-10}} & \multicolumn{4}{c}{\textit{ImageNet-64}} \\
\cmidrule(lr){2-5}\cmidrule(lr){6-9}
 & 4 & 6 & 8 & 10 & 4 & 6 & 8 & 10 \\
\midrule
Euler \citep{song2021ddim} & 67.31 & 35.86 & 22.49 & 15.85 & 56.11 & 31.67 & 20.46 & 14.75 \\
\quad + Ours & \textbf{24.58} & \textbf{13.04} & \textbf{8.55} & \textbf{6.47} & \textbf{33.45} & \textbf{15.96} & \textbf{10.95} & \textbf{8.25} \\
\cmidrule(lr){2-5}\cmidrule(lr){6-9}
DPM++(2M) \citep{lu2022dpmsolverpp} & 36.32 & 13.45 & 6.95 & 4.57 & 37.99 & 14.74 & 7.85 & 5.34 \\
\quad + Ours & \textbf{17.43} & \textbf{6.69} & \textbf{3.98} & \textbf{3.01} & \textbf{27.72} & \textbf{10.46} & \textbf{6.26} & \textbf{4.52} \\
\cmidrule(lr){2-5}\cmidrule(lr){6-9}
UniPC(3M) \citep{zhao2023unipc} & 45.01 & 11.30 & 4.02 & 2.96 & 52.88 & 12.37 & 6.42 & 4.80 \\
\quad + Ours & \textbf{28.49} & \textbf{6.80} & \textbf{3.96} & \textbf{2.78} & \textbf{39.09} & \textbf{11.33} & \textbf{6.37} & \textbf{4.25} \\
\cmidrule(lr){2-5}\cmidrule(lr){6-9}
iPNDM(3M) \citep{zhang2023deis} & 29.70 & 9.95 & 5.38 & 3.78 & 31.43 & 11.40 & 6.07 & 4.24 \\
\quad + Ours & \textbf{17.63} & \textbf{5.81} & \textbf{3.48} & \textbf{2.71} & \textbf{23.93} & \textbf{8.14} & \textbf{4.86} & \textbf{3.70} \\
iPNDM(3M) + PAS \citep{wang2025pas} & 27.78 & 7.63 & 3.96 & 2.90 & 59.07 & 11.15 & 5.82 & 4.07 \\
\quad + Ours & \textbf{25.02} & \textbf{5.31} & \textbf{3.48} & \textbf{2.78} & \textbf{54.96} & \textbf{8.90} & \textbf{4.94} & \textbf{3.70} \\
\cmidrule(lr){2-5}\cmidrule(lr){6-9}
iPNDM(4M) \citep{zhang2023deis} & 24.98 & 7.23 & 3.78 & 2.84 & 30.99 & 11.02 & 5.85 & 4.06 \\
\quad + Ours & \textbf{17.84} & \textbf{5.75} & \textbf{3.29} & \textbf{2.69} & \textbf{24.65} & \textbf{8.69} & \textbf{4.99} & \textbf{3.74} \\
iPNDM(4M) + GITS \citep{chen2024gits,chen2025geometric} & 15.10 & 4.91 & 3.29 & 2.51 & 16.60 & 7.06 & \textbf{4.82} & 3.77 \\
\quad + Ours & \textbf{13.48} & \textbf{4.89} & \textbf{3.28} & \textbf{2.43} & \textbf{12.58} & \textbf{7.00} & 4.92 & \textbf{3.56} \\
\bottomrule\end{tabular*}
\end{table}

\subsection{Experimental Setup}\label{sec:setup}
\paragraph{Models and datasets.} We evaluate ENCORE across three distinct diffusion domains.
\emph{Pixel-space diffusion}: CIFAR-10 \citep{krizhevsky2009cifar}, FFHQ-64 \citep{karras2019stylegan}, AFHQv2-64 \citep{choi2020starganv2}, and ImageNet-64 \citep{deng2009imagenet}, each with four ODE
solvers of increasing order, Euler (1st), DPM++(2M) (2nd), UniPC(3M) (3rd), and iPNDM(4M) (4th); iPNDM(3M) additionally serves as the base solver for PAS.
\emph{Image latent diffusion}: DiT-XL/2 on ImageNet-256 and Stable Diffusion~1.4 on MS-COCO \citep{lin2014coco}
captions, both with DPM++(2M). \emph{Audio latent diffusion}: AudioLDM~2 on AudioCaps \citep{kim2019audiocaps} with DDIM.

\paragraph{Protocol and calibration.} All runs within a given (model, dataset, solver, NFE)
\emph{setting} share identical random seeds and schedules to isolate the post-hoc correction. Each setting is calibrated on
1{,}000 self-generated samples against a 64-step target generated by the same
solver, with $16$ frequency bands and no real data. The calibration pairs are split into two halves: band gains
$\gamma$ and coefficients $a$ are solved on $\mathcal{F}$, while the history depth $K^{\star}$ is
selected on the held-out $\mathcal{H}$ via feature-mean discrepancy (Algorithm~\ref{alg:calib}).
Calibration never computes any reported metric and never observes a real or evaluation sample, and
a single rule fixes $K$ in every setting without further tuning. For text-conditional models, the calibration and evaluation prompts do not overlap.

\paragraph{Baselines.} We adopt official checkpoints and default configurations
(Appendix~\ref{app:impl}). When ENCORE is combined with a published baseline, the
64-step target is generated with that method's own underlying solver to preserve sampler
consistency. The exception is iPNDM(3M), with and without PAS, whose target is generated with iPNDM(4M) (Appendix~\ref{app:impl}).

\paragraph{Evaluation metrics.} For image generation, we report FID \citep{heusel2017fid} against official reference
statistics: 50,000 samples against EDM references \citep{karras2022edm} for pixel-space
models and the ADM reference batch \citep{dhariwal2021adm,peebles2023dit} for DiT-XL/2. For
SD~1.4, FID is measured at 30,000 samples against the first 30,000 MS-COCO val2014 images
\citep{rombach2022ldm}. For audio generation, we report Fr\'echet Audio Distance (FAD) \citep{kilgour2019fad}, KL
divergence, and CLAP score \citep{wu2023clap} over 957 AudioCaps clips, with FAD and KL computed with the public AudioLDM
evaluation toolkit \citep{liu2024audioldm2}. For the pixel-space models, the two terms of FID, KID \citep{binkowski2018demystifying}, precision and recall \citep{kynkaanniemi2019precision},
FD-DINOv2 \citep{stein2023exposing}, and LPIPS \citep{zhang2018lpips} and PSNR against the 64-step sample are reported in Appendix~\ref{app:beyondfid},
together with the CLIP score \citep{hessel2021clipscore}, HPSv2.1 \citep{wu2023hps}, and ImageReward \citep{xu2023imagereward} for SD~1.4.

\subsection{Main Results on Pixel-Space Diffusion Models}\label{sec:mainres}
Figure~\ref{fig:nfecurve} and Table~\ref{tab:layered} demonstrate that ENCORE improves generation quality
across settings, lowering FID in 63 of 64 evaluated settings.  In particular, at NFE 4 on
CIFAR-10, first-order Euler with ENCORE reaches a lower FID than DPM++(2M), UniPC(3M), and
iPNDM(4M). A higher-order solver combines the denoising outputs of
previous steps to follow the curve of the trajectory, and ENCORE reuses the same outputs after the
trajectory ends. This result indicates that a discrepancy visible only across samples, and not along any
single trajectory, is comparable in effect to an increase in solver order. The covariance term of FID, which Stage~\textbf{M} does not fit, and recall, which measures diversity, improve over the baseline in 57 and 55 of the 64 settings, respectively (Appendix~\ref{app:beyondfid}).
The gain is smaller outside the feature space used for calibration. FD-DINOv2 is lower than that of the baseline in 46 of the 64 settings, and LPIPS and PSNR against the 64-step sample improve in 39 and 33 of them, respectively.
The FID improvement holds over three evaluation seeds (Appendix~\ref{app:seeds}).

\begin{table}[!t]\centering\small
\caption{Sample quality in image latent diffusion. FID ($\downarrow$) at 50k samples for DiT-XL/2 on ImageNet-256 and at 30k for Stable Diffusion 1.4 on MS-COCO, calibrated on captions disjoint from the evaluation captions. Bold indicates the better FID per pair. The two blocks use distinct references and protocols and are not comparable with each other.}
\label{tab:ditgrid}
\setlength{\tabcolsep}{8pt}
\begin{tabular*}{\linewidth}{@{\extracolsep{\fill}}lrrrr}\toprule
Model & \multicolumn{4}{c}{NFE} \\
\cmidrule(lr){2-5}
 & 4 & 6 & 8 & 10 \\
\midrule
Stable Diffusion 1.4 \citep{rombach2022ldm} & 23.49& 18.00& 16.97& 16.55\\
\quad + Ours & \textbf{20.67} & \textbf{16.18} & \textbf{14.55} & \textbf{15.23} \\
\addlinespace
DiT-XL/2 \citep{peebles2023dit} & 47.16 & 11.82 & \phantom{0}5.68 & \phantom{0}4.60 \\
\quad + Ours & \textbf{16.10} & \textbf{\phantom{0}4.70} & \textbf{\phantom{0}3.68} & \textbf{\phantom{0}3.43} \\
\bottomrule\end{tabular*}
\end{table}

\begin{table}[!t]\centering\small
\caption{Sample quality in audio latent diffusion. AudioLDM~2 on AudioCaps, 957 clips. Coefficients are solved in CLAP, while FAD ($\downarrow$) and KL ($\downarrow$) are measured in the networks of the AudioLDM evaluation toolkit \citep{liu2024audioldm2}. Bold indicates the better score per pair.}
\label{tab:audio}
\setlength{\tabcolsep}{2pt}
\begin{tabular}{lrrrrrrrrr}\toprule
 & \multicolumn{3}{c}{NFE 4} & \multicolumn{3}{c}{NFE 8} & \multicolumn{3}{c}{NFE 16} \\
\cmidrule(lr){2-4}\cmidrule(lr){5-7}\cmidrule(lr){8-10}
Method & FAD $\downarrow$ & KL $\downarrow$ & CLAP $\uparrow$ & FAD $\downarrow$ & KL $\downarrow$ & CLAP $\uparrow$ & FAD $\downarrow$ & KL $\downarrow$ & CLAP $\uparrow$ \\
\midrule
AudioLDM~2 \citep{liu2024audioldm2} & 14.91 & \phantom{0}3.16 & \phantom{0}0.12 & \phantom{0}8.86 & \phantom{0}2.01 & \phantom{0}0.33 & \phantom{0}4.18 & \phantom{0}1.71 & \phantom{0}0.40 \\
\quad + Ours & \textbf{11.30} & \textbf{\phantom{0}3.00} & \textbf{\phantom{0}0.17} & \textbf{\phantom{0}3.24} & \textbf{\phantom{0}1.85} & \textbf{\phantom{0}0.39} & \textbf{\phantom{0}2.30} & \textbf{\phantom{0}1.64} & \textbf{\phantom{0}0.43} \\
\bottomrule\end{tabular}
\end{table}

\begin{table}[!t]\centering\footnotesize
\caption{Blind two-alternative forced-choice study on DiT-XL/2 at guidance 1.5 with 31 participants and 100 pairs per NFE. The numbers are the mean percentage of pairs in which a participant chose ENCORE, with a bootstrap 95\% interval over participants.}
\label{tab:human}

\begin{tabular}{lccc}\toprule
NFE & 4 & 6 & 8 \\ \midrule
Preference (\%) & 97.6 [96.7, 98.4] & 92.2 [89.9, 94.2] & 86.7 [83.5, 89.8] \\
\bottomrule\end{tabular}
\end{table}

\paragraph{Composition with existing acceleration methods.}\label{sec:stack}
ENCORE is applied after the last sampling step, so it can be combined with methods that optimize
the sampling process itself. Applied on top of PAS and GITS \citep{chen2024gits,chen2025geometric}, ENCORE lowers FID in
14 of 15 settings of Table~\ref{tab:layered}, leaving out PAS on
ImageNet-64 at NFE 4, which PAS does not report and where it is worse than iPNDM(3M) alone. The sole exception is
iPNDM(4M)+GITS on ImageNet-64 at NFE 8, where the optimized time schedule appears to leave little to correct.

\subsection{Generalization to Image Latent and Audio Latent Diffusion Models}\label{sec:latent}

For image latent models, both stages operate on the latent, which is the tensor the sampler returns. An
image latent preserves the spatial axes of the image, so the band split and the calibration protocol
are the same as for the pixel-space models. Table~\ref{tab:ditgrid} shows that the correction lowers
the FID at every NFE on both image latent models. On DiT-XL/2, the improvement is largest at the
smallest NFE, as on the pixel-space grid, and the corrected runs at NFE 6 and 8 reach a lower FID than
the baseline run with two more steps. On Stable Diffusion~1.4, the baseline FID decreases slowly as the
NFE grows, and the corrected run at NFE 6 reaches a lower FID than the baseline at NFE 10. AudioLDM~2 encodes a
log-mel spectrogram, so the values in its latent are logarithms of band energies rather than
amplitudes, and we therefore solve and apply the band gains on the decoded waveform while the
coefficients stay on the latent. Table~\ref{tab:audio} shows that the correction improves FAD, KL,
and CLAP at every NFE. CLAP is also the space in which the coefficients are solved, so Appendix~\ref{app:fitscore}
reports the CLAP score with the coefficients solved in VGGish features instead, where it also rises at every NFE.
The distribution-level correction identified on pixel-space models therefore
holds in both latent families, with the same two stages and the same calibration.

\begin{table}[!t]\centering\footnotesize
\caption{Ablation of the two stages and their order. FID ($\downarrow$) with Euler on CIFAR-10 and ImageNet-64. \emph{S} and \emph{M} denote each stage alone, and \textbf{S2M} (deployed) and \textbf{M2S} the two orders. Bold and underline denote the lowest and second-lowest corrected FID per column. Appendix~\ref{app:main} reports the remaining solvers and datasets.}
\label{tab:stages}
\setlength{\tabcolsep}{2pt}
\begin{tabular}{llrrrr@{\hspace{10pt}}llrrrr}\toprule
\multicolumn{2}{c}{} & \multicolumn{4}{c}{NFE} & \multicolumn{2}{c}{} & \multicolumn{4}{c}{NFE} \\
\cmidrule(lr){3-6}\cmidrule(lr){9-12}Dataset & Stage & 4 & 6 & 8 & 10 & Dataset & Stage & 4 & 6 & 8 & 10 \\
\midrule
\multirow{5}{*}{\textit{CIFAR-10}} & none & 67.31 & 35.86 & 22.49 & 15.85 & \multirow{5}{*}{\textit{ImageNet-64}} & none & 56.11 & 31.67 & 20.46 & 14.75 \\
 & S only & 40.72 & 22.84 & 14.88 & 10.92 &  & S only & 46.87 & 24.14 & 15.45 & 11.24 \\
 & M only & 32.59 & 17.79 & 10.17 & \underline{\phantom{0}7.35} &  & M only & 34.79 & 17.63 & 11.78 & \phantom{0}8.92 \\
 & M2S & \underline{27.33} & \underline{17.15} & \underline{\phantom{0}9.84} & \phantom{0}7.75 &  & M2S & \underline{33.58} & \underline{16.67} & \underline{11.47} & \underline{\phantom{0}8.87} \\
 & \textbf{S2M} (ours) & \textbf{24.58} & \textbf{13.04} & \textbf{\phantom{0}8.55} & \textbf{\phantom{0}6.47} &  & \textbf{S2M} (ours) & \textbf{33.45} & \textbf{15.96} & \textbf{10.95} & \textbf{\phantom{0}8.25} \\
\addlinespace[1.5pt]
\bottomrule\end{tabular}
\end{table}

\begin{table}[!t]\centering\small
\caption{Coefficients solved in different feature spaces. Top: FID ($\downarrow$) with Euler on CIFAR-10 and ImageNet-64, always scored with Inception. Bottom: FAD ($\downarrow$) and KL ($\downarrow$) for AudioLDM~2 on AudioCaps. CLAP is the deployed choice. Bold indicates the best feature space per column.}
\label{tab:fitspace}
\setlength{\tabcolsep}{6pt}
\begin{tabular}{lrrrrrr}\toprule
\multicolumn{7}{l}{\textit{EDM}} \\
 & \multicolumn{3}{c}{CIFAR-10} & \multicolumn{3}{c}{ImageNet-64} \\
\cmidrule(lr){2-4}\cmidrule(lr){5-7}Feature map $\varphi$ & NFE 4 & 6 & 8 & 4 & 6 & 8 \\
\midrule
Baseline & 67.31 & 35.86 & 22.49 & 56.11 & 31.67 & 20.46 \\
Inception & \textbf{24.58} & \textbf{13.04} & \textbf{\phantom{0}8.55} & \textbf{33.45} & 15.96 & 10.95 \\
DINOv2 & 24.64 & 15.47 & \phantom{0}9.02 & 34.24 & \textbf{15.87} & \textbf{10.71} \\
\midrule
\multicolumn{7}{l}{\textit{AudioLDM~2}} \\
 & \multicolumn{2}{c}{NFE 4} & \multicolumn{2}{c}{NFE 8} & \multicolumn{2}{c}{NFE 16} \\
\cmidrule(lr){2-3}\cmidrule(lr){4-5}\cmidrule(lr){6-7}Feature map $\varphi$ & FAD & KL & FAD & KL & FAD & KL \\
\midrule
Baseline & 14.91 & \phantom{0}3.16 & \phantom{0}8.86 & \phantom{0}2.01 & \phantom{0}4.18 & \phantom{0}1.71 \\
VGGish & 11.32 & \phantom{0}3.05 & \phantom{0}4.08 & \textbf{\phantom{0}1.85} & \phantom{0}2.52 & \phantom{0}1.65 \\
CLAP (deployed) & \textbf{11.30} & \phantom{0}3.00 & \textbf{\phantom{0}3.24} & \textbf{\phantom{0}1.85} & \textbf{\phantom{0}2.30} & \textbf{\phantom{0}1.64} \\
PANNs & 11.47 & \textbf{\phantom{0}2.99} & \phantom{0}3.81 & \textbf{\phantom{0}1.85} & \phantom{0}2.33 & \textbf{\phantom{0}1.64} \\
\bottomrule\end{tabular}
\end{table}

To assess perceptual quality, we ran a blind two-alternative forced-choice study on
DiT-XL/2 (ImageNet-256, guidance 1.5). For each of NFE 4, 6, and 8, 100 pairs were drawn
at random before any rating. Each pair shows the baseline sample and the same sample with ENCORE in
random order, and 31 participants were asked, for all 300 pairs, which image looks more realistic and has better visual quality.
The participants were volunteers from our institution who were not involved in this work, and all participants provided informed consent.
Participants chose ENCORE in 97.6\%, 92.2\%, and 86.7\% of the pairs at NFE 4, 6, and 8 (Table~\ref{tab:human}), so the improvement is visible to human raters and not only in FID.

\subsection{Ablations}\label{sec:ablation}

\paragraph{Stage necessity and order.}
Table~\ref{tab:stages} compares each stage on its own with the two orders. S2M reaches the lowest
FID in every column. M2S comes second in seven of the eight columns, so applying both stages yields most of the improvement in either order. Across the full grid, S2M reaches a lower FID than M2S in
46 of the 64 settings and ties in 3. The main exception is FFHQ-64, where M2S reaches a
lower FID than S2M in 12 of the 16 settings. There, the baseline has the smallest band-power deficit of the four datasets in
13 of the 16 settings, and Stage~\textbf{S} alone gives the smallest relative FID reduction in 11 of the 16 settings (Appendix~\ref{app:ffhq}). In Table~\ref{tab:stages}, each stage alone also lowers FID, and the coefficients lower it more than the band gains in every column. The improvement
from the band gains is largest at NFE 4 and shrinks as the NFE grows, as in Figure~\ref{fig:diagnosis}.

\paragraph{Feature space of the coefficients.}
In Table~\ref{tab:fitspace}, we solve the coefficients in other feature spaces. On the pixel-space models, DINOv2 \citep{oquab2024dinov2} instead of Inception lowers the Inception FID by nearly as much, and on ImageNet-64 at NFE 6 and 8, the DINOv2 solve reaches a lower FID. On audio, the deployed CLAP computes
neither FAD nor KL. Yet the CLAP solve reaches a lower FAD at all three NFEs than the solve in
VGGish, the FAD network, and the three solves in VGGish, CLAP, and PANNs \citep{kong2020panns} differ in KL by at most $0.06$, so the improvement holds across feature spaces for image and audio.

\paragraph{Simple baselines.}
Appendix~\ref{app:baselines} compares ENCORE with four simple baselines on the four datasets at NFE 4 and 8. \emph{Fixed extrapolation} moves the final sample along its last denoising difference, $x_N+c\,d_1$. \emph{S + Fixed extrapolation} applies Stage~\textbf{S} first. \emph{Sharpening} is unsharp masking, and \emph{PCA directions} replaces $d_k$ by the principal directions computed from the calibration pairs. Fixed extrapolation recovers 43--89\% of the FID reduction of ENCORE in 7 of the 8 settings on CIFAR-10 and ImageNet-64 at NFE 4, and has a lower FID than ENCORE in 4 of the 32 settings. S + Fixed extrapolation has a lower FID than Fixed extrapolation in 22 settings, but a lower FID than ENCORE in only 1. Sharpening and PCA directions reach a lower FID than ENCORE in none.

\paragraph{Application to other settings.}
The band gains and coefficients are calibrated for one model, solver, NFE, and guidance scale. To test whether a
calibration transfers to other settings, we apply it unchanged (Appendix~\ref{app:transfer}). On the four pixel-space datasets,
the calibration at NFE 6 lowers FID at NFE 4 and 8 in 24 of the 32 settings, including all 16 with Euler and DPM++(2M) but only 8 of the 16 with UniPC(3M) and iPNDM(4M).
On the two image latent diffusion models, the calibration at the guidance scale of the main experiments lowers FID at 5 of the 6 other
guidance scales. The exception is DiT-XL/2 at guidance 4.0, where FID rises from 15.09 to 16.46. On Stable Diffusion~1.4, the calibration on MS-COCO captions raises HPSv2.1 and ImageReward on PartiPrompts \citep{yu2022parti}, and the calibration on
PartiPrompts lowers FID on MS-COCO, at every NFE.

\paragraph{Computational cost.}
All wall-clock times are measured on one RTX 4090. Calibration has two parts. The
64-step target set is drawn once per model and solver and reused for every NFE. It takes
66\,s on CIFAR-10 and 337\,s on AudioLDM~2. For each NFE, one few-step set is drawn and $\gamma$ and $a$ are solved on it. At NFE 4, this second part takes 9\,s on CIFAR-10 and 329\,s on AudioLDM~2. Applying the correction adds
0.26--2.10\% to the time of one sample.

\section{Conclusion}
We present ENCORE, a training-free, post-hoc correction that operates on the sample set rather
than on a single trajectory. Few-step samples deviate from many-step samples in two distributional
ways: a power deficit across frequency bands and a shift of the feature mean. Neither is observable within one trajectory, yet both are statistics of the set and can therefore be measured and corrected after sampling. ENCORE reduces both in closed form using the differences between
denoising outputs that the sampler has already computed, at no additional network evaluation per
sample, without training, and without real data. It improves sample quality across pixel-space, image
latent, and audio latent diffusion models. An interesting direction for future work is a theoretical argument for why $d_k$ yields a smaller approximation error of the linear-displacement assumption than other directions, and why applying Stage~\textbf{S} first reduces it (Appendix~\ref{app:stages}). Statistics beyond these two moments, such as a wavelet
transform or maximum mean discrepancy, are also worth exploring.

\subsection*{AI use statement}

We used generative AI tools to implement and run the experiment code, and to draft and revise the
prose of this paper. We formulated the hypothesis, designed the experiments, and interpreted the
results. We take responsibility for the final content of this work, including text, claims or
artifacts produced with the aid of generative AI.

\subsection*{Ethics statement}

Generative models of images and audio can be used to synthesize inappropriate or misleading content,
and any work that improves what they return inherits that potential. This paper contributes a correction applied after sampling to checkpoints that already exist. It trains nothing, releases no
data, and does not change what a checkpoint is able to generate. We therefore see no hazard specific
to this work beyond the one it inherits. All datasets we use are public benchmarks.

\subsection*{Reproducibility statement}

Section~\ref{sec:method} gives the method and its hyperparameters. Algorithms~\ref{alg:calib} and~\ref{alg:apply} state the calibration and what is applied at generation, in pseudo-code. Section~\ref{sec:setup} gives the
evaluation protocol, including the sample counts, the reference statistics of each family, and the
separation between the calibration and evaluation samples.

\bibliography{iclr2027_conference}

\begin{thebibliography}{56}
\providecommand{\natexlab}[1]{#1}
\providecommand{\url}[1]{\texttt{#1}}
\expandafter\ifx\csname urlstyle\endcsname\relax
  \providecommand{\doi}[1]{doi: #1}\else
  \providecommand{\doi}{doi: \begingroup \urlstyle{rm}\Url}\fi

\bibitem[Bi{\'n}kowski et~al.(2018)Bi{\'n}kowski, Sutherland, Arbel, and Gretton]{binkowski2018demystifying}
Miko{\l}aj Bi{\'n}kowski, Danica~J. Sutherland, Michael Arbel, and Arthur Gretton.
\newblock Demystifying {MMD} {GANs}.
\newblock In \emph{International Conference on Learning Representations}, 2018.

\bibitem[Chen et~al.(2024)Chen, Zhou, Wang, Shen, and Lyu]{chen2024gits}
Defang Chen, Zhenyu Zhou, Can Wang, Chunhua Shen, and Siwei Lyu.
\newblock On the trajectory regularity of {ODE}-based diffusion sampling.
\newblock In \emph{International Conference on Machine Learning}, 2024.

\bibitem[Chen et~al.(2025)Chen, Zhou, Wang, and Lyu]{chen2025geometric}
Defang Chen, Zhenyu Zhou, Can Wang, and Siwei Lyu.
\newblock Geometric regularity in deterministic sampling dynamics of diffusion-based generative models.
\newblock \emph{Journal of Statistical Mechanics: Theory and Experiment}, 2025\penalty0 (12):\penalty0 124002, 2025.

\bibitem[Choi et~al.(2025)Choi, Kang, and Han]{rxdpm2025}
Jinyoung Choi, Junoh Kang, and Bohyung Han.
\newblock Enhanced diffusion sampling via extrapolation with multiple {ODE} solutions.
\newblock In \emph{International Conference on Learning Representations}, 2025.

\bibitem[Choi et~al.(2020)Choi, Uh, Yoo, and Ha]{choi2020starganv2}
Yunjey Choi, Youngjung Uh, Jaejun Yoo, and Jung-Woo Ha.
\newblock {StarGAN} v2: Diverse image synthesis for multiple domains.
\newblock In \emph{IEEE/CVF Conference on Computer Vision and Pattern Recognition}, 2020.

\bibitem[Davidson et~al.(2026)Davidson, Issachar, and Benaim]{davidson2026cns}
Hadar Davidson, Noam Issachar, and Sagie Benaim.
\newblock Colored noise diffusion sampling.
\newblock In \emph{Advances in Neural Information Processing Systems}, 2026.

\bibitem[Deng et~al.(2009)Deng, Dong, Socher, Li, Li, and Fei-Fei]{deng2009imagenet}
Jia Deng, Wei Dong, Richard Socher, Li-Jia Li, Kai Li, and Li~Fei-Fei.
\newblock {ImageNet}: A large-scale hierarchical image database.
\newblock In \emph{IEEE Conference on Computer Vision and Pattern Recognition}, 2009.

\bibitem[Dhariwal \& Nichol(2021)Dhariwal and Nichol]{dhariwal2021adm}
Prafulla Dhariwal and Alexander Nichol.
\newblock Diffusion models beat {GAN}s on image synthesis.
\newblock In \emph{Advances in Neural Information Processing Systems}, 2021.

\bibitem[Esser et~al.(2024)Esser, Kulal, Blattmann, Entezari, M{\"u}ller, Saini, Levi, Lorenz, Sauer, Boesel, Podell, Dockhorn, English, and Rombach]{esser2024sd3}
Patrick Esser, Sumith Kulal, Andreas Blattmann, Rahim Entezari, Jonas M{\"u}ller, Harry Saini, Yam Levi, Dominik Lorenz, Axel Sauer, Frederic Boesel, Dustin Podell, Tim Dockhorn, Zion English, and Robin Rombach.
\newblock Scaling rectified flow transformers for high-resolution image synthesis.
\newblock In \emph{International Conference on Machine Learning}, 2024.

\bibitem[Frankel et~al.(2025)Frankel, Chen, Li, Koh, Ratliff, and Oh]{frankel2025s4s}
Eric Frankel, Sitan Chen, Jerry Li, Pang~Wei Koh, Lillian~J. Ratliff, and Sewoong Oh.
\newblock {S4S}: Solving for a fast diffusion model solver.
\newblock In \emph{International Conference on Machine Learning}, 2025.

\bibitem[Hessel et~al.(2021)Hessel, Holtzman, Forbes, Le~Bras, and Choi]{hessel2021clipscore}
Jack Hessel, Ari Holtzman, Maxwell Forbes, Ronan Le~Bras, and Yejin Choi.
\newblock {CLIPScore}: A reference-free evaluation metric for image captioning.
\newblock In \emph{Conference on Empirical Methods in Natural Language Processing}, 2021.

\bibitem[Heusel et~al.(2017)Heusel, Ramsauer, Unterthiner, Nessler, and Hochreiter]{heusel2017fid}
Martin Heusel, Hubert Ramsauer, Thomas Unterthiner, Bernhard Nessler, and Sepp Hochreiter.
\newblock {GANs} trained by a two time-scale update rule converge to a local {Nash} equilibrium.
\newblock In \emph{Advances in Neural Information Processing Systems}, 2017.

\bibitem[Ho \& Salimans(2022)Ho and Salimans]{ho2022cfg}
Jonathan Ho and Tim Salimans.
\newblock Classifier-free diffusion guidance.
\newblock \emph{arXiv preprint arXiv:2207.12598}, 2022.

\bibitem[Ho et~al.(2020)Ho, Jain, and Abbeel]{ho2020ddpm}
Jonathan Ho, Ajay Jain, and Pieter Abbeel.
\newblock Denoising diffusion probabilistic models.
\newblock In \emph{Advances in Neural Information Processing Systems}, 2020.

\bibitem[Karras et~al.(2019)Karras, Laine, and Aila]{karras2019stylegan}
Tero Karras, Samuli Laine, and Timo Aila.
\newblock A style-based generator architecture for generative adversarial networks.
\newblock In \emph{IEEE/CVF Conference on Computer Vision and Pattern Recognition}, 2019.

\bibitem[Karras et~al.(2022)Karras, Aittala, Aila, and Laine]{karras2022edm}
Tero Karras, Miika Aittala, Timo Aila, and Samuli Laine.
\newblock Elucidating the design space of diffusion-based generative models.
\newblock In \emph{Advances in Neural Information Processing Systems}, 2022.

\bibitem[Kilgour et~al.(2019)Kilgour, Zuluaga, Roblek, and Sharifi]{kilgour2019fad}
Kevin Kilgour, Mauricio Zuluaga, Dominik Roblek, and Matthew Sharifi.
\newblock Fr\'echet audio distance: A reference-free metric for evaluating music enhancement algorithms.
\newblock In \emph{Interspeech}, 2019.

\bibitem[Kim et~al.(2019)Kim, Kim, Lee, and Kim]{kim2019audiocaps}
Chris~Dongjoo Kim, Byeongchang Kim, Hyunmin Lee, and Gunhee Kim.
\newblock {AudioCaps}: Generating captions for audios in the wild.
\newblock In \emph{Conference of the North American Chapter of the Association for Computational Linguistics}, 2019.

\bibitem[Kong et~al.(2020)Kong, Cao, Iqbal, Wang, Wang, and Plumbley]{kong2020panns}
Qiuqiang Kong, Yin Cao, Turab Iqbal, Yuxuan Wang, Wenwu Wang, and Mark~D. Plumbley.
\newblock {PANNs}: Large-scale pretrained audio neural networks for audio pattern recognition.
\newblock \emph{IEEE/ACM Transactions on Audio, Speech, and Language Processing}, 28:\penalty0 2880--2894, 2020.

\bibitem[Krizhevsky(2009)]{krizhevsky2009cifar}
Alex Krizhevsky.
\newblock Learning multiple layers of features from tiny images.
\newblock Technical report, University of Toronto, 2009.

\bibitem[Kynk{\"a}{\"a}nniemi et~al.(2019)Kynk{\"a}{\"a}nniemi, Karras, Laine, Lehtinen, and Aila]{kynkaanniemi2019precision}
Tuomas Kynk{\"a}{\"a}nniemi, Tero Karras, Samuli Laine, Jaakko Lehtinen, and Timo Aila.
\newblock Improved precision and recall metric for assessing generative models.
\newblock In \emph{Advances in Neural Information Processing Systems}, 2019.

\bibitem[Kynk{\"a}{\"a}nniemi et~al.(2023)Kynk{\"a}{\"a}nniemi, Karras, Aittala, Aila, and Lehtinen]{kynkaanniemi2023role}
Tuomas Kynk{\"a}{\"a}nniemi, Tero Karras, Miika Aittala, Timo Aila, and Jaakko Lehtinen.
\newblock The role of {ImageNet} classes in {F}r\'echet inception distance.
\newblock In \emph{International Conference on Learning Representations}, 2023.

\bibitem[Lin et~al.(2024)Lin, Liu, Li, and Yang]{lin2024commonschedules}
Shanchuan Lin, Bingchen Liu, Jiashi Li, and Xiao Yang.
\newblock Common diffusion noise schedules and sample steps are flawed.
\newblock In \emph{IEEE/CVF Winter Conference on Applications of Computer Vision}, 2024.

\bibitem[Lin et~al.(2014)Lin, Maire, Belongie, Hays, Perona, Ramanan, Doll{\'a}r, and Zitnick]{lin2014coco}
Tsung-Yi Lin, Michael Maire, Serge Belongie, James Hays, Pietro Perona, Deva Ramanan, Piotr Doll{\'a}r, and C.~Lawrence Zitnick.
\newblock {Microsoft COCO}: Common objects in context.
\newblock In \emph{European Conference on Computer Vision}, 2014.

\bibitem[Liu et~al.(2024)Liu, Yuan, Liu, Mei, Kong, Tian, Wang, Wang, Wang, and Plumbley]{liu2024audioldm2}
Haohe Liu, Yi~Yuan, Xubo Liu, Xinhao Mei, Qiuqiang Kong, Qiao Tian, Yuping Wang, Wenwu Wang, Yuxuan Wang, and Mark~D. Plumbley.
\newblock {AudioLDM 2}: Learning holistic audio generation with self-supervised pretraining.
\newblock \emph{IEEE/ACM Transactions on Audio, Speech, and Language Processing}, 32:\penalty0 2871--2883, 2024.

\bibitem[Liu et~al.(2022)Liu, Ren, Lin, and Zhao]{liu2022pndm}
Luping Liu, Yi~Ren, Zhijie Lin, and Zhou Zhao.
\newblock Pseudo numerical methods for diffusion models on manifolds.
\newblock In \emph{International Conference on Learning Representations}, 2022.

\bibitem[Lu et~al.(2022{\natexlab{a}})Lu, Zhou, Bao, Chen, Li, and Zhu]{lu2022dpmsolver}
Cheng Lu, Yuhao Zhou, Fan Bao, Jianfei Chen, Chongxuan Li, and Jun Zhu.
\newblock {DPM-Solver}: A fast {ODE} solver for diffusion probabilistic model sampling in around 10 steps.
\newblock In \emph{Advances in Neural Information Processing Systems}, 2022{\natexlab{a}}.

\bibitem[Lu et~al.(2022{\natexlab{b}})Lu, Zhou, Bao, Chen, Li, and Zhu]{lu2022dpmsolverpp}
Cheng Lu, Yuhao Zhou, Fan Bao, Jianfei Chen, Chongxuan Li, and Jun Zhu.
\newblock {DPM-Solver++}: Fast solver for guided sampling of diffusion probabilistic models.
\newblock \emph{arXiv preprint arXiv:2211.01095}, 2022{\natexlab{b}}.

\bibitem[Oquab et~al.(2024)Oquab, Darcet, Moutakanni, Vo, Szafraniec, Khalidov, Fernandez, Haziza, Massa, El-Nouby, Assran, Ballas, Galuba, Howes, Huang, Li, Misra, Rabbat, Sharma, Synnaeve, Xu, J{\'e}gou, Mairal, Labatut, Joulin, and Bojanowski]{oquab2024dinov2}
Maxime Oquab, Timoth{\'e}e Darcet, Th{\'e}o Moutakanni, Huy~V. Vo, Marc Szafraniec, Vasil Khalidov, Pierre Fernandez, Daniel Haziza, Francisco Massa, Alaaeldin El-Nouby, Mahmoud Assran, Nicolas Ballas, Wojciech Galuba, Russell Howes, Po-Yao Huang, Shang-Wen Li, Ishan Misra, Michael Rabbat, Vasu Sharma, Gabriel Synnaeve, Hu~Xu, Herv{\'e} J{\'e}gou, Julien Mairal, Patrick Labatut, Armand Joulin, and Piotr Bojanowski.
\newblock {DINOv2}: Learning robust visual features without supervision.
\newblock \emph{Transactions on Machine Learning Research}, 2024.

\bibitem[Peebles \& Xie(2023)Peebles and Xie]{peebles2023dit}
William Peebles and Saining Xie.
\newblock Scalable diffusion models with transformers.
\newblock In \emph{IEEE/CVF International Conference on Computer Vision}, 2023.

\bibitem[Peng \& Gao(2026)Peng and Gao]{peng2026bfr}
Xin Peng and Ang Gao.
\newblock Rethinking refinement: Correcting generative bias without noise injection.
\newblock \emph{arXiv preprint arXiv:2601.21182}, 2026.

\bibitem[Podell et~al.(2024)Podell, English, Lacey, Blattmann, Dockhorn, M{\"u}ller, Penna, and Rombach]{podell2024sdxl}
Dustin Podell, Zion English, Kyle Lacey, Andreas Blattmann, Tim Dockhorn, Jonas M{\"u}ller, Joe Penna, and Robin Rombach.
\newblock {SDXL}: Improving latent diffusion models for high-resolution image synthesis.
\newblock In \emph{International Conference on Learning Representations}, 2024.

\bibitem[Rombach et~al.(2022)Rombach, Blattmann, Lorenz, Esser, and Ommer]{rombach2022ldm}
Robin Rombach, Andreas Blattmann, Dominik Lorenz, Patrick Esser, and Bj{\"o}rn Ommer.
\newblock High-resolution image synthesis with latent diffusion models.
\newblock In \emph{IEEE/CVF Conference on Computer Vision and Pattern Recognition}, 2022.

\bibitem[Salimans \& Ho(2022)Salimans and Ho]{salimans2022progressive}
Tim Salimans and Jonathan Ho.
\newblock Progressive distillation for fast sampling of diffusion models.
\newblock In \emph{International Conference on Learning Representations}, 2022.

\bibitem[Schioppa \& Salimans(2026)Schioppa and Salimans]{schioppa2026covariance}
Andrea Schioppa and Tim Salimans.
\newblock Covariance-aware sampling for diffusion models.
\newblock \emph{arXiv preprint arXiv:2605.13910}, 2026.

\bibitem[Song et~al.(2021{\natexlab{a}})Song, Meng, and Ermon]{song2021ddim}
Jiaming Song, Chenlin Meng, and Stefano Ermon.
\newblock Denoising diffusion implicit models.
\newblock In \emph{International Conference on Learning Representations}, 2021{\natexlab{a}}.

\bibitem[Song et~al.(2021{\natexlab{b}})Song, Sohl-Dickstein, Kingma, Kumar, Ermon, and Poole]{song2021sde}
Yang Song, Jascha Sohl-Dickstein, Diederik~P Kingma, Abhishek Kumar, Stefano Ermon, and Ben Poole.
\newblock Score-based generative modeling through stochastic differential equations.
\newblock In \emph{International Conference on Learning Representations}, 2021{\natexlab{b}}.

\bibitem[Song et~al.(2023)Song, Dhariwal, Chen, and Sutskever]{song2023consistency}
Yang Song, Prafulla Dhariwal, Mark Chen, and Ilya Sutskever.
\newblock Consistency models.
\newblock In \emph{International Conference on Machine Learning}, 2023.

\bibitem[Stein et~al.(2023)Stein, Cresswell, Hosseinzadeh, Sui, Ross, Villecroze, Liu, Caterini, Taylor, and Loaiza-Ganem]{stein2023exposing}
George Stein, Jesse~C. Cresswell, Rasa Hosseinzadeh, Yi~Sui, Brendan~Leigh Ross, Valentin Villecroze, Zhaoyan Liu, Anthony~L. Caterini, J.~Eric~T. Taylor, and Gabriel Loaiza-Ganem.
\newblock Exposing flaws of generative model evaluation metrics and their unfair treatment of diffusion models.
\newblock In \emph{Advances in Neural Information Processing Systems}, 2023.

\bibitem[Tan et~al.(2026)Tan, Wang, Bertozzi, and Ryu]{tan2025stork}
Zheng Tan, Weizhen Wang, Andrea~L. Bertozzi, and Ernest~K. Ryu.
\newblock {STORK}: Faster diffusion and flow matching sampling by resolving both stiffness and structure-dependence.
\newblock In \emph{International Conference on Learning Representations}, 2026.

\bibitem[Wang et~al.(2025{\natexlab{a}})Wang, Cai, Li, Peng, and Su]{wang2025pfdiff}
Guangyi Wang, Yuren Cai, Lijiang Li, Wei Peng, and Songzhi Su.
\newblock {PFDiff}: Training-free acceleration of diffusion models combining past and future scores.
\newblock In \emph{International Conference on Learning Representations}, 2025{\natexlab{a}}.

\bibitem[Wang et~al.(2025{\natexlab{b}})Wang, Peng, Li, Chen, Cai, and Su]{wang2025pas}
Guangyi Wang, Wei Peng, Lijiang Li, Wenyu Chen, Yuren Cai, and Songzhi Su.
\newblock Diffusion sampling correction via approximately 10 parameters.
\newblock In \emph{International Conference on Machine Learning}, 2025{\natexlab{b}}.

\bibitem[Watson et~al.(2022)Watson, Chan, Ho, and Norouzi]{watson2022learning}
Daniel Watson, William Chan, Jonathan Ho, and Mohammad Norouzi.
\newblock Learning fast samplers for diffusion models by differentiating through sample quality.
\newblock In \emph{International Conference on Learning Representations}, 2022.

\bibitem[Wu et~al.(2023{\natexlab{a}})Wu, Hao, Sun, Chen, Zhu, Zhao, and Li]{wu2023hps}
Xiaoshi Wu, Yiming Hao, Keqiang Sun, Yixiong Chen, Feng Zhu, Rui Zhao, and Hongsheng Li.
\newblock Human preference score v2: A solid benchmark for evaluating human preferences of text-to-image synthesis.
\newblock \emph{arXiv preprint arXiv:2306.09341}, 2023{\natexlab{a}}.

\bibitem[Wu et~al.(2023{\natexlab{b}})Wu, Chen, Zhang, Hui, Berg-Kirkpatrick, and Dubnov]{wu2023clap}
Yusong Wu, Ke~Chen, Tianyu Zhang, Yuchen Hui, Taylor Berg-Kirkpatrick, and Shlomo Dubnov.
\newblock Large-scale contrastive language-audio pretraining with feature fusion and keyword-to-caption augmentation.
\newblock In \emph{IEEE International Conference on Acoustics, Speech and Signal Processing}, 2023{\natexlab{b}}.

\bibitem[Xu et~al.(2023)Xu, Liu, Wu, Tong, Li, Ding, Tang, and Dong]{xu2023imagereward}
Jiazheng Xu, Xiao Liu, Yuchen Wu, Yuxuan Tong, Qinkai Li, Ming Ding, Jie Tang, and Yuxiao Dong.
\newblock {ImageReward}: Learning and evaluating human preferences for text-to-image generation.
\newblock In \emph{Advances in Neural Information Processing Systems}, 2023.

\bibitem[Yu et~al.(2022)Yu, Xu, Koh, Luong, Baid, Wang, Vasudevan, Ku, Yang, Ayan, Hutchinson, Han, Parekh, Li, Zhang, Baldridge, and Wu]{yu2022parti}
Jiahui Yu, Yuanzhong Xu, Jing~Yu Koh, Thang Luong, Gunjan Baid, Zirui Wang, Vijay Vasudevan, Alexander Ku, Yinfei Yang, Burcu~Karagol Ayan, Ben Hutchinson, Wei Han, Zarana Parekh, Xin Li, Han Zhang, Jason Baldridge, and Yonghui Wu.
\newblock Scaling autoregressive models for content-rich text-to-image generation.
\newblock \emph{Transactions on Machine Learning Research}, 2022.

\bibitem[Zhang et~al.(2023)Zhang, Niwa, and Kleijn]{zhang2023ladpm}
Guoqiang Zhang, Kenta Niwa, and W.~Bastiaan Kleijn.
\newblock Lookahead diffusion probabilistic models for refining mean estimation.
\newblock In \emph{IEEE/CVF Conference on Computer Vision and Pattern Recognition}, 2023.

\bibitem[Zhang et~al.(2024)Zhang, Niwa, and Kleijn]{zhang2024iia}
Guoqiang Zhang, Kenta Niwa, and W.~Bastiaan Kleijn.
\newblock On accelerating diffusion-based sampling processes via improved integration approximation.
\newblock In \emph{International Conference on Learning Representations}, 2024.

\bibitem[Zhang \& Chen(2023)Zhang and Chen]{zhang2023deis}
Qinsheng Zhang and Yongxin Chen.
\newblock Fast sampling of diffusion models with exponential integrator.
\newblock In \emph{International Conference on Learning Representations}, 2023.

\bibitem[Zhang et~al.(2018)Zhang, Isola, Efros, Shechtman, and Wang]{zhang2018lpips}
Richard Zhang, Phillip Isola, Alexei~A. Efros, Eli Shechtman, and Oliver Wang.
\newblock The unreasonable effectiveness of deep features as a perceptual metric.
\newblock In \emph{IEEE Conference on Computer Vision and Pattern Recognition}, 2018.

\bibitem[Zhao et~al.(2023)Zhao, Bai, Rao, Zhou, and Lu]{zhao2023unipc}
Wenliang Zhao, Lujia Bai, Yongming Rao, Jie Zhou, and Jiwen Lu.
\newblock {UniPC}: A unified predictor-corrector framework for fast sampling of diffusion models.
\newblock In \emph{Advances in Neural Information Processing Systems}, 2023.

\bibitem[Zhao et~al.(2024)Zhao, Wang, Zhou, and Lu]{zhao2024dcsolver}
Wenliang Zhao, Haolin Wang, Jie Zhou, and Jiwen Lu.
\newblock {DC-Solver}: Improving predictor-corrector diffusion sampler via dynamic compensation.
\newblock In \emph{European Conference on Computer Vision}, 2024.

\bibitem[Zheng et~al.(2026)Zheng, Zhou, Chen, Wang, and Chen]{zheng2026leap}
Haowei Zheng, Zhenyu Zhou, Jiawei Chen, Can Wang, and Defang Chen.
\newblock {LEAP}: Accelerating {ODE}-based diffusion sampling with optimal linear leaps.
\newblock In \emph{ACM International Conference on Multimedia}, 2026.

\bibitem[Zheng et~al.(2023)Zheng, Lu, Chen, and Zhu]{zheng2023dpmsolverv3}
Kaiwen Zheng, Cheng Lu, Jianfei Chen, and Jun Zhu.
\newblock {DPM-Solver-v3}: Improved diffusion {ODE} solver with empirical model statistics.
\newblock In \emph{Advances in Neural Information Processing Systems}, 2023.

\bibitem[Zhou et~al.(2024)Zhou, Chen, Wang, and Chen]{zhou2024amed}
Zhenyu Zhou, Defang Chen, Can Wang, and Chun Chen.
\newblock Fast {ODE}-based sampling for diffusion models in around 5 steps.
\newblock In \emph{IEEE/CVF Conference on Computer Vision and Pattern Recognition}, 2024.

\end{thebibliography}
\bibliographystyle{iclr2027_conference}

\clearpage
\appendix

\section{Model Target versus Real-Data Target}\label{app:notmetric}
The calibration target of ENCORE is a 64-step run of the same model, and no real data
is used. We provide an ablation on this choice in Table~\ref{tab:target}, where the
target is replaced by real data: the band gains are solved to match the power spectrum of real
images, and the coefficients are solved to match the Inception mean of the reference images. On the
four pixel-space datasets
with Euler at NFE 4, the real-data target scores better than the 64-step target on
FFHQ-64 and scores worse on the other three datasets. The choice of target is therefore not critical, and we keep the
64-step target because it requires no real data.

\begin{table}[htbp]\centering\small
\caption{Ablation on the calibration target. FID at 50,000 samples with Euler at NFE 4 on
the four pixel-space datasets. The 64-step target is the one ENCORE uses. The real-data
target replaces it with the power spectrum of real images and the Inception mean of the reference
images.}
\label{tab:target}
\begin{tabular}{lrrr}\toprule
Dataset & Baseline & 64-step target & Real-data target \\
\midrule
CIFAR-10 & 67.31 & 24.58 & 25.61 \\
FFHQ-64 & 57.47 & 38.72 & 38.62 \\
AFHQv2-64 & 29.12 & 21.54 & 21.79 \\
ImageNet-64 & 56.11 & 33.45 & 35.10 \\
\bottomrule\end{tabular}
\end{table}

\section{Implementation and Evaluation Details}\label{app:impl}
\paragraph{Models and evaluation.} The pixel-space models are the EDM checkpoints, and FID is
measured against the reference statistics released with them. We use the polynomial time schedule with $\rho = 7$, $\sigma_{\min} = 0.002$, and $\sigma_{\max} = 80$, and the logSNR schedule for UniPC(3M). DiT-XL/2 runs at guidance $1.5$,
and FID is measured against the ADM reference batch. SD~1.4 runs at guidance $7.5$ on 30,000 randomly drawn captions of MS-COCO val2014, and FID is measured against the first 30,000 images. Its calibration uses 1,000 captions randomly sampled from the remaining captions. AudioLDM~2 runs at its default guidance of $3.5$ on the 957 AudioCaps test
clips. FAD is measured on VGGish features and KL on PANNs CNN14 logits, the defaults of the AudioLDM evaluation toolkit \citep{liu2024audioldm2}. The coefficients are solved
in CLAP on captions from the AudioCaps validation split. The band split uses $16$ radial
bands of equal width for images and $16$ log-spaced bands on the waveform for audio.

\paragraph{Baselines.} The published methods we stack on, PAS and GITS, run from their official
code at their default settings on the EDM checkpoint, and every row of theirs is our own run. The target for iPNDM(3M) and PAS uses iPNDM(4M).

\section{Additional Experimental Results}\label{app:tables}
This appendix collects the tables behind the main text and the remaining ablations. Unless stated
otherwise in a caption, the checkpoints, samplers, and evaluation protocol are those of
Section~\ref{sec:setup} and Appendix~\ref{app:impl}.

\subsection{\texorpdfstring{Band Power and Feature-Mean Discrepancy After Each Stage}{Band Power and Feature-Mean Discrepancy After Each Stage}}\label{app:bandres}

Stage~\textbf{S} rescales the band power to the target, and Stage~\textbf{M} then adds the rescaled differences, which changes the band power again (Section~\ref{sec:spectral}). Table~\ref{tab:diag} reports the band power and the mean distance to the target after each stage. After Stage~\textbf{S} alone, the 16 band powers lie between 0.90 and 1.08 of the target in all 64 settings. After both stages, they lie between 0.73 and 4.12, so the final sample does not keep the band power that Stage~\textbf{S} matched. In exchange, the mean distance after both stages is lower than that of the baseline in 63 of the 64 settings and equal in the remaining one.

\begin{table}[htbp]\centering\footnotesize\renewcommand{\arraystretch}{0.9}
\caption{Band power and feature mean after each stage on all four datasets, on the held-out half of the calibration pairs. Each block shows the baseline (\emph{none}) and the samples after Stage~\textbf{S} alone (\emph{S only}) and after both stages (\emph{Ours}). \emph{Band power} and \emph{Mean distance} denote the lowest and highest of the 16 band powers relative to the 64-step target and the L2 distance from the mean Inception feature to that of the target, respectively. Bold indicates the lowest mean distance per setting.}
\label{tab:diag}
\setlength{\tabcolsep}{2.8pt}
\begin{tabular}{llcrcrcrcr}\toprule
 & & \multicolumn{2}{c}{NFE 4} & \multicolumn{2}{c}{NFE 6} & \multicolumn{2}{c}{NFE 8} & \multicolumn{2}{c}{NFE 10} \\ \cmidrule(lr){3-4}\cmidrule(lr){5-6}\cmidrule(lr){7-8}\cmidrule(lr){9-10}
 &  & Band & Mean & Band & Mean & Band & Mean & Band & Mean \\
Solver & Method & power & distance & power & distance & power & distance & power & distance \\
\midrule
\multicolumn{10}{l}{\textit{CIFAR-10}} \\
Euler & none & 0.03--0.43 & 5.59 & 0.06--0.57 & 3.79 & 0.11--0.67 & 2.79 & 0.16--0.73 & 2.19 \\
 & S only & 0.96--1.07 & 3.94 & 0.97--1.03 & 2.72 & 0.97--1.01 & 2.03 & 0.97--1.00 & 1.60 \\
 & Ours & 1.03--3.50 & \textbf{2.96} & 1.11--2.93 & \textbf{1.91} & 1.03--2.35 & \textbf{1.39} & 1.01--2.13 & \textbf{1.10} \\
\cmidrule(lr){1-10}
DPM++(2M) & none & 0.08--1.30 & 4.21 & 0.22--1.29 & 2.26 & 0.39--1.19 & 1.44 & 0.54--1.12 & 1.00 \\
 & S only & 0.98--1.02 & 3.16 & 0.91--1.01 & 1.77 & 0.91--1.01 & 1.22 & 0.93--1.01 & 0.89 \\
 & Ours & 1.22--4.12 & \textbf{2.54} & 0.92--2.33 & \textbf{1.32} & 0.86--1.60 & \textbf{0.90} & 0.89--1.33 & \textbf{0.65} \\
\cmidrule(lr){1-10}
UniPC(3M) & none & 0.08--0.59 & 4.71 & 0.34--1.05 & 2.05 & 0.87--1.20 & 0.99 & 0.93--1.22 & 0.74 \\
 & S only & 0.97--1.04 & 3.95 & 0.94--1.01 & 1.96 & 0.90--1.02 & 1.15 & 0.97--1.01 & 0.79 \\
 & Ours & 1.71--2.77 & \textbf{3.49} & 0.77--2.52 & \textbf{1.44} & 0.73--0.91 & \textbf{0.90} & 0.78--1.09 & \textbf{0.53} \\
\cmidrule(lr){1-10}
iPNDM(4M) & none & 0.13--0.73 & 3.29 & 0.51--0.91 & 1.48 & 0.77--0.99 & 0.78 & 0.86--1.01 & 0.49 \\
 & S only & 0.96--1.03 & 2.69 & 0.90--1.01 & 1.39 & 0.96--1.01 & 0.75 & 0.97--1.02 & 0.48 \\
 & Ours & 0.83--1.50 & \textbf{2.55} & 1.06--1.50 & \textbf{1.23} & 1.02--1.26 & \textbf{0.63} & 0.99--1.14 & \textbf{0.42} \\
\midrule
\multicolumn{10}{l}{\textit{FFHQ-64}} \\
Euler & none & 0.04--0.57 & 4.82 & 0.09--0.68 & 3.44 & 0.15--0.75 & 2.64 & 0.21--0.80 & 2.14 \\
 & S only & 0.99--1.07 & 4.15 & 0.99--1.06 & 3.10 & 0.99--1.03 & 2.43 & 0.99--1.03 & 1.97 \\
 & Ours & 1.07--2.69 & \textbf{3.58} & 1.15--2.34 & \textbf{2.57} & 1.16--2.02 & \textbf{1.99} & 1.23--1.96 & \textbf{1.62} \\
\cmidrule(lr){1-10}
DPM++(2M) & none & 0.17--1.16 & 3.26 & 0.43--1.19 & 2.01 & 0.63--1.12 & 1.48 & 0.76--1.08 & 1.14 \\
 & S only & 0.99--1.04 & 3.05 & 0.99--1.03 & 1.87 & 0.99--1.01 & 1.42 & 0.99--1.00 & 1.12 \\
 & Ours & 1.31--2.39 & \textbf{2.76} & 1.04--1.89 & \textbf{1.62} & 0.94--1.43 & \textbf{1.04} & 0.87--1.20 & \textbf{0.70} \\
\cmidrule(lr){1-10}
UniPC(3M) & none & 0.12--0.63 & 4.35 & 0.58--1.07 & 2.04 & 0.86--1.20 & 1.19 & 0.96--1.14 & 0.68 \\
 & S only & 0.98--1.08 & 4.02 & 0.99--1.03 & 2.14 & 0.99--1.01 & 1.20 & 0.99--1.01 & 0.66 \\
 & Ours & 1.27--2.39 & \textbf{3.45} & 0.95--1.61 & \textbf{1.73} & 0.95--1.03 & \textbf{0.92} & 0.81--0.95 & \textbf{0.45} \\
\cmidrule(lr){1-10}
iPNDM(4M) & none & 0.20--0.76 & 3.21 & 0.64--0.92 & 1.54 & 0.76--0.98 & 0.86 & 0.88--1.00 & 0.56 \\
 & S only & 0.99--1.04 & 3.12 & 0.99--1.01 & 1.51 & 0.98--1.00 & 0.85 & 0.99--1.00 & 0.56 \\
 & Ours & 1.22--1.80 & \textbf{2.79} & 1.17--1.44 & \textbf{1.37} & 1.02--1.24 & \textbf{0.76} & 0.98--1.07 & \textbf{0.52} \\
\midrule
\multicolumn{10}{l}{\textit{AFHQv2-64}} \\
Euler & none & 0.04--0.48 & 2.95 & 0.07--0.61 & 2.04 & 0.12--0.68 & 1.50 & 0.19--0.74 & 1.18 \\
 & S only & 0.99--1.01 & 2.48 & 0.98--1.01 & 1.70 & 1.00--1.02 & 1.27 & 1.00--1.02 & 1.02 \\
 & Ours & 1.02--2.48 & \textbf{2.31} & 1.03--2.19 & \textbf{1.54} & 1.10--2.16 & \textbf{1.15} & 1.00--1.65 & \textbf{0.92} \\
\cmidrule(lr){1-10}
DPM++(2M) & none & 0.15--1.14 & 2.06 & 0.33--1.19 & 1.33 & 0.57--1.12 & 0.89 & 0.72--1.08 & 0.64 \\
 & S only & 0.96--1.01 & 1.70 & 1.00--1.04 & 1.21 & 1.00--1.04 & 0.88 & 1.00--1.02 & 0.66 \\
 & Ours & 1.38--2.40 & \textbf{1.62} & 1.33--2.48 & \textbf{0.96} & 0.97--1.51 & \textbf{0.61} & 0.88--1.12 & \textbf{0.40} \\
\cmidrule(lr){1-10}
UniPC(3M) & none & 0.13--0.53 & 3.01 & 0.49--1.09 & 1.61 & 0.81--1.29 & 0.94 & 0.92--1.28 & 0.74 \\
 & S only & 0.99--1.02 & 2.73 & 0.97--1.01 & 1.63 & 0.99--1.03 & 0.90 & 0.99--1.03 & 0.68 \\
 & Ours & 1.12--2.32 & \textbf{2.41} & 0.98--2.38 & \textbf{1.35} & 0.92--1.08 & \textbf{0.77} & 0.80--1.07 & \textbf{0.41} \\
\cmidrule(lr){1-10}
iPNDM(4M) & none & 0.16--0.69 & 2.12 & 0.58--0.88 & 1.05 & 0.86--0.96 & 0.54 & 0.96--0.99 & 0.34 \\
 & S only & 0.96--1.00 & 1.97 & 1.00--1.04 & \textbf{1.03} & 0.99--1.02 & \textbf{0.53} & 0.99--1.01 & \textbf{0.33} \\
 & Ours & 1.22--1.56 & \textbf{1.91} & 0.91--1.00 & 1.04 & 0.95--1.01 & 0.54 & 0.84--0.93 & \textbf{0.33} \\
\midrule
\multicolumn{10}{l}{\textit{ImageNet-64}} \\
Euler & none & 0.02--0.47 & 4.16 & 0.04--0.60 & 2.92 & 0.08--0.68 & 2.19 & 0.13--0.74 & 1.76 \\
 & S only & 0.96--1.02 & 3.67 & 0.97--1.01 & 2.34 & 0.97--1.01 & 1.68 & 0.98--1.01 & 1.32 \\
 & Ours & 1.01--3.56 & \textbf{3.10} & 1.02--2.99 & \textbf{1.78} & 1.02--2.32 & \textbf{1.33} & 1.02--1.97 & \textbf{1.03} \\
\cmidrule(lr){1-10}
DPM++(2M) & none & 0.04--1.12 & 3.51 & 0.17--1.17 & 1.88 & 0.38--1.11 & 1.20 & 0.56--1.07 & 0.86 \\
 & S only & 0.95--1.01 & 2.94 & 0.97--1.00 & 1.46 & 0.99--1.01 & 0.96 & 0.99--1.01 & 0.74 \\
 & Ours & 1.48--2.54 & \textbf{2.87} & 1.13--2.65 & \textbf{1.36} & 1.03--1.60 & \textbf{0.90} & 1.02--1.58 & \textbf{0.67} \\
\cmidrule(lr){1-10}
UniPC(3M) & none & 0.03--0.46 & 4.31 & 0.31--0.90 & 1.67 & 0.77--1.06 & 1.01 & 0.90--1.11 & 0.77 \\
 & S only & 0.94--1.01 & 3.63 & 0.99--1.02 & 1.54 & 0.99--1.04 & 1.10 & 0.99--1.02 & 0.77 \\
 & Ours & 1.33--3.88 & \textbf{3.40} & 0.98--2.40 & \textbf{1.48} & 1.03--1.48 & \textbf{0.99} & 0.89--1.09 & \textbf{0.66} \\
\cmidrule(lr){1-10}
iPNDM(4M) & none & 0.04--0.67 & 3.23 & 0.34--0.85 & 1.56 & 0.61--0.94 & 0.90 & 0.78--0.97 & 0.61 \\
 & S only & 0.95--1.00 & 2.87 & 0.98--1.02 & 1.36 & 0.99--1.01 & 0.82 & 0.99--1.01 & 0.58 \\
 & Ours & 1.16--2.05 & \textbf{2.79} & 1.10--1.91 & \textbf{1.28} & 1.03--1.40 & \textbf{0.77} & 0.95--1.15 & \textbf{0.56} \\
\bottomrule\end{tabular}
\end{table}

\FloatBarrier
\subsection{\texorpdfstring{Band Power After Each Stage and the Direction of Stage M}{Band Power After Each Stage and the Direction of Stage M}}\label{app:stages}

\begin{figure}[htbp]\centering
\paperfig[width=0.95\linewidth]{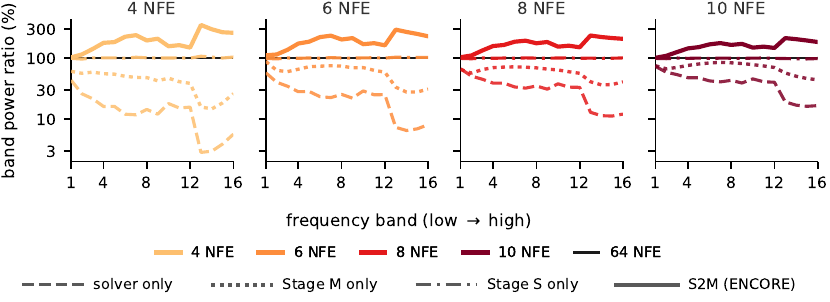}
\caption{\textbf{Band power after each stage.} Results use the Euler sampler on CIFAR-10 at NFE $\in \{4, 6, 8, 10\}$, against a 64-step target, on the held-out half of the calibration pairs. Band power ratio to the target in each frequency band. Dashed lines denote the baseline solver, dotted lines Stage~\textbf{M} alone, dash-dotted lines Stage~\textbf{S} alone, and solid lines both stages (S2M).}
\label{fig:bandstages}
\end{figure}

Stage~\textbf{M} changes the band power that Stage~\textbf{S} matched, and Stage~\textbf{M} relies on the linear-displacement assumption of Equation~\ref{eq:linearize}. We therefore measure what Stage~\textbf{S} contributes before Stage~\textbf{M}, and test whether the assumption depends on the directions $d_k$. Figure~\ref{fig:bandstages} shows the band power after each stage alone and after both, with the Euler sampler on CIFAR-10. The baseline lies between 0.03 and 0.73 of the target. After Stage~\textbf{M} alone, the band powers lie between 0.15 and 0.88, still below the target in every band at every NFE. After Stage~\textbf{S} alone, they lie between 0.96 and 1.07. After both stages they depart from the target again, between 1.01 and 3.50 (Table~\ref{tab:diag}). Matching the band power is therefore the target of Stage~\textbf{S} before Stage~\textbf{M}, and not a property of the final sample. Table~\ref{tab:lineardir} repeats the measurement of Table~\ref{tab:linear} with the directions of Stage~\textbf{M} changed. Replacing $d_k$ by random vectors of the same norm, with the coefficients solved again, raises the relative error from 0.31 to 1.12 on average over the 64 settings, and the error is higher than that of $d_k$ in all 64. Replacing $d_k$ by the $d_k$ of another sample of the same setting raises it to 1.57, again higher in all 64. The assumption therefore holds for $d_k$ because $d_k$ is taken from the trajectory of the sample it corrects. Removing Stage~\textbf{S} also raises the relative error, from 0.31 to 0.41 on average, and the error is higher in 45 of the 64 settings. Applying Stage~\textbf{S} first reduces the approximation error of Stage~\textbf{M}, so Stage~\textbf{S} matters even though Stage~\textbf{M} changes the band power that it matched.

\begin{table}[htbp]\centering\footnotesize\renewcommand{\arraystretch}{0.87}
\caption{Linear-displacement assumption of Equation~\ref{eq:linearize} with the directions of Stage~\textbf{M} changed, on the held-out half of the calibration pairs. For each solver, the rows use $d_k$ as deployed, random vectors of the same norm, and the $d_k$ of another sample of the same setting; $K$ and Stage~\textbf{S} are unchanged and the coefficients are solved again. \emph{Cosine} and \emph{Rel.\ error} denote the cosine between the predicted and the measured shift of the mean Inception feature and the norm of their difference $r(a)$ divided by the norm of the measured shift. Bold indicates the highest cosine and the lowest relative error of the three rows.}
\label{tab:lineardir}
\setlength{\tabcolsep}{1.6pt}
\begin{tabular}{llcccccccc}\toprule
 & & \multicolumn{2}{c}{NFE 4} & \multicolumn{2}{c}{NFE 6} & \multicolumn{2}{c}{NFE 8} & \multicolumn{2}{c}{NFE 10} \\ \cmidrule(lr){3-4}\cmidrule(lr){5-6}\cmidrule(lr){7-8}\cmidrule(lr){9-10}
Solver & Direction & Cosine & Rel.\ error & Cosine & Rel.\ error & Cosine & Rel.\ error & Cosine & Rel.\ error \\
\midrule
\multicolumn{10}{l}{\textit{CIFAR-10}} \\
Euler & $d_k$ & \textbf{0.98} & \textbf{0.29} & \textbf{0.99} & \textbf{0.22} & \textbf{0.99} & \textbf{0.25} & \textbf{0.99} & \textbf{0.19} \\
 & Random vectors & 0.94 & 0.74 & 0.72 & 0.94 & 0.68 & 0.94 & 0.79 & 0.91 \\
 & $d_k$ of another sample & -0.84 & 1.72 & -0.72 & 1.75 & -0.76 & 1.91 & 0.28 & 0.99 \\
\cmidrule(lr){1-10}
DPM++(2M) & $d_k$ & \textbf{0.90} & \textbf{0.47} & \textbf{0.97} & \textbf{0.29} & \textbf{0.97} & \textbf{0.26} & \textbf{0.99} & \textbf{0.17} \\
 & Random vectors & \textbf{0.90} & 0.90 & 0.92 & 0.84 & 0.96 & 0.87 & 0.97 & 0.85 \\
 & $d_k$ of another sample & -0.76 & 1.76 & -0.40 & 2.12 & 0.10 & 2.11 & 0.26 & 1.74 \\
\cmidrule(lr){1-10}
UniPC(3M) & $d_k$ & \textbf{0.97} & \textbf{0.29} & \textbf{0.98} & \textbf{0.22} & \textbf{0.92} & \textbf{0.40} & \textbf{0.90} & \textbf{0.44} \\
 & Random vectors & 0.61 & 0.93 & 0.97 & 0.81 & 0.90 & 0.89 & 0.83 & 0.94 \\
 & $d_k$ of another sample & -0.91 & 2.00 & 0.13 & 1.57 & -0.23 & 1.94 & -0.58 & 1.98 \\
\cmidrule(lr){1-10}
iPNDM(4M) & $d_k$ & \textbf{0.93} & \textbf{0.39} & \textbf{0.98} & \textbf{0.23} & \textbf{0.97} & \textbf{0.28} & \textbf{0.95} & \textbf{0.38} \\
 & Random vectors & -0.20 & 1.02 & 0.82 & 0.87 & 0.00 & 1.00 & 0.70 & 0.96 \\
 & $d_k$ of another sample & -0.78 & 1.75 & -0.62 & 1.93 & -0.57 & 2.07 & -0.51 & 1.90 \\
\midrule
\multicolumn{10}{l}{\textit{FFHQ-64}} \\
Euler & $d_k$ & \textbf{0.99} & \textbf{0.19} & \textbf{0.97} & \textbf{0.30} & \textbf{0.98} & \textbf{0.28} & \textbf{0.98} & \textbf{0.24} \\
 & Random vectors & 0.59 & 0.88 & 0.75 & 0.89 & 0.85 & 0.88 & 0.80 & 0.89 \\
 & $d_k$ of another sample & 0.49 & 0.96 & 0.34 & 1.01 & 0.14 & 1.08 & 0.11 & 1.11 \\
\cmidrule(lr){1-10}
DPM++(2M) & $d_k$ & \textbf{1.00} & \textbf{0.05} & \textbf{0.99} & \textbf{0.17} & 0.94 & \textbf{0.34} & 0.88 & \textbf{0.48} \\
 & Random vectors & 0.53 & 0.86 & 0.58 & 0.87 & \textbf{0.98} & 0.87 & \textbf{0.97} & 0.87 \\
 & $d_k$ of another sample & 0.11 & 1.37 & 0.35 & 1.01 & 0.53 & 0.94 & 0.57 & 0.99 \\
\cmidrule(lr){1-10}
UniPC(3M) & $d_k$ & \textbf{0.92} & \textbf{0.39} & \textbf{0.99} & \textbf{0.23} & \textbf{0.99} & \textbf{0.16} & \textbf{0.90} & \textbf{0.46} \\
 & Random vectors & -0.04 & 1.04 & 0.97 & 0.82 & 0.85 & 1.75 & 0.88 & 0.92 \\
 & $d_k$ of another sample & -0.91 & 1.86 & 0.54 & 0.86 & \textbf{0.99} & 0.23 & 0.07 & 1.38 \\
\cmidrule(lr){1-10}
iPNDM(4M) & $d_k$ & \textbf{0.99} & \textbf{0.16} & \textbf{0.87} & \textbf{0.49} & \textbf{0.91} & \textbf{0.41} & 0.69 & \textbf{0.81} \\
 & Random vectors & 0.45 & 0.94 & 0.31 & 0.97 & 0.78 & 0.94 & \textbf{0.86} & 0.94 \\
 & $d_k$ of another sample & -0.21 & 1.23 & -0.51 & 1.77 & -0.44 & 1.58 & -0.16 & 1.26 \\
\midrule
\multicolumn{10}{l}{\textit{AFHQv2-64}} \\
Euler & $d_k$ & \textbf{0.99} & \textbf{0.12} & \textbf{0.95} & \textbf{0.33} & \textbf{0.95} & \textbf{0.33} & \textbf{0.99} & \textbf{0.16} \\
 & Random vectors & -0.75 & 1.47 & -0.09 & 1.26 & 0.77 & 0.95 & 0.61 & 1.97 \\
 & $d_k$ of another sample & -0.77 & 1.94 & -0.63 & 1.74 & -0.01 & 1.20 & 0.28 & 1.04 \\
\cmidrule(lr){1-10}
DPM++(2M) & $d_k$ & \textbf{1.00} & \textbf{0.09} & 0.96 & \textbf{0.28} & \textbf{0.96} & \textbf{0.28} & \textbf{0.98} & \textbf{0.27} \\
 & Random vectors & -0.66 & 1.63 & \textbf{0.97} & 0.88 & 0.94 & 0.80 & 0.94 & 0.78 \\
 & $d_k$ of another sample & -0.80 & 1.88 & 0.54 & 0.95 & 0.87 & 0.55 & 0.83 & 0.59 \\
\cmidrule(lr){1-10}
UniPC(3M) & $d_k$ & \textbf{0.87} & \textbf{0.59} & 0.98 & \textbf{0.23} & 0.91 & \textbf{0.45} & \textbf{0.92} & \textbf{0.40} \\
 & Random vectors & -0.90 & 1.34 & \textbf{0.99} & 0.80 & \textbf{0.98} & 0.76 & 0.91 & 0.87 \\
 & $d_k$ of another sample & -0.93 & 2.00 & 0.51 & 0.92 & 0.24 & 1.14 & -0.25 & 1.32 \\
\cmidrule(lr){1-10}
iPNDM(4M) & $d_k$ & \textbf{0.94} & \textbf{0.35} & \textbf{0.92} & \textbf{0.44} & \textbf{0.90} & \textbf{0.43} & \textbf{0.80} & \textbf{0.61} \\
 & Random vectors & -0.56 & 1.67 & -0.06 & 2.79 & -0.43 & 2.92 & 0.33 & 0.99 \\
 & $d_k$ of another sample & -0.86 & 1.89 & -0.54 & 1.89 & -0.48 & 1.76 & -0.47 & 1.93 \\
\midrule
\multicolumn{10}{l}{\textit{ImageNet-64}} \\
Euler & $d_k$ & \textbf{0.97} & \textbf{0.42} & \textbf{0.98} & \textbf{0.34} & \textbf{0.99} & \textbf{0.24} & \textbf{0.99} & \textbf{0.23} \\
 & Random vectors & -0.91 & 1.62 & -0.87 & 3.25 & -0.89 & 1.22 & -0.62 & 1.08 \\
 & $d_k$ of another sample & -0.93 & 1.94 & -0.91 & 2.01 & -0.88 & 1.91 & -0.89 & 1.91 \\
\cmidrule(lr){1-10}
DPM++(2M) & $d_k$ & \textbf{0.98} & \textbf{0.20} & \textbf{0.98} & \textbf{0.23} & \textbf{1.00} & \textbf{0.10} & 0.92 & \textbf{0.39} \\
 & Random vectors & -0.70 & 1.44 & 0.63 & 0.94 & 0.95 & 0.80 & \textbf{0.96} & 0.72 \\
 & $d_k$ of another sample & -0.96 & 1.98 & -0.82 & 2.04 & 0.26 & 2.01 & 0.03 & 1.31 \\
\cmidrule(lr){1-10}
UniPC(3M) & $d_k$ & \textbf{0.98} & \textbf{0.28} & \textbf{0.98} & \textbf{0.20} & 0.90 & \textbf{0.50} & \textbf{0.94} & \textbf{0.39} \\
 & Random vectors & -0.76 & 2.03 & 0.79 & 0.82 & \textbf{0.91} & 0.71 & 0.93 & 1.06 \\
 & $d_k$ of another sample & -0.92 & 1.99 & -0.53 & 2.05 & -0.44 & 1.97 & 0.80 & 0.68 \\
\cmidrule(lr){1-10}
iPNDM(4M) & $d_k$ & \textbf{1.00} & \textbf{0.09} & \textbf{0.98} & \textbf{0.18} & \textbf{0.97} & \textbf{0.25} & \textbf{0.91} & \textbf{0.41} \\
 & Random vectors & -0.74 & 1.39 & -0.25 & 1.04 & 0.60 & 0.94 & 0.71 & 0.94 \\
 & $d_k$ of another sample & -0.94 & 1.97 & -0.74 & 2.17 & -0.79 & 1.94 & -0.69 & 1.91 \\
\bottomrule
\end{tabular}
\end{table}

\FloatBarrier
\subsection{\texorpdfstring{Linear-Displacement Assumption}{Linear-Displacement Assumption}}\label{app:linear}

Equation~\ref{eq:linearize} approximates the shift of the mean feature by a linear function of the coefficients, with the approximation error $r(a)$ (Section~\ref{sec:meanalign}). To test this assumption, we measure how far the prediction is from the measured shift and how much FID changes when the assumption is not used. Table~\ref{tab:linear} compares the shift predicted by Equation~\ref{eq:linearize} with the measured shift. The cosine between the two is at least 0.90 in 59 of the 64 settings and at least 0.69 in all of them, and the relative error lies between 0.05 and 0.81. Table~\ref{tab:gn} minimizes the discrepancy directly with Gauss--Newton, without the linear-displacement assumption, using the same $K$ and band gains. Compared with the closed form, Gauss--Newton lowers FID in 30 of the 64 settings, leaves it unchanged in 14, and raises it in 20, with an average change of $-$0.13.

\begin{table}[htbp]\centering\footnotesize\renewcommand{\arraystretch}{0.9}
\caption{Linear-displacement assumption of Equation~\ref{eq:linearize} on all four datasets, on the held-out half of the calibration pairs. Each setting compares the shift of the mean Inception feature predicted by Equation~\ref{eq:linearize} with the shift measured after applying Stage~\textbf{M}. \emph{Cosine} and \emph{Rel.\ error} denote the cosine similarity between the two shifts and the norm of their difference $r(a)$ divided by the norm of the measured shift, respectively.}
\label{tab:linear}
\setlength{\tabcolsep}{6pt}
\begin{tabular}{lcccccccc}\toprule
 & \multicolumn{2}{c}{NFE 4} & \multicolumn{2}{c}{NFE 6} & \multicolumn{2}{c}{NFE 8} & \multicolumn{2}{c}{NFE 10} \\ \cmidrule(lr){2-3}\cmidrule(lr){4-5}\cmidrule(lr){6-7}\cmidrule(lr){8-9}
Solver & Cosine & Rel.\ error & Cosine & Rel.\ error & Cosine & Rel.\ error & Cosine & Rel.\ error \\
\midrule
\multicolumn{9}{l}{\textit{CIFAR-10}} \\
Euler & 0.98 & 0.29 & 0.99 & 0.22 & 0.99 & 0.25 & 0.99 & 0.19 \\
DPM++(2M) & 0.90 & 0.47 & 0.97 & 0.29 & 0.97 & 0.26 & 0.99 & 0.17 \\
UniPC(3M) & 0.97 & 0.29 & 0.98 & 0.22 & 0.92 & 0.40 & 0.90 & 0.44 \\
iPNDM(4M) & 0.93 & 0.39 & 0.98 & 0.23 & 0.97 & 0.28 & 0.95 & 0.38 \\
\midrule
\multicolumn{9}{l}{\textit{FFHQ-64}} \\
Euler & 0.99 & 0.19 & 0.97 & 0.30 & 0.98 & 0.28 & 0.98 & 0.24 \\
DPM++(2M) & 1.00 & 0.05 & 0.99 & 0.17 & 0.94 & 0.34 & 0.88 & 0.48 \\
UniPC(3M) & 0.92 & 0.39 & 0.99 & 0.23 & 0.99 & 0.16 & 0.90 & 0.46 \\
iPNDM(4M) & 0.99 & 0.16 & 0.87 & 0.49 & 0.91 & 0.41 & 0.69 & 0.81 \\
\midrule
\multicolumn{9}{l}{\textit{AFHQv2-64}} \\
Euler & 0.99 & 0.12 & 0.95 & 0.33 & 0.95 & 0.33 & 0.99 & 0.16 \\
DPM++(2M) & 1.00 & 0.09 & 0.96 & 0.28 & 0.96 & 0.28 & 0.98 & 0.27 \\
UniPC(3M) & 0.87 & 0.59 & 0.98 & 0.23 & 0.91 & 0.45 & 0.92 & 0.40 \\
iPNDM(4M) & 0.94 & 0.35 & 0.92 & 0.44 & 0.90 & 0.43 & 0.80 & 0.61 \\
\midrule
\multicolumn{9}{l}{\textit{ImageNet-64}} \\
Euler & 0.97 & 0.42 & 0.98 & 0.34 & 0.99 & 0.24 & 0.99 & 0.23 \\
DPM++(2M) & 0.98 & 0.20 & 0.98 & 0.23 & 1.00 & 0.10 & 0.92 & 0.39 \\
UniPC(3M) & 0.98 & 0.28 & 0.98 & 0.20 & 0.90 & 0.50 & 0.94 & 0.39 \\
iPNDM(4M) & 1.00 & 0.09 & 0.98 & 0.18 & 0.97 & 0.25 & 0.91 & 0.41 \\
\bottomrule\end{tabular}
\end{table}

\begin{table}[htbp]\centering\small
\caption{Closed form of Equation~\ref{eq:closed} against direct minimization on all four datasets. Gauss--Newton minimizes the feature-mean discrepancy directly, without the linear-displacement assumption, using the same $K$ and band gains as ENCORE. Each block shows the baseline run, the same run with ENCORE, and the same run with the Gauss--Newton coefficients. FID at 50,000 samples. Bold indicates the lowest FID per setting.}
\label{tab:gn}
\setlength{\tabcolsep}{3pt}
\begin{tabular*}{\linewidth}{@{\extracolsep{\fill}}lrrrr@{\hspace{16pt}}lrrrr}\toprule
 & \multicolumn{4}{c}{NFE} & & \multicolumn{4}{c}{NFE} \\
\cmidrule(lr){2-5}\cmidrule(lr){7-10}
Solver & 4 & 6 & 8 & 10 & Solver & 4 & 6 & 8 & 10 \\
\midrule
\multicolumn{5}{l}{\textit{CIFAR-10}} & \multicolumn{5}{l}{\textit{ImageNet-64}} \\
Euler & 67.31 & 35.86 & 22.49 & 15.85 & Euler & 56.11 & 31.67 & 20.46 & 14.75 \\
\quad + Ours & \textbf{24.58} & 13.04 & \textbf{8.55} & 6.47 & \quad + Ours & \textbf{33.45} & \textbf{15.96} & \textbf{10.95} & \textbf{8.25} \\
\quad + Gauss--Newton & 24.81 & \textbf{12.77} & \textbf{8.55} & \textbf{6.23} & \quad + Gauss--Newton & 33.46 & 15.97 & 10.98 & 8.29 \\
\cmidrule(lr){1-5}\cmidrule(lr){6-10}
DPM++(2M) & 36.32 & 13.45 & 6.95 & 4.57 & DPM++(2M) & 37.99 & 14.74 & 7.85 & 5.34 \\
\quad + Ours & 17.43 & 6.69 & \textbf{3.98} & \textbf{3.01} & \quad + Ours & \textbf{27.72} & \textbf{10.46} & \textbf{6.26} & \textbf{4.52} \\
\quad + Gauss--Newton & \textbf{17.16} & \textbf{6.46} & 4.02 & 3.04 & \quad + Gauss--Newton & \textbf{27.72} & 10.48 & 6.27 & 4.54 \\
\cmidrule(lr){1-5}\cmidrule(lr){6-10}
UniPC(3M) & 45.01 & 11.30 & 4.02 & 2.96 & UniPC(3M) & 52.88 & 12.37 & 6.42 & 4.80 \\
\quad + Ours & 28.49 & 6.80 & 3.96 & \textbf{2.78} & \quad + Ours & \textbf{39.09} & \textbf{11.33} & \textbf{6.37} & 4.25 \\
\quad + Gauss--Newton & \textbf{26.81} & \textbf{6.79} & \textbf{3.64} & 2.81 & \quad + Gauss--Newton & \textbf{39.09} & \textbf{11.33} & \textbf{6.37} & \textbf{4.24} \\
\cmidrule(lr){1-5}\cmidrule(lr){6-10}
iPNDM(4M) & 24.98 & 7.23 & 3.78 & 2.84 & iPNDM(4M) & 30.99 & 11.02 & 5.85 & 4.06 \\
\quad + Ours & 17.84 & \textbf{5.75} & \textbf{3.29} & \textbf{2.69} & \quad + Ours & 24.65 & 8.69 & \textbf{4.99} & \textbf{3.74} \\
\quad + Gauss--Newton & \textbf{17.66} & \textbf{5.75} & \textbf{3.29} & \textbf{2.69} & \quad + Gauss--Newton & \textbf{24.64} & \textbf{8.66} & 5.01 & 3.75 \\
\midrule
\multicolumn{5}{l}{\textit{FFHQ-64}} & \multicolumn{5}{l}{\textit{AFHQv2-64}} \\
Euler & 57.47 & 35.31 & 24.40 & 18.31 & Euler & 29.12 & 17.37 & 11.68 & 8.75 \\
\quad + Ours & 38.72 & 23.49 & 16.74 & 13.30 & \quad + Ours & \textbf{21.54} & 12.00 & 8.13 & \textbf{6.57} \\
\quad + Gauss--Newton & \textbf{38.69} & \textbf{22.78} & \textbf{16.14} & \textbf{12.27} & \quad + Gauss--Newton & 21.55 & \textbf{11.40} & \textbf{7.50} & \textbf{6.57} \\
\cmidrule(lr){1-5}\cmidrule(lr){6-10}
DPM++(2M) & 29.57 & 13.47 & 7.92 & 5.53 & DPM++(2M) & 15.56 & 8.06 & 4.91 & 3.55 \\
\quad + Ours & 23.97 & \textbf{10.96} & \textbf{6.60} & 5.22 & \quad + Ours & \textbf{11.34} & 5.81 & 3.73 & 2.96 \\
\quad + Gauss--Newton & \textbf{23.96} & 10.97 & 6.61 & \textbf{5.02} & \quad + Gauss--Newton & \textbf{11.34} & \textbf{5.73} & \textbf{3.58} & \textbf{2.89} \\
\cmidrule(lr){1-5}\cmidrule(lr){6-10}
UniPC(3M) & 44.87 & 12.99 & 5.53 & 3.82 & UniPC(3M) & 26.91 & 10.13 & 4.09 & 3.41 \\
\quad + Ours & 31.87 & \textbf{12.10} & \textbf{5.28} & \textbf{3.67} & \quad + Ours & \textbf{18.95} & 7.78 & \textbf{3.46} & 2.46 \\
\quad + Gauss--Newton & \textbf{30.46} & \textbf{12.10} & 5.30 & \textbf{3.67} & \quad + Gauss--Newton & 19.48 & \textbf{7.67} & \textbf{3.46} & \textbf{2.44} \\
\cmidrule(lr){1-5}\cmidrule(lr){6-10}
iPNDM(4M) & 28.43 & 9.98 & 5.44 & \textbf{3.93} & iPNDM(4M) & 14.78 & 5.08 & 2.84 & 2.38 \\
\quad + Ours & 23.31 & 8.55 & 4.96 & 4.01 & \quad + Ours & \textbf{12.78} & 5.06 & \textbf{2.83} & \textbf{2.37} \\
\quad + Gauss--Newton & \textbf{23.26} & \textbf{8.47} & \textbf{4.95} & 3.95 & \quad + Gauss--Newton & 12.79 & \textbf{5.02} & \textbf{2.83} & 2.38 \\
\bottomrule\end{tabular*}
\end{table}
\FloatBarrier
\subsection{\texorpdfstring{Coefficients of Stage M and Their Stability}{Coefficients of Stage M and Their Stability}}\label{app:ak}

Stage~\textbf{M} adds the last $K$ differences $d_k$ with the coefficients $a_k$ (Section~\ref{sec:meanalign}). To show their typical values and how much they depend on the calibration pairs, Table~\ref{tab:ak} lists $a_1$ and $a_2$ with Euler and DPM++(2M) over three calibration seeds. In these 32 settings, the coefficients lie between $-$1.68 and 2.73, and $a_1$ is positive in all 16 settings at NFE~4 and~6, so the correction moves the sample further along its last denoising difference. At NFE 4 and 6, the standard deviation is smaller than the magnitude of the coefficient in 27 of the 28 entries, whereas at NFE 8 and 10, it exceeds that magnitude in 10 of the 32 entries, for example 0.52 $\pm$ 0.83 for $a_1$ on AFHQv2-64 with DPM++(2M) at NFE 8.

\begin{table}[htbp]\centering\footnotesize
\caption{Coefficients $a_1$ and $a_2$ of Stage~\textbf{M} with Euler and DPM++(2M) on all four datasets. Each entry is the deployed value $\pm$ the standard deviation over three calibration seeds. A dash means that $K{=}1$ and $a_2$ is not used, and $^\dagger$ that only two of the three seeds use $a_2$.}
\label{tab:ak}
\setlength{\tabcolsep}{2pt}
\begin{tabular}{lcccccccc}\toprule
 & \multicolumn{2}{c}{NFE 4} & \multicolumn{2}{c}{NFE 6} & \multicolumn{2}{c}{NFE 8} & \multicolumn{2}{c}{NFE 10} \\ \cmidrule(lr){2-3}\cmidrule(lr){4-5}\cmidrule(lr){6-7}\cmidrule(lr){8-9}
Dataset & $a_1$ & $a_2$ & $a_1$ & $a_2$ & $a_1$ & $a_2$ & $a_1$ & $a_2$ \\
\midrule
\multicolumn{9}{l}{\textit{Euler}} \\
\quad CIFAR-10 & 1.68{\tiny$\,\pm$0.06} & 0.03{\tiny$\,\pm$0.01}$^\dagger$ & 0.52{\tiny$\,\pm$0.06} & 1.40{\tiny$\,\pm$0.04} & 0.03{\tiny$\,\pm$0.14} & 1.07{\tiny$\,\pm$0.08} & 0.78{\tiny$\,\pm$0.14} & -0.02{\tiny$\,\pm$0.05} \\
\quad FFHQ-64 & 0.90{\tiny$\,\pm$0.03} & 0.35{\tiny$\,\pm$0.01} & 0.22{\tiny$\,\pm$0.02} & 0.85{\tiny$\,\pm$0.05} & -0.13{\tiny$\,\pm$0.25} & 0.55{\tiny$\,\pm$0.08} & -0.66{\tiny$\,\pm$0.52} & 1.59{\tiny$\,\pm$0.14} \\
\quad AFHQv2-64 & 0.83{\tiny$\,\pm$0.04} & 0.06{\tiny$\,\pm$0.07} & 1.04{\tiny$\,\pm$0.03} & 0.31{\tiny$\,\pm$0.01} & 0.22{\tiny$\,\pm$0.08} & 1.20{\tiny$\,\pm$0.14} & 0.71{\tiny$\,\pm$0.32} & 0.53{\tiny$\,\pm$0.12} \\
\quad ImageNet-64 & 2.05{\tiny$\,\pm$0.04} & -- & 0.51{\tiny$\,\pm$0.07} & 1.55{\tiny$\,\pm$0.04} & 0.42{\tiny$\,\pm$0.24} & 0.29{\tiny$\,\pm$0.02} & 0.12{\tiny$\,\pm$0.24} & 0.39{\tiny$\,\pm$0.11} \\
\midrule
\multicolumn{9}{l}{\textit{DPM++(2M)}} \\
\quad CIFAR-10 & 2.73{\tiny$\,\pm$0.21} & -1.38{\tiny$\,\pm$0.06} & 1.04{\tiny$\,\pm$0.09} & 0.38{\tiny$\,\pm$0.11} & 0.75{\tiny$\,\pm$0.43} & -0.15{\tiny$\,\pm$0.30} & 0.86{\tiny$\,\pm$0.39} & -0.52{\tiny$\,\pm$0.15} \\
\quad FFHQ-64 & 1.15{\tiny$\,\pm$0.21} & -- & 1.22{\tiny$\,\pm$0.10} & -0.44{\tiny$\,\pm$0.06} & 0.04{\tiny$\,\pm$0.62} & 0.69{\tiny$\,\pm$0.62} & -1.43{\tiny$\,\pm$0.44} & 2.36{\tiny$\,\pm$0.48} \\
\quad AFHQv2-64 & 1.21{\tiny$\,\pm$0.07} & -- & 1.98{\tiny$\,\pm$0.20} & -1.08{\tiny$\,\pm$0.25} & 0.52{\tiny$\,\pm$0.83} & 0.14{\tiny$\,\pm$0.85} & -0.02{\tiny$\,\pm$0.97} & 0.30{\tiny$\,\pm$0.81} \\
\quad ImageNet-64 & 1.53{\tiny$\,\pm$0.08} & -- & 1.91{\tiny$\,\pm$0.27} & -0.37{\tiny$\,\pm$0.12}$^\dagger$ & 0.98{\tiny$\,\pm$0.09} & -0.14{\tiny$\,\pm$0.05}$^\dagger$ & 2.20{\tiny$\,\pm$0.23} & -1.68{\tiny$\,\pm$0.23} \\
\bottomrule\end{tabular}
\end{table}
\FloatBarrier
\subsection{\texorpdfstring{Metrics Other Than FID}{Metrics Other Than FID}}\label{app:beyondfid}\label{app:sd}

ENCORE is calibrated to match the Inception feature mean, and FID is also measured in Inception features. This section shows that the gain is not limited to what the calibration matches. Table~\ref{tab:fidsplit} splits FID into its mean and covariance terms. Stage~\textbf{M} matches only the mean term, and the covariance term is lower than that of the baseline in 57 of the 64 settings. With Stage~\textbf{M} alone, replacing $d_k$ by random vectors of the same norm, with the coefficients solved again, does not match the mean: the mean term is higher than that of the baseline in 58 of the 64 settings and FID is higher in 61. With Stage~\textbf{S} kept, FID is higher than that of Stage~\textbf{S} alone in 62 of the 64 settings. Matching the mean therefore requires the direction of $d_k$. Table~\ref{tab:kidfd} reports KID on the same Inception features and FD-DINOv2 on DINOv2 features, which the calibration never sees. KID is lower than that of the baseline in 59 of the 64 settings, and FD-DINOv2 is lower in 46 of them. Table~\ref{tab:prdc} reports precision and recall, which measure fidelity and diversity. Precision is higher than that of the baseline in 51 of the 64 settings, and recall is higher in 55 of them. Table~\ref{tab:lpips} compares each sample with the 64-step sample from the same initial noise by LPIPS and PSNR. ENCORE calibrates the statistics of the samples rather than each sample; LPIPS is lower than that of the baseline in 39 of the 64 settings, and PSNR is higher in 33 of them. Table~\ref{tab:sd} reports Stable Diffusion~1.4 with KID, FD-DINOv2, precision and recall, the CLIP score for text alignment, and HPSv2.1 and ImageReward for human preference. ENCORE improves all seven metrics at every NFE.

\begin{table}[htbp]\centering\footnotesize\renewcommand{\arraystretch}{0.9}
\caption{FID and its two terms on all four datasets. Each block shows the baseline (\emph{none}), Stage~\textbf{M} alone with $d_k$ replaced by random vectors of the same norm (\emph{Random dir.}), and ENCORE (\emph{Ours}). \emph{Mean} and \emph{Cov.} denote the mean term and the covariance term of FID, which sum to FID. FID at 50,000 samples. Bold indicates the lowest value of the three rows in each column.}
\label{tab:fidsplit}
\setlength{\tabcolsep}{1.6pt}
\begin{tabular}{llcccccccccccc}\toprule
 & & \multicolumn{3}{c}{NFE 4} & \multicolumn{3}{c}{NFE 6} & \multicolumn{3}{c}{NFE 8} & \multicolumn{3}{c}{NFE 10} \\ \cmidrule(lr){3-5}\cmidrule(lr){6-8}\cmidrule(lr){9-11}\cmidrule(lr){12-14}
Solver & Method & FID & Mean & Cov. & FID & Mean & Cov. & FID & Mean & Cov. & FID & Mean & Cov. \\
\midrule
\multicolumn{14}{l}{\textit{CIFAR-10}} \\
Euler & none & 67.31 & 35.45 & 31.86 & 35.86 & 18.21 & 17.65 & 22.49 & 11.08 & 11.41 & 15.85 & 7.61 & 8.24 \\
 & Random dir. & 100.81 & 48.71 & 52.10 & 164.65 & 90.34 & 74.31 & 123.70 & 67.11 & 56.59 & 75.53 & 40.43 & 35.10 \\
 & Ours & \textbf{24.58} & \textbf{8.99} & \textbf{15.59} & \textbf{13.04} & \textbf{4.40} & \textbf{8.64} & \textbf{8.55} & \textbf{2.76} & \textbf{5.79} & \textbf{6.47} & \textbf{1.97} & \textbf{4.50} \\
\cmidrule(lr){1-14}
DPM++(2M) & none & 36.32 & 17.89 & 18.43 & 13.45 & 6.18 & 7.27 & 6.95 & 2.90 & 4.05 & 4.57 & 1.69 & 2.88 \\
 & Random dir. & 159.08 & 86.63 & 72.45 & 55.33 & 28.94 & 26.39 & 44.64 & 24.11 & 20.53 & 8.12 & 2.89 & 5.23 \\
 & Ours & \textbf{17.43} & \textbf{5.91} & \textbf{11.52} & \textbf{6.69} & \textbf{1.84} & \textbf{4.85} & \textbf{3.98} & \textbf{0.92} & \textbf{3.06} & \textbf{3.01} & \textbf{0.59} & \textbf{2.42} \\
\cmidrule(lr){1-14}
UniPC(3M) & none & 45.01 & 21.50 & 23.51 & 11.30 & 4.67 & 6.63 & 4.02 & 1.14 & \textbf{2.88} & 2.96 & 0.70 & \textbf{2.26} \\
 & Random dir. & 131.48 & 71.28 & 60.20 & 48.25 & 25.87 & 22.38 & 42.66 & 24.25 & 18.41 & 17.64 & 8.97 & 8.67 \\
 & Ours & \textbf{28.49} & \textbf{10.87} & \textbf{17.62} & \textbf{6.80} & \textbf{1.76} & \textbf{5.04} & \textbf{3.96} & \textbf{0.83} & 3.13 & \textbf{2.78} & \textbf{0.48} & 2.30 \\
\cmidrule(lr){1-14}
iPNDM(4M) & none & 24.98 & 11.10 & 13.88 & 7.23 & 2.47 & 4.76 & 3.78 & 0.97 & 2.81 & 2.84 & 0.61 & \textbf{2.23} \\
 & Random dir. & 123.66 & 67.82 & 55.84 & 11.17 & 3.88 & 7.29 & 3.81 & 0.89 & 2.92 & 10.90 & 4.71 & 6.19 \\
 & Ours & \textbf{17.84} & \textbf{6.35} & \textbf{11.49} & \textbf{5.75} & \textbf{1.68} & \textbf{4.07} & \textbf{3.29} & \textbf{0.65} & \textbf{2.64} & \textbf{2.69} & \textbf{0.46} & \textbf{2.23} \\
\midrule
\multicolumn{14}{l}{\textit{FFHQ-64}} \\
Euler & none & 57.47 & 30.06 & 27.41 & 35.31 & 17.61 & 17.70 & 24.40 & 11.81 & 12.59 & 18.31 & 8.65 & 9.66 \\
 & Random dir. & 57.96 & 30.27 & 27.69 & 108.12 & 70.74 & 37.38 & 77.50 & 49.72 & 27.78 & 94.79 & 62.97 & 31.82 \\
 & Ours & \textbf{38.72} & \textbf{17.84} & \textbf{20.88} & \textbf{23.49} & \textbf{10.60} & \textbf{12.89} & \textbf{16.74} & \textbf{7.40} & \textbf{9.34} & \textbf{13.30} & \textbf{5.59} & \textbf{7.71} \\
\cmidrule(lr){1-14}
DPM++(2M) & none & 29.57 & 13.00 & 16.57 & 13.47 & 5.49 & 7.98 & 7.92 & 3.07 & 4.85 & 5.53 & 2.00 & 3.53 \\
 & Random dir. & 30.98 & 13.72 & 17.26 & 48.64 & 30.21 & 18.43 & 36.10 & 22.73 & 13.37 & 31.72 & 20.22 & 11.50 \\
 & Ours & \textbf{23.97} & \textbf{9.95} & \textbf{14.02} & \textbf{10.96} & \textbf{4.39} & \textbf{6.57} & \textbf{6.60} & \textbf{2.48} & \textbf{4.12} & \textbf{5.22} & \textbf{1.77} & \textbf{3.45} \\
\cmidrule(lr){1-14}
UniPC(3M) & none & 44.87 & 21.70 & 23.17 & 12.99 & 5.44 & 7.55 & 5.53 & 1.96 & 3.57 & 3.82 & 1.12 & 2.70 \\
 & Random dir. & 81.74 & 47.61 & 34.13 & 44.62 & 27.32 & 17.30 & 5.49 & 1.97 & \textbf{3.52} & 7.30 & 3.34 & 3.96 \\
 & Ours & \textbf{31.87} & \textbf{14.14} & \textbf{17.73} & \textbf{12.10} & \textbf{5.01} & \textbf{7.09} & \textbf{5.28} & \textbf{1.75} & 3.53 & \textbf{3.67} & \textbf{1.05} & \textbf{2.62} \\
\cmidrule(lr){1-14}
iPNDM(4M) & none & 28.43 & 13.22 & 15.21 & 9.98 & 3.99 & 5.99 & 5.44 & 1.90 & 3.54 & \textbf{3.93} & 1.25 & \textbf{2.68} \\
 & Random dir. & 89.40 & 57.06 & 32.34 & 28.74 & 16.51 & 12.23 & 22.39 & 13.29 & 9.10 & 15.32 & 8.76 & 6.56 \\
 & Ours & \textbf{23.31} & \textbf{10.10} & \textbf{13.21} & \textbf{8.55} & \textbf{3.26} & \textbf{5.29} & \textbf{4.96} & \textbf{1.67} & \textbf{3.29} & 4.01 & \textbf{1.24} & 2.77 \\
\midrule
\multicolumn{14}{l}{\textit{AFHQv2-64}} \\
Euler & none & 29.12 & 9.96 & 19.16 & 17.37 & 5.51 & 11.86 & 11.68 & 3.43 & 8.25 & 8.75 & 2.39 & 6.36 \\
 & Random dir. & 42.91 & 17.18 & 25.73 & 29.17 & 11.97 & 17.20 & 37.96 & 17.22 & 20.74 & 15.16 & 5.88 & 9.28 \\
 & Ours & \textbf{21.54} & \textbf{6.48} & \textbf{15.06} & \textbf{12.00} & \textbf{3.26} & \textbf{8.74} & \textbf{8.13} & \textbf{2.05} & \textbf{6.08} & \textbf{6.57} & \textbf{1.62} & \textbf{4.95} \\
\cmidrule(lr){1-14}
DPM++(2M) & none & 15.56 & 4.71 & 10.85 & 8.06 & 2.29 & 5.77 & 4.91 & 1.31 & 3.60 & 3.55 & 0.89 & 2.66 \\
 & Random dir. & 16.52 & 5.09 & 11.43 & 23.21 & 10.89 & 12.32 & 14.13 & 6.52 & 7.61 & 6.94 & 2.43 & 4.51 \\
 & Ours & \textbf{11.34} & \textbf{2.81} & \textbf{8.53} & \textbf{5.81} & \textbf{1.30} & \textbf{4.51} & \textbf{3.73} & \textbf{0.75} & \textbf{2.98} & \textbf{2.96} & \textbf{0.54} & \textbf{2.42} \\
\cmidrule(lr){1-14}
UniPC(3M) & none & 26.91 & 9.40 & 17.51 & 10.13 & 2.97 & 7.16 & 4.09 & 1.13 & 2.96 & 3.41 & 0.90 & 2.51 \\
 & Random dir. & 47.59 & 20.21 & 27.38 & 29.34 & 14.02 & 15.32 & 9.94 & 3.95 & 5.99 & 3.38 & 0.77 & 2.61 \\
 & Ours & \textbf{18.95} & \textbf{5.77} & \textbf{13.18} & \textbf{7.78} & \textbf{1.86} & \textbf{5.92} & \textbf{3.46} & \textbf{0.73} & \textbf{2.73} & \textbf{2.46} & \textbf{0.42} & \textbf{2.04} \\
\cmidrule(lr){1-14}
iPNDM(4M) & none & 14.78 & 4.59 & 10.19 & 5.08 & 1.22 & \textbf{3.86} & 2.84 & \textbf{0.51} & 2.33 & 2.38 & 0.39 & \textbf{1.99} \\
 & Random dir. & 26.32 & 11.04 & 15.28 & 5.09 & 1.23 & \textbf{3.86} & 2.86 & 0.52 & 2.34 & 7.74 & 2.99 & 4.75 \\
 & Ours & \textbf{12.78} & \textbf{3.63} & \textbf{9.15} & \textbf{5.06} & \textbf{1.20} & \textbf{3.86} & \textbf{2.83} & \textbf{0.51} & \textbf{2.32} & \textbf{2.37} & \textbf{0.37} & 2.00 \\
\midrule
\multicolumn{14}{l}{\textit{ImageNet-64}} \\
Euler & none & 56.11 & 21.13 & 34.98 & 31.67 & 11.55 & 20.12 & 20.46 & 7.30 & 13.16 & 14.75 & 5.17 & 9.58 \\
 & Random dir. & 56.11 & 21.13 & 34.98 & 31.73 & 11.56 & 20.17 & 39.21 & 16.40 & 22.81 & 20.18 & 7.50 & 12.68 \\
 & Ours & \textbf{33.45} & \textbf{11.70} & \textbf{21.75} & \textbf{15.96} & \textbf{5.23} & \textbf{10.73} & \textbf{10.95} & \textbf{3.44} & \textbf{7.51} & \textbf{8.25} & \textbf{2.55} & \textbf{5.70} \\
\cmidrule(lr){1-14}
DPM++(2M) & none & 37.99 & 14.43 & 23.56 & 14.74 & 5.28 & 9.46 & 7.85 & 2.67 & 5.18 & 5.34 & 1.71 & 3.63 \\
 & Random dir. & 38.01 & 14.42 & 23.59 & 28.46 & 11.83 & 16.63 & 12.27 & 4.52 & 7.75 & 5.96 & 1.77 & 4.19 \\
 & Ours & \textbf{27.72} & \textbf{10.07} & \textbf{17.65} & \textbf{10.46} & \textbf{3.41} & \textbf{7.05} & \textbf{6.26} & \textbf{1.98} & \textbf{4.28} & \textbf{4.52} & \textbf{1.30} & \textbf{3.22} \\
\cmidrule(lr){1-14}
UniPC(3M) & none & 52.88 & 20.23 & 32.65 & 12.37 & 4.45 & 7.92 & 6.42 & 2.35 & \textbf{4.07} & 4.80 & 1.72 & 3.08 \\
 & Random dir. & 52.90 & 20.24 & 32.66 & 15.14 & 5.35 & 9.79 & 7.03 & 2.28 & 4.75 & 5.03 & 1.56 & 3.47 \\
 & Ours & \textbf{39.09} & \textbf{13.40} & \textbf{25.69} & \textbf{11.33} & \textbf{3.81} & \textbf{7.52} & \textbf{6.37} & \textbf{2.25} & 4.12 & \textbf{4.25} & \textbf{1.37} & \textbf{2.88} \\
\cmidrule(lr){1-14}
iPNDM(4M) & none & 30.99 & 12.05 & 18.94 & 11.02 & 3.88 & 7.14 & 5.85 & 1.88 & 3.97 & 4.06 & 1.21 & 2.85 \\
 & Random dir. & 31.69 & 12.26 & 19.43 & 13.22 & 4.68 & 8.54 & 7.14 & 2.28 & 4.86 & 7.01 & 2.35 & 4.66 \\
 & Ours & \textbf{24.65} & \textbf{9.21} & \textbf{15.44} & \textbf{8.69} & \textbf{2.95} & \textbf{5.74} & \textbf{4.99} & \textbf{1.55} & \textbf{3.44} & \textbf{3.74} & \textbf{1.05} & \textbf{2.69} \\
\bottomrule\end{tabular}
\end{table}

\begin{table}[htbp]\centering\footnotesize\renewcommand{\arraystretch}{0.9}
\caption{KID and FD-DINOv2 on all four datasets. KID ($\times10^3$) uses 10,000 generated and 10,000 real images, and FD-DINOv2 uses 50,000 generated images and DINOv2 ViT-B/14 features. Bold indicates the lower value per setting.}
\label{tab:kidfd}
\setlength{\tabcolsep}{2.5pt}
\begin{tabular}{llcccccccc}\toprule
 & & \multicolumn{2}{c}{NFE 4} & \multicolumn{2}{c}{NFE 6} & \multicolumn{2}{c}{NFE 8} & \multicolumn{2}{c}{NFE 10} \\ \cmidrule(lr){3-4}\cmidrule(lr){5-6}\cmidrule(lr){7-8}\cmidrule(lr){9-10}
Solver & Method & KID & FD-DINOv2 & KID & FD-DINOv2 & KID & FD-DINOv2 & KID & FD-DINOv2 \\
\midrule
\multicolumn{10}{l}{\textit{CIFAR-10}} \\
Euler & none & 70.99 & 724 & 36.25 & 440 & 22.02 & 315 & 15.05 & 249 \\
 & Ours & \textbf{17.07} & \textbf{507} & \textbf{8.56} & \textbf{328} & \textbf{5.27} & \textbf{228} & \textbf{3.65} & \textbf{189} \\
\cmidrule(lr){1-10}
DPM++(2M) & none & 35.81 & 477 & 12.05 & 254 & 5.60 & 171 & 3.28 & 136 \\
 & Ours & \textbf{11.27} & \textbf{416} & \textbf{3.47} & \textbf{222} & \textbf{1.71} & \textbf{157} & \textbf{1.08} & \textbf{127} \\
\cmidrule(lr){1-10}
UniPC(3M) & none & 42.03 & 596 & 9.29 & 251 & 2.26 & \textbf{154} & 1.40 & 133 \\
 & Ours & \textbf{20.84} & \textbf{561} & \textbf{3.31} & \textbf{233} & \textbf{1.57} & 157 & \textbf{0.92} & \textbf{126} \\
\cmidrule(lr){1-10}
iPNDM(4M) & none & 22.12 & \textbf{394} & 4.73 & 201 & 1.83 & 142 & 1.17 & 119 \\
 & Ours & \textbf{12.40} & 401 & \textbf{3.17} & \textbf{191} & \textbf{1.22} & \textbf{131} & \textbf{0.88} & \textbf{113} \\
\midrule
\multicolumn{10}{l}{\textit{FFHQ-64}} \\
Euler & none & 58.72 & 731 & 34.63 & 475 & 23.19 & 361 & 16.97 & 297 \\
 & Ours & \textbf{36.48} & \textbf{574} & \textbf{22.04} & \textbf{390} & \textbf{15.27} & \textbf{305} & \textbf{11.55} & \textbf{272} \\
\cmidrule(lr){1-10}
DPM++(2M) & none & 25.88 & \textbf{425} & 10.97 & \textbf{250} & 6.14 & \textbf{191} & 4.00 & \textbf{165} \\
 & Ours & \textbf{20.71} & 431 & \textbf{9.32} & 256 & \textbf{5.19} & 196 & \textbf{3.60} & 189 \\
\cmidrule(lr){1-10}
UniPC(3M) & none & 42.94 & 572 & 11.16 & 273 & 4.20 & \textbf{186} & 2.33 & 170 \\
 & Ours & \textbf{29.11} & \textbf{515} & \textbf{10.54} & \textbf{253} & \textbf{3.62} & 192 & \textbf{2.08} & \textbf{167} \\
\cmidrule(lr){1-10}
iPNDM(4M) & none & 26.11 & 419 & 7.99 & 249 & 3.78 & 188 & \textbf{2.51} & \textbf{162} \\
 & Ours & \textbf{20.73} & \textbf{410} & \textbf{6.69} & \textbf{231} & \textbf{3.43} & \textbf{185} & 2.53 & 176 \\
\midrule
\multicolumn{10}{l}{\textit{AFHQv2-64}} \\
Euler & none & 25.20 & \textbf{584} & 16.14 & 368 & 12.97 & 259 & 11.21 & 199 \\
 & Ours & \textbf{19.60} & 601 & \textbf{13.21} & \textbf{339} & \textbf{11.77} & \textbf{244} & \textbf{10.27} & \textbf{175} \\
\cmidrule(lr){1-10}
DPM++(2M) & none & 15.45 & \textbf{353} & 9.06 & 196 & \textbf{7.52} & 125 & \textbf{7.00} & 91 \\
 & Ours & \textbf{12.99} & 398 & \textbf{8.43} & \textbf{189} & 7.53 & \textbf{120} & 7.24 & \textbf{83} \\
\cmidrule(lr){1-10}
UniPC(3M) & none & 26.30 & 577 & 11.86 & 250 & 9.20 & 105 & 7.71 & 87 \\
 & Ours & \textbf{20.64} & \textbf{537} & \textbf{11.49} & \textbf{199} & \textbf{8.80} & \textbf{96} & \textbf{7.19} & \textbf{70} \\
\cmidrule(lr){1-10}
iPNDM(4M) & none & 16.27 & \textbf{340} & \textbf{8.91} & 156 & 7.58 & \textbf{91} & 7.08 & 64 \\
 & Ours & \textbf{15.22} & 376 & 8.95 & \textbf{155} & \textbf{7.48} & \textbf{91} & \textbf{7.06} & \textbf{63} \\
\midrule
\multicolumn{10}{l}{\textit{ImageNet-64}} \\
Euler & none & 35.31 & 653 & 18.86 & 413 & 11.66 & 302 & 8.13 & 244 \\
 & Ours & \textbf{20.27} & \textbf{592} & \textbf{9.75} & \textbf{387} & \textbf{6.85} & \textbf{299} & \textbf{5.43} & \textbf{241} \\
\cmidrule(lr){1-10}
DPM++(2M) & none & 24.07 & \textbf{486} & 8.67 & \textbf{260} & \textbf{4.81} & \textbf{185} & 3.59 & \textbf{155} \\
 & Ours & \textbf{17.24} & 510 & \textbf{7.17} & 286 & 4.85 & 198 & \textbf{3.47} & 162 \\
\cmidrule(lr){1-10}
UniPC(3M) & none & 33.83 & 634 & 8.00 & \textbf{258} & 5.83 & 188 & 4.74 & 161 \\
 & Ours & \textbf{23.26} & \textbf{618} & \textbf{7.73} & 274 & \textbf{4.87} & \textbf{187} & \textbf{3.40} & \textbf{151} \\
\cmidrule(lr){1-10}
iPNDM(4M) & none & 20.04 & \textbf{430} & 6.76 & 243 & 3.77 & 175 & 3.05 & 148 \\
 & Ours & \textbf{15.66} & 467 & \textbf{5.76} & \textbf{235} & \textbf{3.69} & \textbf{166} & \textbf{3.02} & \textbf{145} \\
\bottomrule\end{tabular}
\end{table}

\begin{table}[htbp]\centering\footnotesize\renewcommand{\arraystretch}{0.9}
\caption{Precision and recall on all four datasets. Both use 10,000 generated and 10,000 real images. Bold indicates the higher value per setting.}
\label{tab:prdc}
\setlength{\tabcolsep}{4pt}
\begin{tabular}{llcccccccc}\toprule
 & & \multicolumn{2}{c}{NFE 4} & \multicolumn{2}{c}{NFE 6} & \multicolumn{2}{c}{NFE 8} & \multicolumn{2}{c}{NFE 10} \\ \cmidrule(lr){3-4}\cmidrule(lr){5-6}\cmidrule(lr){7-8}\cmidrule(lr){9-10}
Solver & Method & Precision & Recall & Precision & Recall & Precision & Recall & Precision & Recall \\
\midrule
\multicolumn{10}{l}{\textit{CIFAR-10}} \\
Euler & none & 0.485 & 0.249 & 0.576 & 0.383 & 0.624 & 0.463 & 0.650 & 0.503 \\
 & Ours & \textbf{0.604} & \textbf{0.470} & \textbf{0.647} & \textbf{0.540} & \textbf{0.674} & \textbf{0.561} & \textbf{0.691} & \textbf{0.575} \\
\cmidrule(lr){1-10}
DPM++(2M) & none & 0.592 & 0.392 & 0.659 & 0.543 & 0.682 & 0.591 & 0.693 & 0.607 \\
 & Ours & \textbf{0.651} & \textbf{0.511} & \textbf{0.666} & \textbf{0.584} & \textbf{0.688} & \textbf{0.604} & \textbf{0.697} & \textbf{0.615} \\
\cmidrule(lr){1-10}
UniPC(3M) & none & 0.593 & 0.377 & 0.637 & 0.565 & \textbf{0.677} & 0.613 & 0.691 & \textbf{0.633} \\
 & Ours & \textbf{0.632} & \textbf{0.494} & \textbf{0.644} & \textbf{0.602} & 0.674 & \textbf{0.618} & \textbf{0.698} & 0.626 \\
\cmidrule(lr){1-10}
iPNDM(4M) & none & 0.614 & 0.449 & \textbf{0.680} & 0.580 & \textbf{0.697} & 0.600 & 0.701 & 0.614 \\
 & Ours & \textbf{0.628} & \textbf{0.495} & 0.676 & \textbf{0.590} & 0.695 & \textbf{0.605} & \textbf{0.702} & \textbf{0.615} \\
\midrule
\multicolumn{10}{l}{\textit{FFHQ-64}} \\
Euler & none & 0.584 & 0.042 & 0.704 & 0.118 & 0.745 & 0.205 & \textbf{0.764} & 0.281 \\
 & Ours & \textbf{0.740} & \textbf{0.136} & \textbf{0.764} & \textbf{0.278} & \textbf{0.767} & \textbf{0.357} & 0.761 & \textbf{0.398} \\
\cmidrule(lr){1-10}
DPM++(2M) & none & 0.669 & 0.177 & \textbf{0.747} & 0.369 & \textbf{0.755} & 0.455 & 0.752 & 0.504 \\
 & Ours & \textbf{0.687} & \textbf{0.276} & 0.736 & \textbf{0.442} & 0.746 & \textbf{0.502} & \textbf{0.753} & \textbf{0.515} \\
\cmidrule(lr){1-10}
UniPC(3M) & none & 0.629 & 0.106 & \textbf{0.761} & 0.382 & 0.742 & 0.515 & 0.730 & \textbf{0.547} \\
 & Ours & \textbf{0.664} & \textbf{0.217} & 0.748 & \textbf{0.431} & \textbf{0.750} & \textbf{0.517} & \textbf{0.745} & 0.540 \\
\cmidrule(lr){1-10}
iPNDM(4M) & none & \textbf{0.768} & 0.173 & \textbf{0.758} & 0.416 & \textbf{0.753} & 0.502 & \textbf{0.742} & 0.541 \\
 & Ours & 0.752 & \textbf{0.260} & 0.742 & \textbf{0.459} & 0.744 & \textbf{0.523} & 0.734 & \textbf{0.544} \\
\midrule
\multicolumn{10}{l}{\textit{AFHQv2-64}} \\
Euler & none & 0.321 & 0.298 & 0.464 & 0.398 & 0.566 & 0.442 & 0.629 & 0.487 \\
 & Ours & \textbf{0.524} & \textbf{0.412} & \textbf{0.654} & \textbf{0.497} & \textbf{0.654} & \textbf{0.541} & \textbf{0.725} & \textbf{0.543} \\
\cmidrule(lr){1-10}
DPM++(2M) & none & 0.467 & 0.446 & 0.607 & 0.514 & 0.686 & 0.567 & 0.729 & 0.601 \\
 & Ours & \textbf{0.554} & \textbf{0.532} & \textbf{0.653} & \textbf{0.585} & \textbf{0.700} & \textbf{0.618} & \textbf{0.734} & \textbf{0.619} \\
\cmidrule(lr){1-10}
UniPC(3M) & none & 0.357 & 0.391 & 0.572 & 0.494 & 0.672 & \textbf{0.632} & 0.690 & \textbf{0.643} \\
 & Ours & \textbf{0.478} & \textbf{0.487} & \textbf{0.633} & \textbf{0.595} & \textbf{0.702} & 0.624 & \textbf{0.754} & 0.638 \\
\cmidrule(lr){1-10}
iPNDM(4M) & none & 0.544 & 0.442 & 0.699 & \textbf{0.554} & 0.752 & \textbf{0.600} & 0.761 & \textbf{0.623} \\
 & Ours & \textbf{0.568} & \textbf{0.480} & \textbf{0.705} & 0.553 & \textbf{0.755} & 0.598 & \textbf{0.773} & 0.603 \\
\midrule
\multicolumn{10}{l}{\textit{ImageNet-64}} \\
Euler & none & 0.371 & 0.436 & 0.506 & 0.539 & 0.577 & 0.591 & 0.621 & 0.616 \\
 & Ours & \textbf{0.467} & \textbf{0.547} & \textbf{0.588} & \textbf{0.623} & \textbf{0.627} & \textbf{0.641} & \textbf{0.668} & \textbf{0.652} \\
\cmidrule(lr){1-10}
DPM++(2M) & none & 0.448 & 0.527 & 0.597 & 0.641 & 0.660 & 0.653 & 0.686 & \textbf{0.665} \\
 & Ours & \textbf{0.504} & \textbf{0.603} & \textbf{0.623} & \textbf{0.663} & \textbf{0.669} & \textbf{0.663} & \textbf{0.689} & \textbf{0.665} \\
\cmidrule(lr){1-10}
UniPC(3M) & none & 0.398 & 0.457 & 0.607 & 0.645 & \textbf{0.675} & 0.672 & 0.694 & 0.669 \\
 & Ours & \textbf{0.487} & \textbf{0.561} & \textbf{0.617} & \textbf{0.660} & 0.670 & \textbf{0.682} & \textbf{0.696} & \textbf{0.672} \\
\cmidrule(lr){1-10}
iPNDM(4M) & none & 0.490 & 0.555 & 0.629 & 0.651 & \textbf{0.684} & 0.658 & 0.699 & \textbf{0.670} \\
 & Ours & \textbf{0.520} & \textbf{0.614} & \textbf{0.634} & \textbf{0.663} & 0.682 & \textbf{0.664} & \textbf{0.701} & 0.666 \\
\bottomrule\end{tabular}
\end{table}

\begin{table}[htbp]\centering\footnotesize\renewcommand{\arraystretch}{0.9}
\caption{LPIPS and PSNR on all four datasets. Both compare each sample with the 64-step sample from the same initial noise. Bold indicates the lower LPIPS and the higher PSNR per setting. Both are computed on the 500 held-out calibration pairs.}
\label{tab:lpips}
\setlength{\tabcolsep}{4pt}
\begin{tabular}{llcccccccc}\toprule
 & & \multicolumn{2}{c}{NFE 4} & \multicolumn{2}{c}{NFE 6} & \multicolumn{2}{c}{NFE 8} & \multicolumn{2}{c}{NFE 10} \\ \cmidrule(lr){3-4}\cmidrule(lr){5-6}\cmidrule(lr){7-8}\cmidrule(lr){9-10}
Solver & Method & LPIPS & PSNR & LPIPS & PSNR & LPIPS & PSNR & LPIPS & PSNR \\
\midrule
\multicolumn{10}{l}{\textit{CIFAR-10}} \\
Euler & none & 0.301 & 19.00 & 0.216 & 21.19 & 0.166 & 22.99 & 0.132 & 24.55 \\
 & Ours & \textbf{0.240} & \textbf{22.41} & \textbf{0.190} & \textbf{23.57} & \textbf{0.145} & \textbf{25.73} & \textbf{0.122} & \textbf{27.10} \\
\cmidrule(lr){1-10}
DPM++(2M) & none & 0.230 & \textbf{23.46} & 0.147 & 25.81 & 0.102 & 28.29 & 0.071 & 31.00 \\
 & Ours & \textbf{0.213} & 22.03 & \textbf{0.143} & \textbf{26.30} & \textbf{0.099} & \textbf{29.13} & \textbf{0.069} & \textbf{31.66} \\
\cmidrule(lr){1-10}
UniPC(3M) & none & 0.282 & \textbf{20.40} & 0.172 & \textbf{24.61} & \textbf{0.105} & \textbf{28.03} & \textbf{0.063} & \textbf{32.48} \\
 & Ours & \textbf{0.265} & 19.43 & \textbf{0.170} & 23.76 & 0.108 & 27.67 & 0.066 & 31.14 \\
\cmidrule(lr){1-10}
iPNDM(4M) & none & 0.225 & 22.55 & \textbf{0.124} & \textbf{28.03} & \textbf{0.068} & \textbf{32.30} & \textbf{0.041} & \textbf{35.76} \\
 & Ours & \textbf{0.218} & \textbf{23.41} & 0.129 & 26.07 & 0.072 & 30.45 & 0.043 & 34.02 \\
\midrule
\multicolumn{10}{l}{\textit{FFHQ-64}} \\
Euler & none & 0.189 & 19.83 & 0.129 & 22.22 & 0.095 & 24.10 & \textbf{0.072} & 25.73 \\
 & Ours & \textbf{0.164} & \textbf{22.31} & \textbf{0.116} & \textbf{24.56} & \textbf{0.086} & \textbf{26.30} & 0.076 & \textbf{26.01} \\
\cmidrule(lr){1-10}
DPM++(2M) & none & \textbf{0.143} & \textbf{24.47} & 0.084 & 26.94 & 0.052 & 29.91 & \textbf{0.034} & \textbf{32.84} \\
 & Ours & 0.148 & 22.51 & \textbf{0.078} & \textbf{27.62} & \textbf{0.047} & \textbf{31.25} & 0.039 & 31.55 \\
\cmidrule(lr){1-10}
UniPC(3M) & none & \textbf{0.187} & 20.54 & 0.111 & 24.37 & 0.061 & 28.04 & \textbf{0.033} & \textbf{33.23} \\
 & Ours & 0.192 & \textbf{20.83} & \textbf{0.106} & \textbf{25.06} & \textbf{0.059} & \textbf{28.93} & \textbf{0.033} & 32.47 \\
\cmidrule(lr){1-10}
iPNDM(4M) & none & \textbf{0.143} & \textbf{23.03} & \textbf{0.069} & \textbf{28.82} & \textbf{0.035} & \textbf{33.73} & \textbf{0.019} & \textbf{37.74} \\
 & Ours & 0.150 & 22.72 & 0.080 & 26.85 & 0.038 & 32.20 & 0.026 & 34.17 \\
\midrule
\multicolumn{10}{l}{\textit{AFHQv2-64}} \\
Euler & none & 0.269 & 19.44 & 0.198 & 21.43 & 0.150 & 23.11 & 0.120 & 24.57 \\
 & Ours & \textbf{0.240} & \textbf{21.61} & \textbf{0.177} & \textbf{23.56} & \textbf{0.144} & \textbf{24.21} & \textbf{0.109} & \textbf{27.09} \\
\cmidrule(lr){1-10}
DPM++(2M) & none & 0.211 & \textbf{22.94} & 0.134 & \textbf{25.18} & 0.084 & \textbf{28.00} & \textbf{0.055} & \textbf{30.88} \\
 & Ours & \textbf{0.210} & 20.81 & \textbf{0.133} & 22.83 & \textbf{0.083} & 27.97 & \textbf{0.055} & 30.17 \\
\cmidrule(lr){1-10}
UniPC(3M) & none & \textbf{0.268} & 19.66 & 0.197 & 22.07 & 0.112 & 25.50 & 0.066 & 29.96 \\
 & Ours & 0.270 & \textbf{19.71} & \textbf{0.187} & \textbf{22.66} & \textbf{0.109} & \textbf{25.97} & \textbf{0.062} & \textbf{29.99} \\
\cmidrule(lr){1-10}
iPNDM(4M) & none & \textbf{0.217} & \textbf{21.75} & 0.121 & 26.10 & \textbf{0.064} & \textbf{30.50} & \textbf{0.036} & \textbf{34.45} \\
 & Ours & 0.220 & 21.29 & \textbf{0.120} & \textbf{26.34} & 0.065 & 30.48 & 0.040 & 30.61 \\
\midrule
\multicolumn{10}{l}{\textit{ImageNet-64}} \\
Euler & none & 0.355 & 18.73 & 0.260 & 20.81 & 0.199 & 22.53 & 0.160 & 24.00 \\
 & Ours & \textbf{0.298} & \textbf{21.28} & \textbf{0.224} & \textbf{23.05} & \textbf{0.179} & \textbf{24.64} & \textbf{0.145} & \textbf{26.30} \\
\cmidrule(lr){1-10}
DPM++(2M) & none & 0.292 & \textbf{22.62} & 0.188 & \textbf{25.32} & 0.127 & 27.93 & 0.090 & \textbf{30.32} \\
 & Ours & \textbf{0.278} & 20.83 & \textbf{0.177} & 24.40 & \textbf{0.118} & \textbf{28.22} & \textbf{0.087} & 29.80 \\
\cmidrule(lr){1-10}
UniPC(3M) & none & 0.364 & 18.44 & \textbf{0.226} & \textbf{22.69} & \textbf{0.147} & \textbf{25.56} & \textbf{0.096} & \textbf{29.48} \\
 & Ours & \textbf{0.340} & \textbf{19.62} & \textbf{0.226} & 22.63 & 0.154 & 24.35 & \textbf{0.096} & 29.44 \\
\cmidrule(lr){1-10}
iPNDM(4M) & none & 0.284 & 21.21 & \textbf{0.169} & \textbf{25.87} & \textbf{0.104} & \textbf{29.70} & \textbf{0.065} & \textbf{32.88} \\
 & Ours & \textbf{0.277} & \textbf{21.43} & 0.179 & 23.29 & 0.107 & 27.90 & 0.070 & 30.54 \\
\bottomrule\end{tabular}
\end{table}

\begin{table}[htbp]\centering\footnotesize
\caption{Stable Diffusion~1.4 at guidance 7.5 on 30,000 MS-COCO captions disjoint from the calibration captions, as in Table~\ref{tab:ditgrid}. The CLIP score (ViT-B/32), HPSv2.1, and ImageReward are averaged over the captions, KID ($\times10^3$), precision, and recall use 10,000 generated and 10,000 real images, and FD-DINOv2 (ViT-B/14) compares all 30,000 generated images with the 30,000 real images. Bold indicates the better value per setting.}
\label{tab:sd}
\setlength{\tabcolsep}{3pt}
\begin{tabular}{lrrrrrrr}\toprule
Method & CLIP $\uparrow$ & KID $\downarrow$ & FD-DINOv2 $\downarrow$ & Precision $\uparrow$ & Recall $\uparrow$ & HPSv2.1 $\uparrow$ & ImageReward $\uparrow$ \\
\midrule
NFE 4 & 31.00 & 9.05 & 270.2 & 0.481 & 0.390 & 21.54 & -0.405 \\
\quad + Ours & \textbf{31.09} & \textbf{7.53} & \textbf{252.2} & \textbf{0.500} & \textbf{0.418} & \textbf{22.36} & \textbf{-0.287} \\
\addlinespace[2pt]
NFE 6 & 31.54 & 5.81 & 205.0 & 0.570 & 0.414 & 24.20 & -0.033 \\
\quad + Ours & \textbf{31.59} & \textbf{4.91} & \textbf{193.0} & \textbf{0.597} & \textbf{0.439} & \textbf{25.00} & \textbf{0.041} \\
\addlinespace[2pt]
NFE 8 & 31.66 & 5.19 & 192.7 & 0.599 & 0.421 & 25.04 & 0.078 \\
\quad + Ours & \textbf{31.70} & \textbf{3.98} & \textbf{171.6} & \textbf{0.620} & \textbf{0.461} & \textbf{25.47} & \textbf{0.114} \\
\addlinespace[2pt]
NFE 10 & 31.72 & 4.89 & 187.9 & 0.615 & 0.427 & 25.45 & 0.133 \\
\quad + Ours & \textbf{31.76} & \textbf{4.27} & \textbf{176.8} & \textbf{0.626} & \textbf{0.453} & \textbf{25.81} & \textbf{0.165} \\
\bottomrule\end{tabular}
\end{table}

\FloatBarrier
\subsection{\texorpdfstring{Seed Variance of FID}{Seed Variance of FID}}\label{app:seeds}

Table~\ref{tab:seeds} repeats the evaluation of all 64 settings with three evaluation seeds and the same calibration, and reports the mean and standard deviation of FID. In 59 of the 64 settings, ENCORE is lower and the intervals of one standard deviation around the two means do not overlap. In 4 settings, the intervals overlap, including AFHQv2-64 with iPNDM(4M) at NFE~8, and in the remaining one, FFHQ-64 with iPNDM(4M) at NFE~10, the mean rises from 3.90 to 4.01.

\begin{table}[htbp]\centering\scriptsize
\caption{FID over three evaluation seeds on all four datasets. Each entry is the mean $\pm$ the standard deviation over the seeds, and \emph{+ Ours} is the same run with ENCORE. FID at 50,000 samples per seed. Bold indicates the lower mean per setting.}
\label{tab:seeds}
\setlength{\tabcolsep}{1pt}
\begin{tabular*}{\linewidth}{@{\extracolsep{\fill}}lrrrr@{\hspace{8pt}}lrrrr}\toprule
 & \multicolumn{4}{c}{NFE} & & \multicolumn{4}{c}{NFE} \\
\cmidrule(lr){2-5}\cmidrule(lr){7-10}
Solver & 4 & 6 & 8 & 10 & Solver & 4 & 6 & 8 & 10 \\
\midrule
\multicolumn{5}{l}{\textit{CIFAR-10}} & \multicolumn{5}{l}{\textit{ImageNet-64}} \\
Euler & 67.19{\tiny$\,\pm$0.09} & 35.86{\tiny$\,\pm$0.01} & 22.46{\tiny$\,\pm$0.04} & 15.81{\tiny$\,\pm$0.05} & Euler & 56.03{\tiny$\,\pm$0.19} & 31.78{\tiny$\,\pm$0.10} & 20.52{\tiny$\,\pm$0.06} & 14.77{\tiny$\,\pm$0.04} \\
\quad + Ours & \textbf{24.70}{\tiny$\,\pm$0.12} & \textbf{13.12}{\tiny$\,\pm$0.07} & \textbf{8.57}{\tiny$\,\pm$0.05} & \textbf{6.46}{\tiny$\,\pm$0.04} & \quad + Ours & \textbf{33.58}{\tiny$\,\pm$0.14} & \textbf{16.11}{\tiny$\,\pm$0.12} & \textbf{11.06}{\tiny$\,\pm$0.09} & \textbf{8.29}{\tiny$\,\pm$0.05} \\
\cmidrule(lr){1-5}\cmidrule(lr){6-10}
DPM++(2M) & 36.24{\tiny$\,\pm$0.06} & 13.36{\tiny$\,\pm$0.07} & 6.88{\tiny$\,\pm$0.05} & 4.52{\tiny$\,\pm$0.03} & DPM++(2M) & 38.05{\tiny$\,\pm$0.14} & 14.80{\tiny$\,\pm$0.06} & 7.85{\tiny$\,\pm$0.03} & 5.32{\tiny$\,\pm$0.03} \\
\quad + Ours & \textbf{17.44}{\tiny$\,\pm$0.15} & \textbf{6.62}{\tiny$\,\pm$0.07} & \textbf{3.94}{\tiny$\,\pm$0.04} & \textbf{2.99}{\tiny$\,\pm$0.02} & \quad + Ours & \textbf{27.89}{\tiny$\,\pm$0.17} & \textbf{10.52}{\tiny$\,\pm$0.06} & \textbf{6.25}{\tiny$\,\pm$0.03} & \textbf{4.50}{\tiny$\,\pm$0.03} \\
\cmidrule(lr){1-5}\cmidrule(lr){6-10}
UniPC(3M) & 45.18{\tiny$\,\pm$0.14} & 11.29{\tiny$\,\pm$0.05} & 3.99{\tiny$\,\pm$0.02} & 2.94{\tiny$\,\pm$0.02} & UniPC(3M) & 52.94{\tiny$\,\pm$0.15} & 12.48{\tiny$\,\pm$0.12} & 6.44{\tiny$\,\pm$0.02} & 4.80{\tiny$\,\pm$0.03} \\
\quad + Ours & \textbf{28.68}{\tiny$\,\pm$0.15} & \textbf{6.80}{\tiny$\,\pm$0.06} & \textbf{3.94}{\tiny$\,\pm$0.03} & \textbf{2.76}{\tiny$\,\pm$0.01} & \quad + Ours & \textbf{39.20}{\tiny$\,\pm$0.20} & \textbf{11.42}{\tiny$\,\pm$0.08} & \textbf{6.41}{\tiny$\,\pm$0.04} & \textbf{4.26}{\tiny$\,\pm$0.03} \\
\cmidrule(lr){1-5}\cmidrule(lr){6-10}
iPNDM(4M) & 24.95{\tiny$\,\pm$0.05} & 7.17{\tiny$\,\pm$0.06} & 3.76{\tiny$\,\pm$0.03} & 2.81{\tiny$\,\pm$0.03} & iPNDM(4M) & 31.11{\tiny$\,\pm$0.16} & 11.12{\tiny$\,\pm$0.08} & 5.83{\tiny$\,\pm$0.04} & 4.03{\tiny$\,\pm$0.03} \\
\quad + Ours & \textbf{17.92}{\tiny$\,\pm$0.11} & \textbf{5.71}{\tiny$\,\pm$0.05} & \textbf{3.27}{\tiny$\,\pm$0.02} & \textbf{2.67}{\tiny$\,\pm$0.02} & \quad + Ours & \textbf{24.86}{\tiny$\,\pm$0.18} & \textbf{8.75}{\tiny$\,\pm$0.06} & \textbf{4.97}{\tiny$\,\pm$0.04} & \textbf{3.71}{\tiny$\,\pm$0.03} \\
\midrule
\multicolumn{5}{l}{\textit{FFHQ-64}} & \multicolumn{5}{l}{\textit{AFHQv2-64}} \\
Euler & 57.53{\tiny$\,\pm$0.05} & 35.31{\tiny$\,\pm$0.05} & 24.40{\tiny$\,\pm$0.01} & 18.32{\tiny$\,\pm$0.01} & Euler & 29.12{\tiny$\,\pm$0.02} & 17.44{\tiny$\,\pm$0.05} & 11.76{\tiny$\,\pm$0.06} & 8.83{\tiny$\,\pm$0.06} \\
\quad + Ours & \textbf{38.82}{\tiny$\,\pm$0.07} & \textbf{23.49}{\tiny$\,\pm$0.03} & \textbf{16.78}{\tiny$\,\pm$0.03} & \textbf{13.32}{\tiny$\,\pm$0.02} & \quad + Ours & \textbf{21.53}{\tiny$\,\pm$0.05} & \textbf{12.03}{\tiny$\,\pm$0.06} & \textbf{8.15}{\tiny$\,\pm$0.03} & \textbf{6.62}{\tiny$\,\pm$0.03} \\
\cmidrule(lr){1-5}\cmidrule(lr){6-10}
DPM++(2M) & 29.62{\tiny$\,\pm$0.04} & 13.46{\tiny$\,\pm$0.03} & 7.91{\tiny$\,\pm$0.02} & 5.53{\tiny$\,\pm$0.02} & DPM++(2M) & 15.60{\tiny$\,\pm$0.03} & 8.14{\tiny$\,\pm$0.06} & 5.00{\tiny$\,\pm$0.06} & 3.62{\tiny$\,\pm$0.05} \\
\quad + Ours & \textbf{24.03}{\tiny$\,\pm$0.04} & \textbf{10.96}{\tiny$\,\pm$0.02} & \textbf{6.60}{\tiny$\,\pm$0.01} & \textbf{5.22}{\tiny$\,\pm$0.00} & \quad + Ours & \textbf{11.35}{\tiny$\,\pm$0.03} & \textbf{5.85}{\tiny$\,\pm$0.04} & \textbf{3.81}{\tiny$\,\pm$0.06} & \textbf{3.02}{\tiny$\,\pm$0.04} \\
\cmidrule(lr){1-5}\cmidrule(lr){6-10}
UniPC(3M) & 44.88{\tiny$\,\pm$0.06} & 12.99{\tiny$\,\pm$0.02} & 5.50{\tiny$\,\pm$0.02} & 3.79{\tiny$\,\pm$0.03} & UniPC(3M) & 26.91{\tiny$\,\pm$0.02} & 10.15{\tiny$\,\pm$0.03} & 4.11{\tiny$\,\pm$0.03} & 3.46{\tiny$\,\pm$0.04} \\
\quad + Ours & \textbf{31.91}{\tiny$\,\pm$0.03} & \textbf{12.11}{\tiny$\,\pm$0.02} & \textbf{5.26}{\tiny$\,\pm$0.02} & \textbf{3.65}{\tiny$\,\pm$0.01} & \quad + Ours & \textbf{18.95}{\tiny$\,\pm$0.03} & \textbf{7.78}{\tiny$\,\pm$0.03} & \textbf{3.49}{\tiny$\,\pm$0.03} & \textbf{2.51}{\tiny$\,\pm$0.04} \\
\cmidrule(lr){1-5}\cmidrule(lr){6-10}
iPNDM(4M) & 28.44{\tiny$\,\pm$0.04} & 9.98{\tiny$\,\pm$0.01} & 5.45{\tiny$\,\pm$0.00} & \textbf{3.90}{\tiny$\,\pm$0.02} & iPNDM(4M) & 14.79{\tiny$\,\pm$0.02} & 5.12{\tiny$\,\pm$0.04} & 2.91{\tiny$\,\pm$0.05} & 2.43{\tiny$\,\pm$0.04} \\
\quad + Ours & \textbf{23.34}{\tiny$\,\pm$0.02} & \textbf{8.54}{\tiny$\,\pm$0.02} & \textbf{4.97}{\tiny$\,\pm$0.00} & 4.01{\tiny$\,\pm$0.01} & \quad + Ours & \textbf{12.79}{\tiny$\,\pm$0.00} & \textbf{5.10}{\tiny$\,\pm$0.04} & \textbf{2.90}{\tiny$\,\pm$0.05} & \textbf{2.42}{\tiny$\,\pm$0.04} \\
\bottomrule\end{tabular*}
\end{table}
\FloatBarrier
\subsection{All Four Datasets}\label{app:layeredapp}

Table~\ref{tab:layeredapp} reports the four solvers with and without the correction on all four pixel-space datasets, under the calibration and protocol of Table~\ref{tab:layered}.

\begin{table}[htbp]\centering\small
\caption{Pixel-space grid, all four datasets. FID at 50,000 samples, the same calibration and protocol as Table~\ref{tab:layered}. Each pair is the baseline run and the same run with ENCORE, and bold indicates the lower FID. The published methods of Table~\ref{tab:layered} are stacked on CIFAR-10 and ImageNet-64 only.}
\label{tab:layeredapp}
\setlength{\tabcolsep}{3pt}
\begin{tabular*}{\linewidth}{@{\extracolsep{\fill}}lrrrr@{\hspace{16pt}}lrrrr}\toprule
 & \multicolumn{4}{c}{NFE} & & \multicolumn{4}{c}{NFE} \\
\cmidrule(lr){2-5}\cmidrule(lr){7-10}
Solver & 4 & 6 & 8 & 10 & Solver & 4 & 6 & 8 & 10 \\
\midrule
\multicolumn{5}{l}{\textit{CIFAR-10}} & \multicolumn{5}{l}{\textit{ImageNet-64}} \\
Euler & 67.31 & 35.86 & 22.49 & 15.85 & Euler & 56.11 & 31.67 & 20.46 & 14.75 \\
\quad + Ours & \textbf{24.58} & \textbf{13.04} & \textbf{\phantom{0}8.55} & \textbf{\phantom{0}6.47} & \quad + Ours & \textbf{33.45} & \textbf{15.96} & \textbf{10.95} & \textbf{\phantom{0}8.25} \\
\cmidrule(lr){1-5}\cmidrule(lr){6-10}
DPM++(2M) & 36.32 & 13.45 & \phantom{0}6.95 & \phantom{0}4.57 & DPM++(2M) & 37.99 & 14.74 & \phantom{0}7.85 & \phantom{0}5.34 \\
\quad + Ours & \textbf{17.43} & \textbf{\phantom{0}6.69} & \textbf{\phantom{0}3.98} & \textbf{\phantom{0}3.01} & \quad + Ours & \textbf{27.72} & \textbf{10.46} & \textbf{\phantom{0}6.26} & \textbf{\phantom{0}4.52} \\
\cmidrule(lr){1-5}\cmidrule(lr){6-10}
UniPC(3M) & 45.01 & 11.30 & \phantom{0}4.02 & \phantom{0}2.96 & UniPC(3M) & 52.88 & 12.37 & \phantom{0}6.42 & \phantom{0}4.80 \\
\quad + Ours & \textbf{28.49} & \textbf{\phantom{0}6.80} & \textbf{\phantom{0}3.96} & \textbf{\phantom{0}2.78} & \quad + Ours & \textbf{39.09} & \textbf{11.33} & \textbf{\phantom{0}6.37} & \textbf{\phantom{0}4.25} \\
\cmidrule(lr){1-5}\cmidrule(lr){6-10}
iPNDM(4M) & 24.98 & \phantom{0}7.23 & \phantom{0}3.78 & \phantom{0}2.84 & iPNDM(4M) & 30.99 & 11.02 & \phantom{0}5.85 & \phantom{0}4.06 \\
\quad + Ours & \textbf{17.84} & \textbf{\phantom{0}5.75} & \textbf{\phantom{0}3.29} & \textbf{\phantom{0}2.69} & \quad + Ours & \textbf{24.65} & \textbf{\phantom{0}8.69} & \textbf{\phantom{0}4.99} & \textbf{\phantom{0}3.74} \\
\midrule
\multicolumn{5}{l}{\textit{FFHQ-64}} & \multicolumn{5}{l}{\textit{AFHQv2-64}} \\
Euler & 57.47 & 35.31 & 24.40 & 18.31 & Euler & 29.12 & 17.37 & 11.68 & \phantom{0}8.75 \\
\quad + Ours & \textbf{38.72} & \textbf{23.49} & \textbf{16.74} & \textbf{13.30} & \quad + Ours & \textbf{21.54} & \textbf{12.00} & \textbf{\phantom{0}8.13} & \textbf{\phantom{0}6.57} \\
\cmidrule(lr){1-5}\cmidrule(lr){6-10}
DPM++(2M) & 29.57 & 13.47 & \phantom{0}7.92 & \phantom{0}5.53 & DPM++(2M) & 15.56 & \phantom{0}8.06 & \phantom{0}4.91 & \phantom{0}3.55 \\
\quad + Ours & \textbf{23.97} & \textbf{10.96} & \textbf{\phantom{0}6.60} & \textbf{\phantom{0}5.22} & \quad + Ours & \textbf{11.34} & \textbf{\phantom{0}5.81} & \textbf{\phantom{0}3.73} & \textbf{\phantom{0}2.96} \\
\cmidrule(lr){1-5}\cmidrule(lr){6-10}
UniPC(3M) & 44.87 & 12.99 & \phantom{0}5.53 & \phantom{0}3.82 & UniPC(3M) & 26.91 & 10.13 & \phantom{0}4.09 & \phantom{0}3.41 \\
\quad + Ours & \textbf{31.87} & \textbf{12.10} & \textbf{\phantom{0}5.28} & \textbf{\phantom{0}3.67} & \quad + Ours & \textbf{18.95} & \textbf{\phantom{0}7.78} & \textbf{\phantom{0}3.46} & \textbf{\phantom{0}2.46} \\
\cmidrule(lr){1-5}\cmidrule(lr){6-10}
iPNDM(4M) & 28.43 & \phantom{0}9.98 & \phantom{0}5.44 & \textbf{\phantom{0}3.93} & iPNDM(4M) & 14.78 & \phantom{0}5.08 & \phantom{0}2.84 & \phantom{0}2.38 \\
\quad + Ours & \textbf{23.31} & \textbf{\phantom{0}8.55} & \textbf{\phantom{0}4.96} & \phantom{0}4.01 & \quad + Ours & \textbf{12.78} & \textbf{\phantom{0}5.06} & \textbf{\phantom{0}2.83} & \textbf{\phantom{0}2.37} \\
\bottomrule\end{tabular*}
\end{table}

\FloatBarrier
\subsection{Stacking on LA-DPM, RX-DPM, and STORK-4}\label{app:outofrange}

We also stack the correction on three further acceleration methods, LA-DPM, RX-DPM, and STORK-4, which are mainly evaluated at larger NFEs than those in Table~\ref{tab:layered} and are therefore compared at NFE 10, 12, and 15. LA-DPM extrapolates the clean-image estimates one step ahead, RX-DPM applies Richardson extrapolation across steps, and STORK-4 is a stabilized fourth-order Runge--Kutta solver. RX-DPM and STORK-4 run from their official code, LA-DPM is ported from its official code to the EDM checkpoint, and all three use the settings their papers fix for CIFAR-10. STORK-4 runs on the DDPM checkpoint released with PNDM, so its pair is read against its own baseline row, and its NFE here counts the three start-up calls and the closing Tweedie call that its paper leaves out. Table~\ref{tab:outofrange} reports the results: the correction lowers the FID in all nine pairs, and the largest improvement is on LA-DPM at NFE 10.

\begin{table}[htbp]\centering\small
\caption{Stacking on LA-DPM, RX-DPM, and STORK-4 at NFE 10, 12, and 15. FID on CIFAR-10 at 50,000 samples. Bold indicates the lower of a pair.}
\label{tab:outofrange}
\setlength{\tabcolsep}{4pt}
\begin{tabular}{lrrr}\toprule
 & \multicolumn{3}{c}{NFE} \\
\cmidrule(lr){2-4}
 & 10 & 12 & 15 \\
\midrule
LA-DPM (Euler) \citep{zhang2023ladpm}, $\lambda{=}0.1$ & 15.57 & \phantom{0}9.78 & \phantom{0}7.19 \\
\quad + Ours & \textbf{\phantom{0}6.46} & \textbf{\phantom{0}4.64} & \textbf{\phantom{0}3.92} \\
\cmidrule(lr){2-4}
RX-DPM (Euler) \citep{rxdpm2025} & \phantom{0}5.22 & \phantom{0}4.18 & \phantom{0}3.36 \\
\quad + Ours & \textbf{\phantom{0}3.96} & \textbf{\phantom{0}3.32} & \textbf{\phantom{0}3.05} \\
\cmidrule(lr){2-4}
STORK-4 \citep{tan2025stork} & \phantom{0}8.78 & \phantom{0}6.94 & \phantom{0}5.53 \\
\quad + Ours & \textbf{\phantom{0}6.25} & \textbf{\phantom{0}4.67} & \textbf{\phantom{0}4.32} \\
\bottomrule\end{tabular}
\end{table}

\FloatBarrier
\subsection{\texorpdfstring{Feature Space of the Coefficients}{Feature Space of the Coefficients}}\label{app:fitscore}

Table~\ref{tab:fitscore} extends Table~\ref{tab:fitspace} to all four solvers at NFE 6. The coefficients can be solved in either network, and the Inception FID falls in both cases, except for AFHQv2-64 with iPNDM(4M) when the coefficients are solved in DINOv2.

\begin{table}[htbp]\centering\footnotesize
\caption{Feature space of the coefficients, all four solvers. Inception FID ($\downarrow$) at 50,000 samples at NFE 6. Columns indicate the network the coefficients were solved in, with none the baseline and Inception the deployed choice. Bold indicates the lower FID of the two networks.}
\label{tab:fitscore}
\setlength{\tabcolsep}{4pt}
\begin{tabular}{lrrr}\toprule
 & \multicolumn{3}{c}{NFE 6} \\
\cmidrule(lr){2-4}
Dataset / Solver & none & Inception & DINOv2 \\
\midrule
CIFAR-10 / Euler & 35.86 & \textbf{13.04} & 15.47 \\
CIFAR-10 / DPM++(2M) & 13.45 & \textbf{6.69} & 7.27 \\
CIFAR-10 / UniPC(3M) & 11.30 & \textbf{6.80} & 7.45 \\
CIFAR-10 / iPNDM(4M) & 7.23 & \textbf{5.75} & 6.34 \\
\addlinespace[2pt]
FFHQ-64 / Euler & 35.31 & \textbf{23.49} & 23.59 \\
FFHQ-64 / DPM++(2M) & 13.47 & \textbf{10.96} & 11.86 \\
FFHQ-64 / UniPC(3M) & 12.99 & \textbf{12.10} & 12.40 \\
FFHQ-64 / iPNDM(4M) & 9.98 & 8.55 & \textbf{8.54} \\
\addlinespace[2pt]
AFHQv2-64 / Euler & 17.37 & \textbf{12.00} & 12.37 \\
AFHQv2-64 / DPM++(2M) & 8.06 & \textbf{5.81} & 5.96 \\
AFHQv2-64 / UniPC(3M) & 10.13 & \textbf{7.78} & 8.43 \\
AFHQv2-64 / iPNDM(4M) & 5.08 & \textbf{5.06} & 5.45 \\
\addlinespace[2pt]
ImageNet-64 / Euler & 31.67 & 15.96 & \textbf{15.87} \\
ImageNet-64 / DPM++(2M) & 14.74 & 10.46 & \textbf{10.42} \\
ImageNet-64 / UniPC(3M) & 12.37 & 11.33 & \textbf{11.08} \\
ImageNet-64 / iPNDM(4M) & 11.02 & \textbf{8.69} & 8.88 \\
\bottomrule\end{tabular}
\end{table}

For audio, Table~\ref{tab:audioclap} reports the CLAP score of the VGGish row of Table~\ref{tab:fitspace}, whose coefficients are solved in VGGish features. The score rises at every NFE even though this solve never uses CLAP.

\begin{table}[htbp]\centering\small
\caption{CLAP score of AudioLDM~2 on AudioCaps, 957 clips. \emph{Ours (VGGish)} solves the coefficients in VGGish features instead of CLAP features, and \emph{none} is the baseline. Bold indicates the higher value per setting.}
\label{tab:audioclap}
\setlength{\tabcolsep}{4pt}
\begin{tabular}{lrrr}\toprule
Method & NFE 4 & NFE 8 & NFE 16 \\
\midrule
none & 0.118 & 0.329 & 0.397 \\
Ours (VGGish) & \textbf{0.151} & \textbf{0.378} & \textbf{0.425} \\
\bottomrule\end{tabular}
\end{table}

\FloatBarrier
\subsection{Stage Ablation on All Four Datasets}\label{app:main}

Table~\ref{tab:main} extends Table~\ref{tab:stages} to all four datasets and four solvers, with the baseline, each stage alone, and the two orders under the calibration and protocol of Table~\ref{tab:layered}. The counts of Section~\ref{sec:ablation} are read from this table.

\begin{table}[htbp]\centering\footnotesize
\caption{Stage ablation on all four datasets. FID at 50,000 samples. \emph{S} and \emph{M} denote each stage alone, and \textbf{S2M} and \textbf{M2S} denote the two orders. Bold and underline denote the lowest and second-lowest corrected FID per column.}
\label{tab:main}
\setlength{\tabcolsep}{1.5pt}
\begin{tabular}{llrrrr@{\hspace{10pt}}llrrrr}\toprule
\multicolumn{2}{c}{} & \multicolumn{4}{c}{NFE} & \multicolumn{2}{c}{} & \multicolumn{4}{c}{NFE} \\
\cmidrule(lr){3-6}\cmidrule(lr){9-12}Solver & Stage & 4 & 6 & 8 & 10 & Solver & Stage & 4 & 6 & 8 & 10 \\
\midrule
\multicolumn{6}{l}{\textit{CIFAR-10}} & \multicolumn{6}{l}{\textit{FFHQ-64}} \\
Euler & none & 67.31 & 35.86 & 22.49 & 15.85 & Euler & none & 57.47 & 35.31 & 24.40 & 18.31 \\
 & S only & 40.72 & 22.84 & 14.88 & 10.92 &  & S only & 49.43 & 31.29 & 21.89 & 16.56 \\
 & M only & 32.59 & 17.79 & 10.17 & \underline{\phantom{0}7.35} &  & M only & \underline{34.49} & \textbf{20.93} & \textbf{15.39} & \textbf{11.68} \\
 & M2S & \underline{27.33} & \underline{17.15} & \underline{\phantom{0}9.84} & \phantom{0}7.75 &  & M2S & \textbf{34.19} & \underline{21.39} & \underline{16.13} & \underline{12.14} \\
 & \textbf{S2M} (ours) & \textbf{24.58} & \textbf{13.04} & \textbf{\phantom{0}8.55} & \textbf{\phantom{0}6.47} &  & \textbf{S2M} (ours) & 38.72 & 23.49 & 16.74 & 13.30 \\
\addlinespace[1.5pt]\cmidrule(lr){1-6}\cmidrule(lr){7-12}\addlinespace[1.5pt]
DPM++(2M) & none & 36.32 & 13.45 & \phantom{0}6.95 & \phantom{0}4.57 & DPM++(2M) & none & 29.57 & 13.47 & \phantom{0}7.92 & \phantom{0}5.53 \\
 & S only & 23.82 & \phantom{0}9.69 & \phantom{0}5.70 & \phantom{0}4.12 &  & S only & 28.00 & 12.76 & \phantom{0}7.76 & \phantom{0}5.50 \\
 & M only & 21.58 & \underline{\phantom{0}7.08} & \underline{\phantom{0}4.13} & \underline{\phantom{0}3.06} &  & M only & \textbf{23.57} & \textbf{\phantom{0}9.58} & \textbf{\phantom{0}6.11} & \textbf{\phantom{0}5.11} \\
 & M2S & \underline{19.01} & \phantom{0}7.60 & \phantom{0}4.57 & \phantom{0}3.25 &  & M2S & \underline{23.67} & \underline{\phantom{0}9.63} & \underline{\phantom{0}6.15} & \underline{\phantom{0}5.13} \\
 & \textbf{S2M} (ours) & \textbf{17.43} & \textbf{\phantom{0}6.69} & \textbf{\phantom{0}3.98} & \textbf{\phantom{0}3.01} &  & \textbf{S2M} (ours) & 23.97 & 10.96 & \phantom{0}6.60 & \phantom{0}5.22 \\
\addlinespace[1.5pt]\cmidrule(lr){1-6}\cmidrule(lr){7-12}\addlinespace[1.5pt]
UniPC(3M) & none & 45.01 & 11.30 & \phantom{0}4.02 & \phantom{0}2.96 & UniPC(3M) & none & 44.87 & 12.99 & \phantom{0}5.53 & \phantom{0}3.82 \\
 & S only & 35.44 & 10.57 & \phantom{0}4.80 & \phantom{0}3.16 &  & S only & 41.19 & 13.72 & \phantom{0}5.57 & \phantom{0}3.77 \\
 & M only & 32.15 & \underline{\phantom{0}7.52} & \phantom{0}4.11 & \textbf{\phantom{0}2.68} &  & M only & \textbf{31.37} & \underline{11.92} & \textbf{\phantom{0}5.20} & \phantom{0}3.73 \\
 & M2S & \underline{29.82} & \phantom{0}7.83 & \underline{\phantom{0}3.97} & \phantom{0}2.79 &  & M2S & 32.00 & \textbf{11.92} & \underline{\phantom{0}5.27} & \underline{\phantom{0}3.70} \\
 & \textbf{S2M} (ours) & \textbf{28.49} & \textbf{\phantom{0}6.80} & \textbf{\phantom{0}3.96} & \underline{\phantom{0}2.78} &  & \textbf{S2M} (ours) & \underline{31.87} & 12.10 & \phantom{0}5.28 & \textbf{\phantom{0}3.67} \\
\addlinespace[1.5pt]\cmidrule(lr){1-6}\cmidrule(lr){7-12}\addlinespace[1.5pt]
iPNDM(4M) & none & 24.98 & \phantom{0}7.23 & \phantom{0}3.78 & \phantom{0}2.84 & iPNDM(4M) & none & 28.43 & \phantom{0}9.98 & \phantom{0}5.44 & \phantom{0}3.93 \\
 & S only & \underline{19.63} & \phantom{0}6.58 & \phantom{0}3.64 & \phantom{0}2.79 &  & S only & 27.62 & \phantom{0}9.88 & \phantom{0}5.42 & \underline{\phantom{0}3.95} \\
 & M only & 23.21 & \underline{\phantom{0}6.32} & \underline{\phantom{0}3.30} & \textbf{\phantom{0}2.69} &  & M only & \textbf{22.88} & \textbf{\phantom{0}8.48} & \textbf{\phantom{0}4.94} & \phantom{0}3.95 \\
 & M2S & 21.09 & \phantom{0}6.50 & \phantom{0}3.50 & \phantom{0}2.79 &  & M2S & \underline{23.28} & \phantom{0}8.70 & \phantom{0}4.96 & \textbf{\phantom{0}3.94} \\
 & \textbf{S2M} (ours) & \textbf{17.84} & \textbf{\phantom{0}5.75} & \textbf{\phantom{0}3.29} & \underline{\phantom{0}2.69} &  & \textbf{S2M} (ours) & 23.31 & \underline{\phantom{0}8.55} & \underline{\phantom{0}4.96} & \phantom{0}4.01 \\
\midrule
\multicolumn{6}{l}{\textit{ImageNet-64}} & \multicolumn{6}{l}{\textit{AFHQv2-64}} \\
Euler & none & 56.11 & 31.67 & 20.46 & 14.75 & Euler & none & 29.12 & 17.37 & 11.68 & \phantom{0}8.75 \\
 & S only & 46.87 & 24.14 & 15.45 & 11.24 &  & S only & 23.68 & 14.31 & \phantom{0}9.99 & \phantom{0}7.70 \\
 & M only & 34.79 & 17.63 & 11.78 & \phantom{0}8.92 &  & M only & 23.24 & 13.11 & \phantom{0}9.14 & \phantom{0}6.66 \\
 & M2S & \underline{33.58} & \underline{16.67} & \underline{11.47} & \underline{\phantom{0}8.87} &  & M2S & \underline{21.85} & \underline{12.76} & \underline{\phantom{0}9.04} & \textbf{\phantom{0}6.54} \\
 & \textbf{S2M} (ours) & \textbf{33.45} & \textbf{15.96} & \textbf{10.95} & \textbf{\phantom{0}8.25} &  & \textbf{S2M} (ours) & \textbf{21.54} & \textbf{12.00} & \textbf{\phantom{0}8.13} & \underline{\phantom{0}6.57} \\
\addlinespace[1.5pt]\cmidrule(lr){1-6}\cmidrule(lr){7-12}\addlinespace[1.5pt]
DPM++(2M) & none & 37.99 & 14.74 & \phantom{0}7.85 & \phantom{0}5.34 & DPM++(2M) & none & 15.56 & \phantom{0}8.06 & \phantom{0}4.91 & \phantom{0}3.55 \\
 & S only & 30.51 & 11.50 & \underline{\phantom{0}6.66} & \phantom{0}4.87 &  & S only & 12.77 & \phantom{0}7.49 & \phantom{0}4.91 & \phantom{0}3.60 \\
 & M only & 34.03 & 12.32 & \phantom{0}6.78 & \underline{\phantom{0}4.71} &  & M only & 13.21 & \underline{\phantom{0}5.91} & \underline{\phantom{0}3.73} & \textbf{\phantom{0}2.94} \\
 & M2S & \underline{27.95} & \underline{11.42} & \phantom{0}6.67 & \phantom{0}4.79 &  & M2S & \underline{12.36} & \phantom{0}5.93 & \phantom{0}3.77 & \phantom{0}2.96 \\
 & \textbf{S2M} (ours) & \textbf{27.72} & \textbf{10.46} & \textbf{\phantom{0}6.26} & \textbf{\phantom{0}4.52} &  & \textbf{S2M} (ours) & \textbf{11.34} & \textbf{\phantom{0}5.81} & \textbf{\phantom{0}3.73} & \underline{\phantom{0}2.96} \\
\addlinespace[1.5pt]\cmidrule(lr){1-6}\cmidrule(lr){7-12}\addlinespace[1.5pt]
UniPC(3M) & none & 52.88 & 12.37 & \phantom{0}6.42 & \phantom{0}4.80 & UniPC(3M) & none & 26.91 & 10.13 & \phantom{0}4.09 & \phantom{0}3.41 \\
 & S only & 42.93 & 11.89 & \phantom{0}6.94 & \phantom{0}4.81 &  & S only & 22.84 & 10.37 & \phantom{0}3.96 & \phantom{0}3.27 \\
 & M only & 43.16 & \underline{11.81} & \textbf{\phantom{0}6.02} & \textbf{\phantom{0}4.18} &  & M only & 20.86 & \underline{\phantom{0}7.97} & \phantom{0}3.55 & \textbf{\phantom{0}2.45} \\
 & M2S & \underline{40.25} & 12.46 & \underline{\phantom{0}6.25} & \phantom{0}4.26 &  & M2S & \underline{20.52} & \phantom{0}8.06 & \underline{\phantom{0}3.49} & \phantom{0}2.49 \\
 & \textbf{S2M} (ours) & \textbf{39.09} & \textbf{11.33} & \phantom{0}6.37 & \underline{\phantom{0}4.25} &  & \textbf{S2M} (ours) & \textbf{18.95} & \textbf{\phantom{0}7.78} & \textbf{\phantom{0}3.46} & \underline{\phantom{0}2.46} \\
\addlinespace[1.5pt]\cmidrule(lr){1-6}\cmidrule(lr){7-12}\addlinespace[1.5pt]
iPNDM(4M) & none & 30.99 & 11.02 & \phantom{0}5.85 & \phantom{0}4.06 & iPNDM(4M) & none & 14.78 & \phantom{0}5.08 & \phantom{0}2.84 & \phantom{0}2.38 \\
 & S only & 26.69 & \phantom{0}9.84 & \phantom{0}5.51 & \phantom{0}3.98 &  & S only & 13.49 & \underline{\phantom{0}5.02} & \phantom{0}2.83 & \phantom{0}2.38 \\
 & M only & 27.29 & \underline{\phantom{0}9.56} & \underline{\phantom{0}5.25} & \underline{\phantom{0}3.75} &  & M only & 14.27 & \phantom{0}5.11 & \textbf{\phantom{0}2.83} & \underline{\phantom{0}2.37} \\
 & M2S & \underline{25.81} & \phantom{0}9.67 & \phantom{0}5.39 & \phantom{0}3.79 &  & M2S & \underline{13.26} & \textbf{\phantom{0}5.00} & \phantom{0}2.83 & \phantom{0}2.44 \\
 & \textbf{S2M} (ours) & \textbf{24.65} & \textbf{\phantom{0}8.69} & \textbf{\phantom{0}4.99} & \textbf{\phantom{0}3.74} &  & \textbf{S2M} (ours) & \textbf{12.78} & \phantom{0}5.06 & \underline{\phantom{0}2.83} & \textbf{\phantom{0}2.37} \\
\bottomrule\end{tabular}
\end{table}

\FloatBarrier
\subsection{\texorpdfstring{Band-Power Deficit and the Order of the Stages on FFHQ-64}{Band-Power Deficit and the Order of the Stages on FFHQ-64}}\label{app:ffhq}

On FFHQ-64, Stage~\textbf{M} alone reaches a lower FID than the deployed order S2M in 15 of the 16 settings, and the order M2S reaches a lower FID than S2M in 12 of the 16 settings (Table~\ref{tab:main}). Table~\ref{tab:ffhq} relates this to the band-power deficit of the baseline, which is what Stage~\textbf{S} removes. FFHQ-64 has the smallest deficit of the four datasets in 13 of the 16 settings, and the smallest relative FID reduction from Stage~\textbf{S} alone in 11 of the 16 settings (Table~\ref{tab:main}).

\begin{table}[htbp]\centering\small
\caption{Band-power deficit of the baseline on all four datasets. The deficit is the root mean square over the 16 bands of the log ratio of the band power of the few-step sample to the target, measured on the calibration pairs. Bold indicates the smallest deficit per setting.}
\label{tab:ffhq}
\setlength{\tabcolsep}{4pt}
\begin{tabular}{llrrrr}\toprule
Solver & NFE & CIFAR-10 & FFHQ-64 & AFHQv2-64 & ImageNet-64 \\
\midrule
Euler & 4 & 2.27 & \textbf{2.06} & 2.25 & 2.76 \\
 & 6 & 1.72 & \textbf{1.52} & 1.69 & 2.11 \\
 & 8 & 1.36 & \textbf{1.19} & 1.29 & 1.64 \\
 & 10 & 1.11 & \textbf{0.96} & 1.02 & 1.32 \\
\cmidrule(lr){1-6}
DPM++(2M) & 4 & 1.27 & \textbf{0.96} & 1.01 & 1.73 \\
 & 6 & 0.71 & \textbf{0.42} & 0.50 & 0.90 \\
 & 8 & 0.42 & \textbf{0.21} & 0.24 & 0.48 \\
 & 10 & 0.26 & \textbf{0.12} & 0.14 & 0.28 \\
\cmidrule(lr){1-6}
UniPC(3M) & 4 & 1.61 & \textbf{1.43} & 1.51 & 2.30 \\
 & 6 & 0.51 & \textbf{0.28} & 0.32 & 0.63 \\
 & 8 & 0.12 & 0.12 & 0.18 & \textbf{0.09} \\
 & 10 & 0.11 & \textbf{0.07} & 0.13 & 0.08 \\
\cmidrule(lr){1-6}
iPNDM(4M) & 4 & 1.18 & \textbf{1.02} & 1.11 & 1.83 \\
 & 6 & 0.37 & \textbf{0.28} & 0.29 & 0.66 \\
 & 8 & 0.13 & 0.14 & \textbf{0.08} & 0.29 \\
 & 10 & 0.07 & 0.06 & \textbf{0.02} & 0.14 \\
\bottomrule\end{tabular}
\end{table}
\FloatBarrier
\subsection{Order of the Two Stages in Audio}\label{app:audioorder}

Table~\ref{tab:audioorder} compares the two orders on AudioLDM~2, each calibrated from scratch. The deployed order reaches a lower FAD at every NFE.

\begin{table}[htbp]\centering\small
\caption{Order of the two stages in audio. FAD ($\downarrow$) for AudioLDM~2 on AudioCaps, 957 clips, target at 64 steps. Each order is calibrated from scratch. FAD is computed with a different VGGish implementation, so the scale differs from Table~\ref{tab:audio}. Bold indicates the lower of each pair.}
\label{tab:audioorder}
\begin{tabular}{rrrr}\toprule
 & \multicolumn{3}{c}{FAD against real audio} \\
\cmidrule(lr){2-4}
NFE & none & S2M & M2S \\
\midrule
4 & 3.822 & \textbf{2.818} & 2.840 \\
8 & 2.343 & \textbf{1.055} & 1.116 \\
16 & 1.252 & \textbf{0.791} & 0.843 \\
\bottomrule
\end{tabular}
\end{table}

\FloatBarrier
\subsection{Choice of the History Depth $K$}\label{app:ldmksweep}

We sweep the history depth $K$ on the image and audio latent models on 5,000 images and 957 audio clips and report the scores in Tables~\ref{tab:ldmksweep} and~\ref{tab:audioksweep}, together with the $K$ that scores best (oracle) and the $K$ the held-out rule picks without seeing these scores.

\begin{table}[htbp]\centering\footnotesize
\caption{History depth $K$ on image latent diffusion. FID at 5,000 samples. The last three columns denote the oracle $K$, the $K$ the held-out rule picks, and their gap.}
\label{tab:ldmksweep}
\setlength{\tabcolsep}{2pt}
\begin{tabular}{llrrrrrrrrrrrrr}\toprule
 &  & & \multicolumn{9}{c}{FID at fixed $K$} & \multicolumn{3}{c}{rule vs.\ oracle} \\
\cmidrule(lr){4-12} \cmidrule(lr){13-15}
Model & NFE & none & 1 & 2 & 3 & 4 & 5 & 6 & 7 & 8 & 9 & oracle & picked & $\Delta$ \\
\midrule
DiT-XL/2 & 4 & 53.17 & 22.51 & 29.99 & 29.49 & -- & -- & -- & -- & -- & -- & 1 & 1 & +0.00 \\
DiT-XL/2 & 6 & 18.36 & 13.29 & 13.67 & 12.04 & 11.54 & 11.49 & -- & -- & -- & -- & 5 & 5 & +0.00 \\
DiT-XL/2 & 8 & 12.42 & 11.52 & 10.81 & 10.52 & 10.47 & 10.47 & 10.45 & 10.46 & -- & -- & 6 & 5 & +0.02 \\
DiT-XL/2 & 10 & 11.39 & 11.25 & 10.58 & 10.51 & 10.47 & 10.46 & 10.44 & 10.20 & 10.19 & 10.20 & 8 & 9 & +0.01 \\
SD 1.4 & 4 & 30.58 & 27.65 & 34.60 & 43.32 & -- & -- & -- & -- & -- & -- & 1 & 1 & +0.00 \\
SD 1.4 & 6 & 24.52 & 22.71 & 21.61 & 21.22 & 21.52 & 21.29 & -- & -- & -- & -- & 3 & 1 & +1.48 \\
SD 1.4 & 8 & 23.46 & 21.90 & 21.00 & 20.85 & 20.93 & 20.89 & 21.19 & 20.92 & -- & -- & 3 & 4 & +0.08 \\
SD 1.4 & 10 & 22.96 & 21.97 & 21.72 & 21.66 & 21.49 & 21.41 & 21.45 & 21.36 & 21.36 & 21.45 & 8 & 3 & +0.30 \\
\bottomrule\end{tabular}
\end{table}

\begin{table}[htbp]\centering\small
\caption{History depth $K$ in audio latent diffusion. AudioLDM~2 on AudioCaps, 957 clips at guidance 3.5, FAD against the real clips, computed with a different VGGish implementation, so the scale differs from Table~\ref{tab:audio}. The coefficients are solved in VGGish features here, not in CLAP. One column per $K$, then the oracle $K$ and the $K$ the held-out rule picks. A dash indicates that $K$ exceeds the $N-1$ differences available.}
\label{tab:audioksweep}
\setlength{\tabcolsep}{4pt}
\begin{tabular}{lrrrrrrrrrrr}\toprule
NFE & none & $K{=}1$ & $K{=}2$ & $K{=}3$ & $K{=}4$ & $K{=}6$ & $K{=}8$ & $K{=}12$ & $K{=}15$ & oracle $K$ & picked $K$ \\
\midrule
4 & 3.82 & 2.85 & 2.85 & 2.96 & -- & -- & -- & -- & -- & 1 & 2 \\
8 & 2.34 & 1.18 & 1.19 & 1.20 & 1.32 & 1.33 & -- & -- & -- & 1 & 1 \\
16 & 1.25 & 0.83 & 0.84 & 0.84 & 0.85 & 0.84 & 0.84 & 0.85 & 0.84 & 1 & 1 \\
\bottomrule\end{tabular}
\end{table}

\FloatBarrier
\subsection{\texorpdfstring{Comparison with Simple Baselines and BFR}{Comparison with Simple Baselines and BFR}}\label{app:baselines}

Table~\ref{tab:baselines} compares ENCORE with four simple baselines on all four datasets at NFE 4 and 8. Fixed extrapolation moves the final sample along its last denoising difference, $x_N+c\,d_1$, and S + Fixed extrapolation applies Stage~\textbf{S} first and then the same extrapolation, with $c$ chosen again on the output of Stage~\textbf{S}. Sharpening is unsharp masking, which subtracts a blurred copy from each image and adds the difference back with a fixed strength. PCA directions replaces $d_k$ by the principal directions of the residual between the target and the Stage~\textbf{S} samples on the calibration pairs. The scalar $c$ and the sharpening strength are chosen on the held-out half of the calibration pairs, as $K$ is. ENCORE has the lowest FID in 28 of the 32 settings. Fixed extrapolation reaches a lower FID in the remaining 4 settings, three of them on FFHQ-64. S + Fixed extrapolation has a lower FID than Fixed extrapolation in 22 of the 32 settings. It has a lower FID than ENCORE in only 1 of the 32 settings, FFHQ-64 with DPM++(2M) at NFE 8 (6.44 against 6.60). Sharpening and PCA directions do not reach a lower FID than ENCORE in any setting. Table~\ref{tab:bfr} compares ENCORE with BFR \citep{peng2026bfr} on CIFAR-10 with Euler at NFE~4. BFR adds 26 network evaluations per sample with its default adaptive solver and 1 when run as a single step, whereas ENCORE adds no network evaluation. ENCORE reaches a lower FID and FD-DINOv2 and a higher precision and recall than both settings of BFR.

\begin{table}[htbp]\centering\footnotesize
\caption{Simple baselines on all four datasets at NFE 4 and 8. \emph{Fixed extrapolation} is $x_N+c\,d_1$, \emph{S + Fixed extrapolation} applies Stage~\textbf{S} and then the same extrapolation, \emph{Sharpening} is unsharp masking, and \emph{PCA directions} replaces $d_k$ by the principal directions computed from the calibration pairs. The scalar $c$ and the sharpening strength are chosen on the held-out half of the calibration pairs, as $K$ is, and \emph{none} is the baseline. FID at 50,000 samples. Bold indicates the lowest FID per setting among the corrections, and underline indicates the second-lowest.}
\label{tab:baselines}
\setlength{\tabcolsep}{2pt}
\begin{tabular*}{\linewidth}{@{\extracolsep{\fill}}llrrrrrrrr}\toprule
\multicolumn{2}{c}{} & \multicolumn{2}{c}{CIFAR-10} & \multicolumn{2}{c}{FFHQ-64} & \multicolumn{2}{c}{AFHQv2-64} & \multicolumn{2}{c}{ImageNet-64} \\
\cmidrule(lr){3-4}\cmidrule(lr){5-6}\cmidrule(lr){7-8}\cmidrule(lr){9-10}Solver & Method & 4 & 8 & 4 & 8 & 4 & 8 & 4 & 8 \\
\midrule
Euler & none & 67.31 & 22.49 & 57.47 & 24.40 & 29.12 & 11.68 & 56.11 & 20.46 \\
 & Fixed extrapolation & 32.04 & 21.50 & \textbf{35.54} & 23.51 & 24.53 & 10.77 & \underline{35.93} & 20.45 \\
 & S + Fixed extrapolation & \underline{27.88} & 14.85 & 38.96 & \underline{21.12} & \underline{22.00} & \underline{9.27} & 37.69 & 15.49 \\
 & Sharpening & 41.62 & \underline{14.41} & 54.59 & 23.04 & 24.20 & 10.26 & 45.77 & \underline{14.41} \\
 & PCA directions & 43.56 & 24.71 & 51.62 & 24.20 & 25.41 & 10.62 & 46.87 & 17.12 \\
 & Ours & \textbf{24.58} & \textbf{8.55} & \underline{38.72} & \textbf{16.74} & \textbf{21.54} & \textbf{8.13} & \textbf{33.45} & \textbf{10.95} \\
\addlinespace[1.5pt]\cmidrule(lr){1-10}\addlinespace[1.5pt]
DPM++(2M) & none & 36.32 & 6.95 & 29.57 & 7.92 & 15.56 & 4.91 & 37.99 & 7.85 \\
 & Fixed extrapolation & 27.12 & 4.51 & \textbf{23.55} & \textbf{6.27} & 13.21 & \underline{4.12} & 33.57 & 6.77 \\
 & S + Fixed extrapolation & 21.55 & \underline{4.16} & 24.28 & \underline{6.44} & \underline{11.88} & 4.28 & 29.99 & \underline{6.29} \\
 & Sharpening & \underline{19.89} & 4.91 & 28.58 & 8.72 & 12.38 & 5.26 & \underline{28.42} & 6.46 \\
 & PCA directions & 33.23 & 7.18 & 28.08 & 12.10 & 12.82 & 5.07 & 30.39 & 7.35 \\
 & Ours & \textbf{17.43} & \textbf{3.98} & \underline{23.97} & 6.60 & \textbf{11.34} & \textbf{3.73} & \textbf{27.72} & \textbf{6.26} \\
\addlinespace[1.5pt]\cmidrule(lr){1-10}\addlinespace[1.5pt]
UniPC(3M) & none & 45.01 & 4.02 & 44.87 & 5.53 & 26.91 & 4.09 & 52.88 & 6.42 \\
 & Fixed extrapolation & 34.92 & \textbf{3.75} & 38.77 & \underline{5.59} & 23.73 & 4.15 & 45.31 & \underline{6.43} \\
 & S + Fixed extrapolation & 32.37 & 4.00 & \underline{37.75} & 5.69 & \underline{21.92} & \underline{3.98} & \underline{40.92} & 6.85 \\
 & Sharpening & \underline{32.29} & 4.26 & 44.47 & 8.82 & 22.80 & 5.77 & 42.02 & 7.13 \\
 & PCA directions & 36.69 & 5.70 & 51.08 & 5.63 & 23.24 & 4.12 & 43.69 & 7.15 \\
 & Ours & \textbf{28.49} & \underline{3.96} & \textbf{31.87} & \textbf{5.28} & \textbf{18.95} & \textbf{3.46} & \textbf{39.09} & \textbf{6.37} \\
\addlinespace[1.5pt]\cmidrule(lr){1-10}\addlinespace[1.5pt]
iPNDM(4M) & none & 24.98 & 3.78 & 28.43 & 5.44 & 14.78 & 2.84 & 30.99 & 5.85 \\
 & Fixed extrapolation & 23.99 & 3.83 & \underline{23.37} & \underline{5.46} & 14.38 & 3.02 & 27.20 & 6.05 \\
 & S + Fixed extrapolation & 18.76 & \underline{3.70} & 23.76 & 5.49 & \underline{13.21} & 3.01 & \underline{25.37} & 5.76 \\
 & Sharpening & \underline{18.15} & 4.03 & 29.40 & 7.06 & 13.72 & 3.26 & 25.45 & \underline{5.57} \\
 & PCA directions & 24.61 & 3.99 & 32.66 & 8.07 & 16.35 & \underline{2.84} & 27.03 & 6.28 \\
 & Ours & \textbf{17.84} & \textbf{3.29} & \textbf{23.31} & \textbf{4.96} & \textbf{12.78} & \textbf{2.83} & \textbf{24.65} & \textbf{4.99} \\
\bottomrule\end{tabular*}
\end{table}

\begin{table}[htbp]\centering\small
\caption{Comparison with BFR on CIFAR-10 with Euler at NFE~4. BFR trains a refiner network that runs after the sampler. The authors release no checkpoint, so we train it with their code and default settings for 400,000 steps. \emph{Extra NFE} is the number of network evaluations added per sample, and \emph{Euler, NFE 5} uses that extra evaluation for a fifth step instead. FID and FD-DINOv2 at 50,000 samples, and precision and recall at 10,000. Bold indicates the best value per column.}
\label{tab:bfr}
\setlength{\tabcolsep}{4pt}
\begin{tabular}{lrrrrr}\toprule
Method & Extra NFE & FID $\downarrow$ & FD-DINOv2 $\downarrow$ & Precision $\uparrow$ & Recall $\uparrow$ \\
\midrule
Euler, NFE 4 & 0 & 67.31 & 724.0 & 0.485 & 0.249 \\
\quad + Ours & 0 & \textbf{24.58} & \textbf{506.6} & \textbf{0.604} & \textbf{0.470} \\
\quad + BFR, adaptive (default) & 26 & 58.61 & 818.6 & 0.441 & 0.374 \\
\quad + BFR, 1 step & 1 & 216.47 & 1893.7 & 0.328 & 0.039 \\
\midrule
Euler, NFE 5 & 1 & 50.00 & 563.7 & 0.538 & 0.324 \\
\bottomrule\end{tabular}
\end{table}
\FloatBarrier
\subsection{\texorpdfstring{Application to Flow-Matching Text-to-Image Models}{Application to Flow-Matching Text-to-Image Models}}\label{app:flow}

Table~\ref{tab:flow} applies ENCORE with the same procedure to two flow-matching text-to-image models, SD3-medium and SD3.5-medium \citep{esser2024sd3}, at NFE 4 and 8. ENCORE lowers FID and raises HPSv2.1 and ImageReward in all 4 settings. The CLIP score rises in 3 of the 4 settings and falls from 28.24 to 28.17 for SD3-medium at NFE~4.

\begin{table}[htbp]\centering\small
\caption{Flow-matching text-to-image models on 5,000 MS-COCO val2014 captions disjoint from the calibration captions. SD3-medium and SD3.5-medium run in their official configuration at $1024\times1024$ with guidance 7.0 and 4.5, and \emph{none} is the baseline. All metrics at 5,000 samples. Bold indicates the better value per setting.}
\label{tab:flow}
\setlength{\tabcolsep}{3pt}
\begin{tabular}{llrrrrrrrr}\toprule
 & & \multicolumn{4}{c}{SD3-medium} & \multicolumn{4}{c}{SD3.5-medium} \\ \cmidrule(lr){3-6}\cmidrule(lr){7-10}
NFE & Method & FID $\downarrow$ & CLIP $\uparrow$ & HPSv2.1 $\uparrow$ & ImageReward $\uparrow$ & FID $\downarrow$ & CLIP $\uparrow$ & HPSv2.1 $\uparrow$ & ImageReward $\uparrow$ \\
\midrule
4 & none & 76.64 & \textbf{28.24} & 16.11 & -1.206 & 72.42 & 28.62 & 15.73 & -1.217 \\
 & Ours & \textbf{72.74} & 28.17 & \textbf{17.35} & \textbf{-1.075} & \textbf{63.19} & \textbf{29.26} & \textbf{17.35} & \textbf{-0.977} \\
\cmidrule(lr){1-10}
8 & none & 28.15 & 31.90 & 24.94 & 0.410 & 25.02 & 32.28 & 24.44 & 0.519 \\
 & Ours & \textbf{24.03} & \textbf{32.77} & \textbf{25.89} & \textbf{0.495} & \textbf{21.66} & \textbf{33.12} & \textbf{26.07} & \textbf{0.670} \\
\bottomrule\end{tabular}
\end{table}
\FloatBarrier
\subsection{\texorpdfstring{Transfer Across Prompt Set, NFE, and Guidance Scale}{Transfer Across Prompt Set, NFE, and Guidance Scale}}\label{app:transfer}

ENCORE calibrates the band gains and coefficients once for each model, solver, NFE, and guidance scale. To test whether a calibration transfers to other settings, we apply it unchanged across prompt sets, NFE, and guidance scale. Table~\ref{tab:parti} transfers the calibration of Stable Diffusion~1.4 between MS-COCO and PartiPrompts \citep{yu2022parti} in both directions. PartiPrompts is a benchmark of 1,632 text prompts covering a wide range of categories and challenge aspects, and it provides prompts only, without reference images. We therefore score PartiPrompts with HPSv2.1 and ImageReward and MS-COCO with FID. In both directions, the calibration improves on the baseline at every NFE, even though the sampled prompts differ from those used for calibration. Table~\ref{tab:transfer} applies the calibration at NFE~6 to sampling at NFE~4 and~8 with the same solver. The calibration lowers FID in 24 of the 32 settings: all 16 with Euler and DPM++(2M), and 8 of the 16 with UniPC(3M) and iPNDM(4M). Table~\ref{tab:cfgtransfer} applies the calibration at the guidance of the main experiments to sampling at other guidance scales. The calibration lowers FID in 5 of the 6 settings. The sole exception is DiT-XL/2 at guidance 4.0, where FID rises from 15.09 to 16.46.

\begin{table}[htbp]\centering\footnotesize
\caption{Transfer of the band gains and coefficients of Stable Diffusion~1.4 at guidance 7.5 across prompt sets. They are calibrated on 1,000 prompts of one set and applied unchanged to the other. PartiPrompts has no real images, so its 1,632 prompts are scored with HPSv2.1 and ImageReward, and MS-COCO is scored with FID on 30,000 captions against 30,000 real images. Bold indicates the better score per pair.}
\label{tab:parti}
\setlength{\tabcolsep}{3pt}
\begin{tabular}{lrr@{\hskip 10pt}c}\toprule
 & \multicolumn{2}{c}{Calibrated on MS-COCO} & Calibrated on PartiPrompts \\
 & \multicolumn{2}{c}{Evaluated on PartiPrompts} & Evaluated on MS-COCO \\ \cmidrule(lr){2-3} \cmidrule(lr){4-4}
Method & HPSv2.1 $\uparrow$ & ImageReward $\uparrow$ & FID $\downarrow$ \\
\midrule
NFE 4 & 21.73 & -0.350 & 23.49 \\
\quad + Ours & \textbf{22.36} & \textbf{-0.247} & \textbf{21.02} \\
\addlinespace[2pt]
NFE 6 & 23.79 & -0.027 & 18.00 \\
\quad + Ours & \textbf{24.37} & \textbf{0.038} & \textbf{16.08} \\
\addlinespace[2pt]
NFE 8 & 24.51 & 0.090 & 16.97 \\
\quad + Ours & \textbf{24.77} & \textbf{0.117} & \textbf{15.38} \\
\addlinespace[2pt]
NFE 10 & 24.82 & 0.142 & 16.55 \\
\quad + Ours & \textbf{25.09} & \textbf{0.164} & \textbf{14.76} \\
\bottomrule\end{tabular}
\end{table}
\begin{table}[htbp]\centering\footnotesize\renewcommand{\arraystretch}{0.9}
\caption{Transfer across NFE on all four datasets. The band gains and coefficients are calibrated at NFE~6 and applied unchanged at NFE~4 and~8 with the same solver, and \emph{none} is the baseline. When $K>3$, only the first three coefficients are used at NFE~4. FID at 50,000 samples. Bold indicates the lower FID per pair.}
\label{tab:transfer}
\setlength{\tabcolsep}{7pt}
\begin{tabular}{lcccc}\toprule
 & \multicolumn{2}{c}{Evaluated at NFE~4} & \multicolumn{2}{c}{Evaluated at NFE~8} \\ \cmidrule(lr){2-3}\cmidrule(lr){4-5}
Solver & none & Ours & none & Ours \\
\midrule
\multicolumn{5}{l}{\textit{CIFAR-10}} \\
Euler & 67.31 & \textbf{40.85} & 22.49 & \textbf{10.17} \\
DPM++(2M) & 36.32 & \textbf{24.45} & 6.95 & \textbf{4.54} \\
UniPC(3M) & 45.01 & \textbf{32.95} & \textbf{4.02} & 4.79 \\
iPNDM(4M) & 24.98 & \textbf{24.38} & 3.78 & \textbf{3.15} \\
\midrule
\multicolumn{5}{l}{\textit{FFHQ-64}} \\
Euler & 57.47 & \textbf{51.09} & 24.40 & \textbf{17.30} \\
DPM++(2M) & 29.57 & \textbf{23.29} & 7.92 & \textbf{7.25} \\
UniPC(3M) & 44.87 & \textbf{34.34} & \textbf{5.53} & 6.17 \\
iPNDM(4M) & \textbf{28.43} & 33.84 & \textbf{5.44} & 6.31 \\
\midrule
\multicolumn{5}{l}{\textit{AFHQv2-64}} \\
Euler & 29.12 & \textbf{21.52} & 11.68 & \textbf{8.16} \\
DPM++(2M) & 15.56 & \textbf{13.08} & 4.91 & \textbf{4.30} \\
UniPC(3M) & 26.91 & \textbf{24.57} & 4.09 & \textbf{4.01} \\
iPNDM(4M) & \textbf{14.78} & 14.79 & 2.84 & \textbf{2.81} \\
\midrule
\multicolumn{5}{l}{\textit{ImageNet-64}} \\
Euler & 56.11 & \textbf{44.11} & 20.46 & \textbf{12.45} \\
DPM++(2M) & 37.99 & \textbf{27.86} & 7.85 & \textbf{7.11} \\
UniPC(3M) & 52.88 & \textbf{47.53} & \textbf{6.42} & 7.44 \\
iPNDM(4M) & \textbf{30.99} & 32.15 & \textbf{5.85} & 6.12 \\
\bottomrule\end{tabular}
\end{table}

\begin{table}[htbp]\centering\footnotesize
\caption{Transfer across guidance scale at NFE~4. The band gains and coefficients are calibrated at guidance 1.5 for DiT-XL/2 and 7.5 for Stable Diffusion~1.4, the guidance of Table~\ref{tab:ditgrid}, and applied unchanged at the other guidance scales, and \emph{none} is the baseline. FID at 50,000 samples for DiT-XL/2 and 30,000 for Stable Diffusion~1.4. Bold indicates the lower FID per pair.}
\label{tab:cfgtransfer}
\setlength{\tabcolsep}{5pt}
\begin{tabular}{lcccccc}\toprule
 & \multicolumn{4}{c}{DiT-XL/2} & \multicolumn{2}{c}{Stable Diffusion~1.4} \\ \cmidrule(lr){2-5}\cmidrule(lr){6-7}
Evaluated at guidance & 1.0 & 1.25 & 2.0 & 4.0 & 3.0 & 5.0 \\
\midrule
none & 83.30 & 62.28 & 29.36 & \textbf{15.09} & 25.28 & 21.10 \\
Ours & \textbf{38.08} & \textbf{23.41} & \textbf{11.51} & 16.46 & \textbf{17.57} & \textbf{16.40} \\
\bottomrule\end{tabular}
\end{table}
\FloatBarrier
\subsection{Number of Calibration Pairs}\label{app:coefcount}

We vary the number of calibration pairs from 100 to 1{,}000 with DPM++(2M) at NFE 8 and report the FID in Table~\ref{tab:coefcount}. For each count, both stages are solved and $K$ is picked again from that many pairs, which are split into two halves as in Algorithm~\ref{alg:calib}. The count is not critical, because 100 pairs already recover most of the improvement. We use 1{,}000 pairs in all experiments.

\begin{table}[htbp]\centering\small
\caption{Ablation on the number of calibration pairs. FID at 50,000 samples with DPM++(2M) at NFE 8. Columns denote the number of pairs, and baseline denotes the uncorrected sampler.}
\label{tab:coefcount}
\setlength{\tabcolsep}{4pt}
\begin{tabular}{lrrrrr}\toprule
Dataset & baseline & 100 & 250 & 500 & 1,000 \\
\midrule
CIFAR-10 & 6.95 & 4.31 & 4.04 & 4.19 & 3.98 \\
FFHQ-64 & 7.92 & 6.51 & 6.99 & 6.76 & 6.60 \\
AFHQv2-64 & 4.91 & 3.87 & 3.72 & 3.70 & 3.73 \\
ImageNet-64 & 7.85 & 6.20 & 6.15 & 6.12 & 6.26 \\
\bottomrule\end{tabular}
\end{table}

\FloatBarrier
\subsection{Computational Cost}\label{app:cost}

Calibration is run once per setting and has two parts. The 64-step target set is drawn once per model and solver and is shared by every NFE. The few-step set is drawn at the deployed NFE, and $\gamma$ and $a$ are solved on it. Table~\ref{tab:cost} reports the two parts, and Table~\ref{tab:applycost} reports the time the correction adds to each generated sample.

\begin{table}[htbp]\centering\small
\caption{Cost of calibration, run once per setting. Wall-clock in seconds on one RTX 4090 for 1{,}000 pairs. Generation denotes drawing the samples, and solve denotes solving for $\gamma$ and $a$.}
\label{tab:cost}
\setlength{\tabcolsep}{4pt}
\begin{tabular}{lrrrrrr}\toprule
 & & \multicolumn{2}{c}{NFE 4} & \multicolumn{2}{c}{NFE 8} & target (64 steps) \\
\cmidrule(lr){3-4}\cmidrule(lr){5-6}\cmidrule(lr){7-7}Model (solver) & batch & generation & solve & generation & solve & generation \\
\midrule
CIFAR-10 (Euler) & 250 & 4 & 5 & 8 & 7 & 66 \\
ImageNet-64 (Euler) & 100 & 15 & 4 & 31 & 7 & 240 \\
DiT-XL/2 (DPM++(2M)) & 50 & 17 & 59 & 34 & 112 & 274 \\
AudioLDM~2 (DDIM) & 64 & 52 & 277 & 72 & 410 & 337 \\
\bottomrule\end{tabular}
\end{table}

\begin{table}[htbp]\centering\footnotesize
\caption{Cost of applying the correction, paid for every sample. Milliseconds to generate one sample at batch size one on one RTX 4090, as a median over 50 runs. The left block denotes the baseline sampler, and the right block denotes the time the correction adds to it, as a percentage. The $\pm$ values denote the bootstrap 95\% interval of the median.}
\label{tab:applycost}
\setlength{\tabcolsep}{3pt}
\begin{tabular}{lrrrr@{\hspace{8pt}}rrrr}
\toprule
 & \multicolumn{4}{c}{baseline (ms) at NFE} & \multicolumn{4}{c}{added by ENCORE (\%)} \\
\cmidrule(lr){2-5} \cmidrule(lr){6-9}
Model, dataset & 4 & 6 & 8 & 10 & 4 & 6 & 8 & 10 \\
\midrule
EDM, CIFAR-10 & 70.8 $\pm$ 0.1 & 130.3 $\pm$ 0.4 & 141.4 $\pm$ 1.8 & 174.9 $\pm$ 1.5 & 1.87 & 2.10 & 1.84 & 1.83 \\
EDM, FFHQ-64 & 88.2 $\pm$ 0.2 & 132.6 $\pm$ 0.4 & 221.0 $\pm$ 2.5 & 275.1 $\pm$ 1.7 & 1.68 & 1.64 & 1.79 & 1.80 \\
EDM, AFHQv2-64 & 88.5 $\pm$ 0.1 & 162.5 $\pm$ 1.0 & 177.6 $\pm$ 2.1 & 224.1 $\pm$ 1.6 & 1.66 & 1.82 & 1.65 & 1.62 \\
EDM, ImageNet-64 & 136.4 $\pm$ 0.2 & 262.8 $\pm$ 0.5 & 274.2 $\pm$ 1.6 & 427.2 $\pm$ 2.4 & 1.06 & 1.18 & 1.05 & 1.15 \\
\addlinespace
DiT-XL/2, ImageNet-256 & 160.1 $\pm$ 2.0 & 192.4 $\pm$ 0.9 & 257.7 $\pm$ 1.3 & 306.8 $\pm$ 1.6 & 1.20 & 1.10 & 1.14 & 1.11 \\
SD~1.4, MS-COCO & 152.7 $\pm$ 0.1 & 214.6 $\pm$ 0.5 & 267.2 $\pm$ 0.7 & 329.3 $\pm$ 2.7 & 1.05 & 1.13 & 1.17 & 1.17 \\
\addlinespace
AudioLDM~2, AudioCaps & 487.8 $\pm$ 2.7 & 628.7 $\pm$ 3.0 & 904.4 $\pm$ 4.2 & 923.1 $\pm$ 6.9 & 0.45 & 0.35 & 0.29 & 0.26 \\
\bottomrule
\end{tabular}
\end{table}

\FloatBarrier

\section{Qualitative Samples}\label{app:qual}
\begin{figure}[p]\centering
\begin{tabular}{@{}c@{\hspace{3pt}}c@{}}
\includegraphics[width=0.49\linewidth]{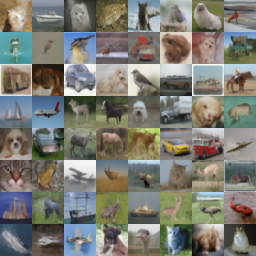} &
\includegraphics[width=0.49\linewidth]{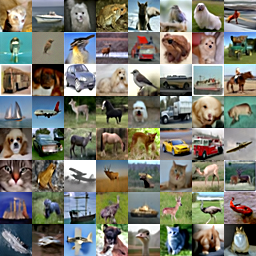} \\[1pt]
{\small Euler (NFEs = 8, FID: 22.49)} & {\small Euler + ENCORE (NFEs = 8, FID: 8.55)} \\[4pt]
\includegraphics[width=0.49\linewidth]{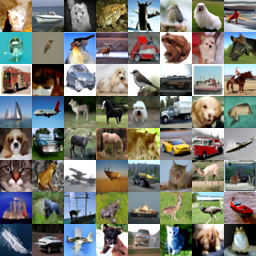} &
\includegraphics[width=0.49\linewidth]{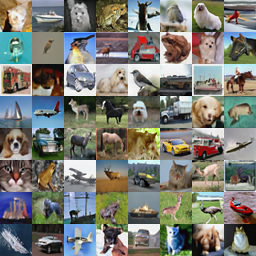} \\[1pt]
{\small DPM++(2M) (NFEs = 8, FID: 6.95)} & {\small DPM++(2M) + ENCORE (NFEs = 8, FID: 3.98)} \\
\end{tabular}

\caption{Qualitative comparison on CIFAR-10 with the EDM backbone. The two panels in each row start from the same initial noise, and each FID is measured on 50,000 samples.}
\label{fig:qualcifar}
\end{figure}

\begin{figure}[p]\centering
\begin{tabular}{@{}c@{\hspace{3pt}}c@{}}
\includegraphics[width=0.49\linewidth]{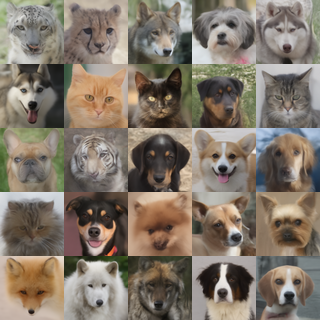} &
\includegraphics[width=0.49\linewidth]{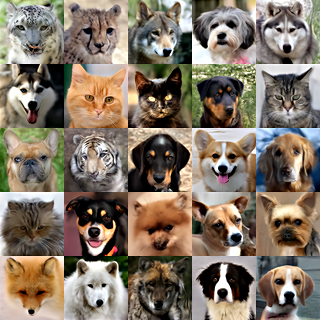} \\[1pt]
{\small Euler (NFEs = 8, FID: 11.68)} & {\small Euler + ENCORE (NFEs = 8, FID: 8.13)} \\[4pt]
\includegraphics[width=0.49\linewidth]{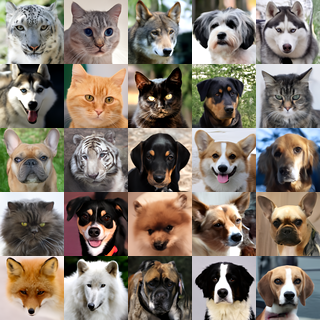} &
\includegraphics[width=0.49\linewidth]{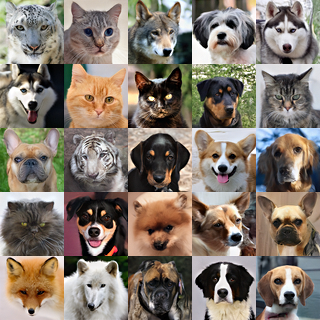} \\[1pt]
{\small DPM++(2M) (NFEs = 8, FID: 4.91)} & {\small DPM++(2M) + ENCORE (NFEs = 8, FID: 3.73)} \\
\end{tabular}

\caption{Qualitative comparison on AFHQv2-64 with the EDM backbone. The two panels in each row start from the same initial noise, and each FID is measured on 50,000 samples.}
\label{fig:qualafhq}
\end{figure}

\begin{figure}[p]\centering
\begin{tabular}{@{}c@{\hspace{3pt}}c@{}}
\includegraphics[width=0.49\linewidth]{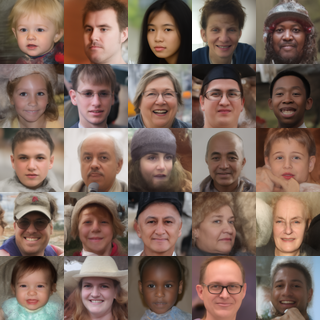} &
\includegraphics[width=0.49\linewidth]{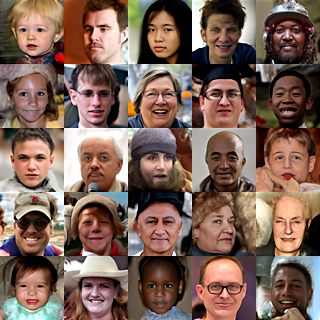} \\[1pt]
{\small Euler (NFEs = 8, FID: 24.40)} & {\small Euler + ENCORE (NFEs = 8, FID: 16.74)} \\[4pt]
\includegraphics[width=0.49\linewidth]{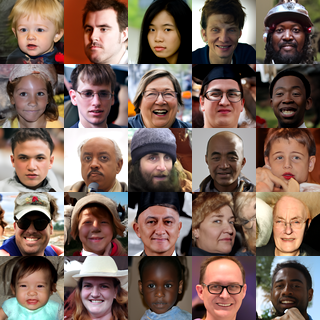} &
\includegraphics[width=0.49\linewidth]{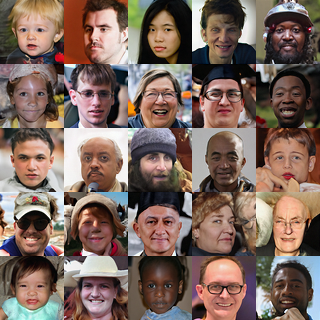} \\[1pt]
{\small DPM++(2M) (NFEs = 8, FID: 7.92)} & {\small DPM++(2M) + ENCORE (NFEs = 8, FID: 6.60)} \\
\end{tabular}

\caption{Qualitative comparison on FFHQ-64 with the EDM backbone. The two panels in each row start from the same initial noise, and each FID is measured on 50,000 samples.}
\label{fig:qualffhq}
\end{figure}

\begin{figure}[p]\centering
\begin{tabular}{@{}c@{\hspace{3pt}}c@{}}
\includegraphics[width=0.49\linewidth]{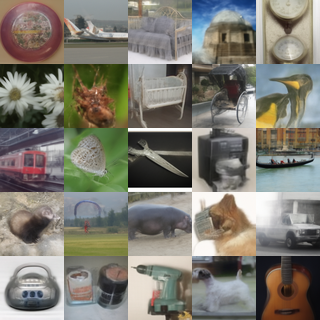} &
\includegraphics[width=0.49\linewidth]{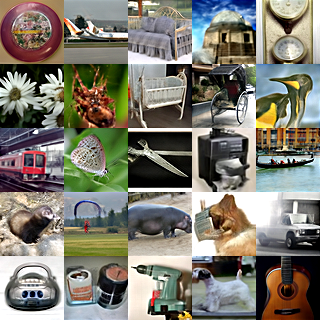} \\[1pt]
{\small Euler (NFEs = 8, FID: 20.46)} & {\small Euler + ENCORE (NFEs = 8, FID: 10.95)} \\[4pt]
\includegraphics[width=0.49\linewidth]{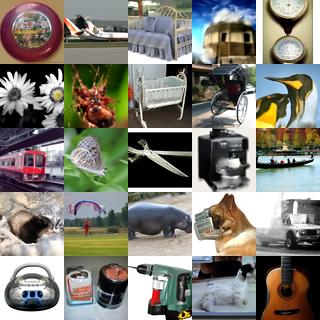} &
\includegraphics[width=0.49\linewidth]{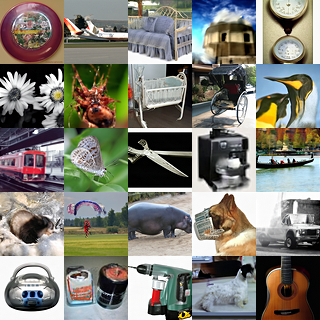} \\[1pt]
{\small DPM++(2M) (NFEs = 8, FID: 7.85)} & {\small DPM++(2M) + ENCORE (NFEs = 8, FID: 6.26)} \\
\end{tabular}

\caption{Qualitative comparison on ImageNet-64 with the EDM backbone. The two panels in each row start from the same initial noise, and each FID is measured on 50,000 samples.}
\label{fig:qualimagenet}
\end{figure}

\begin{figure}[p]\centering
\begin{tabular}{@{}c@{\hspace{3pt}}c@{}}
\includegraphics[width=0.49\linewidth]{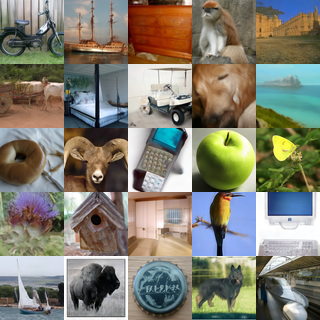} &
\includegraphics[width=0.49\linewidth]{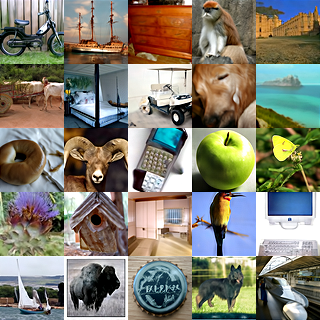} \\[1pt]
{\small iPNDM(3M) (NFEs = 6, FID: 11.40)} & {\small iPNDM(3M) + ENCORE (NFEs = 6, FID: 8.14)} \\[4pt]
\includegraphics[width=0.49\linewidth]{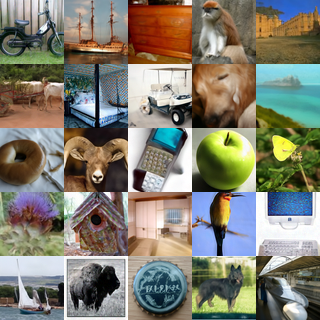} &
\includegraphics[width=0.49\linewidth]{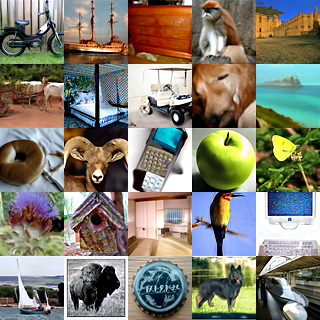} \\[1pt]
{\small iPNDM(3M) + PAS (NFEs = 6, FID: 11.15)} & {\small iPNDM(3M) + PAS + ENCORE (NFEs = 6, FID: 8.90)} \\
\end{tabular}

\caption{Qualitative comparison on ImageNet-64 with the EDM backbone, with the correction stacked on PAS in the lower pair. The two panels in each row start from the same initial noise, and each FID is measured on 50,000 samples.}
\label{fig:qualstack}
\end{figure}

\begin{figure}[p]\centering
\begin{tabular}{@{}c@{\,}c@{}}
\rotatebox{90}{\small DPM++(2M)} & \includegraphics[width=0.95\linewidth]{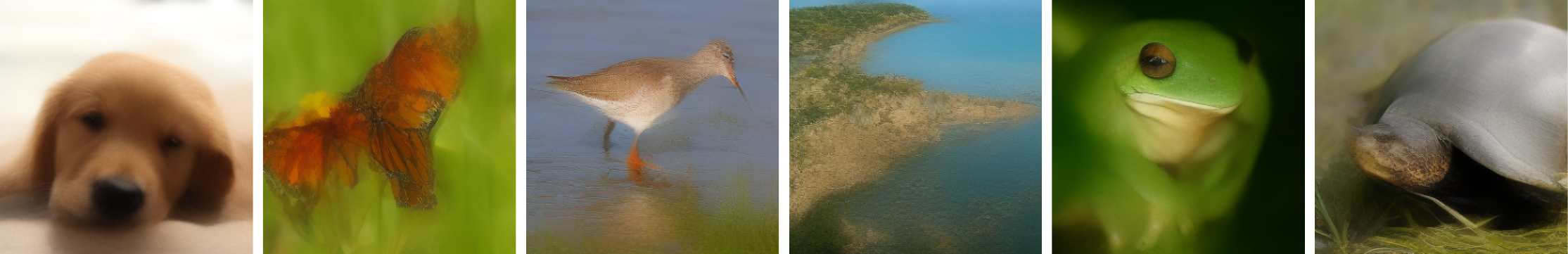} \\
\rotatebox{90}{\small + ENCORE} & \includegraphics[width=0.95\linewidth]{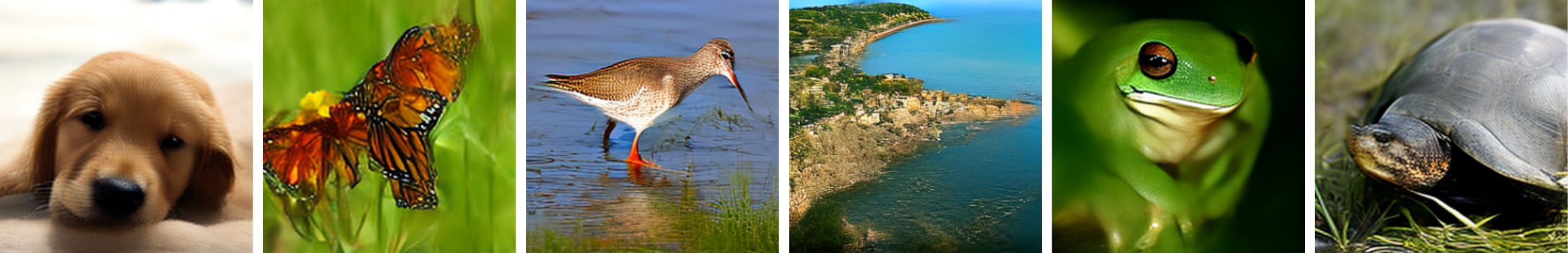} \\
& {\small NFEs = 4\quad(FID 47.16 $\rightarrow$ 16.10)} \\[6pt]
\end{tabular}
\begin{tabular}{@{}c@{\,}c@{}}
\rotatebox{90}{\small DPM++(2M)} & \includegraphics[width=0.95\linewidth]{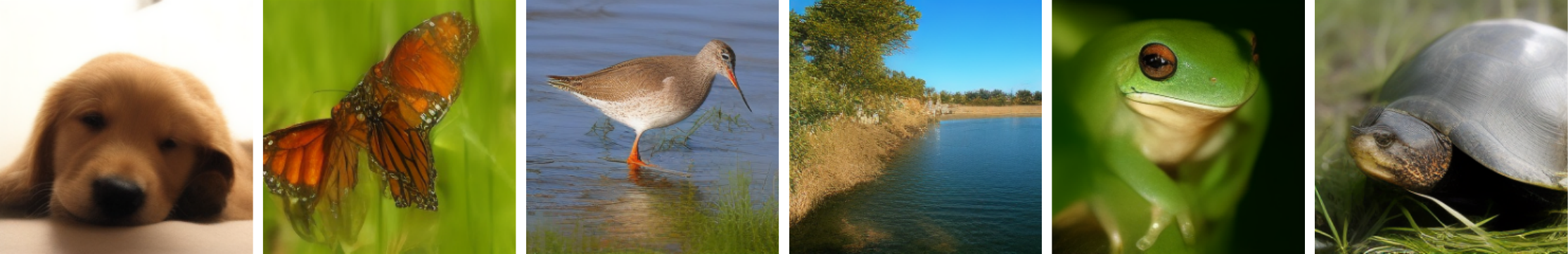} \\
\rotatebox{90}{\small + ENCORE} & \includegraphics[width=0.95\linewidth]{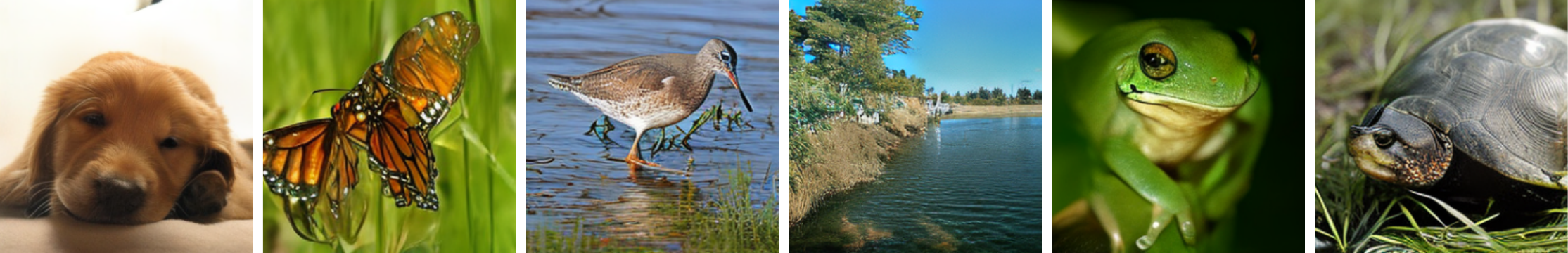} \\
& {\small NFEs = 6\quad(FID 11.82 $\rightarrow$ 4.70)} \\[6pt]
\end{tabular}

\caption{Qualitative comparison on ImageNet-256 with the DiT-XL/2 backbone at two
NFEs. Within a block, the two rows use the same noise, so a cell differs from the one above it
only by the correction. The same six classes appear in both blocks, but a sample need not match
across them, because each NFE follows a different trajectory. FID is measured on
50,000 samples against the ADM reference batch with a guidance scale of 1.5.}
\label{fig:qualdit}
\end{figure}

Figures~\ref{fig:qualcifar} to~\ref{fig:qualimagenet} show samples from the four EDM checkpoints,
Figure~\ref{fig:qualstack} shows the correction stacked on PAS, and Figure~\ref{fig:qualdit} shows
DiT-XL/2.

\end{document}